\documentclass[twoside]{article}

\newif\ifpreprint
\preprinttrue
\ifpreprint
  \usepackage[preprint]{anonpaper}
\else
  \usepackage{anonpaper}
\fi

\usepackage[round]{natbib}

\usepackage[utf8]{inputenc}
\usepackage{amsmath}
\usepackage{amsfonts}
\usepackage{amssymb}
\usepackage{amsthm}
\usepackage{thmtools}
\usepackage{graphicx}
\usepackage{xcolor}
\usepackage{caption}
\usepackage{paralist}
\usepackage{listings}
\usepackage{booktabs}
\usepackage{tikz}
\usetikzlibrary{arrows.meta, positioning, calc}
\tikzset{>={Stealth[length=2mm]}}
\tikzset{bidi/.style={{Stealth[length=1.4mm]}-{Stealth[length=1.4mm]}, densely dashed, blue!55!black}}
\tikzset{miss/.style={very thick, red!70!black}}
\usepackage[hidelinks]{hyperref}

\theoremstyle{plain}
\newtheorem{theorem}{Theorem}
\newtheorem{lemma}[theorem]{Lemma}

\theoremstyle{definition}
\newtheorem{definition}[theorem]{Definition}
\newtheorem{example}[theorem]{Example}
\theoremstyle{remark}

\newcounter{nalg}
\renewcommand{\thenalg}{\arabic{nalg}}
\DeclareCaptionLabelFormat{algocaption}{Algorithm \thenalg}
\lstnewenvironment{algorithm}[1][]
{
    \refstepcounter{nalg}
    \captionsetup{labelformat=algocaption,labelsep=colon}
    \lstset{
        mathescape=true,
        frame=tB,
        numbers=left,
        numberstyle=\tiny,
        basicstyle=\scriptsize,
        keywordstyle=\color{black}\bfseries\em,
        keywords={input, output, return, foreach, for, if, else, then, do, and, or, not, function, continue},
        xleftmargin=.04\textwidth,
        columns=fullflexible,
        escapechar=!,
        literate={-}{{\mbox{-}}}1,
        #1
    }
}
{}

\newcommand{\R}{\mathbb{R}}
\newcommand{\F}{\mathbb{F}}
\newcommand{\one}{\mathbf{1}}
\newcommand{\An}{\mathit{An}}
\newcommand{\Miss}{\mathcal{M}}
\newcommand{\Cov}{\operatorname{Cov}}
\newcommand{\Var}{\operatorname{Var}}
\newcommand{\col}{\operatorname{col}}
\newcommand{\rk}{\operatorname{rk}}
\newcommand{\rank}{\operatorname{rank}}
\newcommand{\LK}{\operatorname{LK}}
\newcommand{\bidirected}{\leftrightarrow}
\newcommand{\IDSCORE}[2][{}]{|\textit{ID}_{#1}({#2})|}
\newcommand{\cH}{H}
\newcommand{\view}{\mathit{view}}

\ifpreprint
  \hypersetup{pdftitle={Generic Identification in Tree-Shaped Structural Causal Models: A Complete Graphical Criterion}, pdfauthor={Benito van der Zander}}
  \newcommand{\paperauthor}{Benito van der Zander}
  \newcommand{\paperaddress}{Institute for Theoretical Computer Science, University of L\"ubeck \\ \texttt{b.vanderzander@uni-luebeck.de}}
  \newcommand{\theauthors}{author}
  \newcommand{\take}{takes}
\else
  \newcommand{\paperauthor}{Anonymous Author(s)}
  \newcommand{\paperaddress}{Anonymous Institution(s)}
  \newcommand{\theauthors}{authors}
  \newcommand{\take}{take}
\fi

\begin{document}

\twocolumn[
\aistatstitle{Generic Identification in Tree-Shaped Structural Causal Models:\\ A Complete Graphical Criterion}
\aistatsauthor{\paperauthor}
\aistatsaddress{\paperaddress}
]

\begin{abstract}
In a linear structural causal model, every directed edge carries a direct causal effect, and confounding is modeled by correlated error terms (bidirected edges).
An effect is generically identifiable if, for almost all parameter values, it can be recovered from the covariances of the observed variables.
For models whose directed edges form a tree, recent randomized polynomial-time algorithms decide whether an effect generically has one, two, or infinitely many solutions, i.e., values consistent with these covariances.
However, they rely on polynomial identity testing and do not explain \emph{why} an effect has one solution and not two.
We give the first complete graphical criterion for the number of solutions of every effect in these models.
It yields the first deterministic polynomial-time algorithm, which takes time $O(n^2)$ for $n$ variables and evaluates no polynomial.
Instrumental variables determine some effects.
For the others, each component of missing bidirected edges yields quadratic equations.
A change of variables relative to one solution, which need not be known, turns them into linear equations for the other solutions.
We count how many left-hand sides are linearly independent, allowing only constant coefficients: we split every node into copies, one for each way it ``sees'' its neighbors, and then subtract the number of bipartite components from the number of nodes.
If this count is below the number of unknowns, the effects have infinitely many solutions.
If both are equal, they have two, unless the original component is bipartite and splitting only one side gives a smaller count.
In all other cases, they have one.
For a single cycle of missing edges, the criterion is especially simple and explains six exceptional cases in path graphs found by enumeration.
We also compute all solutions: a unique one is a rational function of the covariances, while two require a square root.
\end{abstract}

\section{Introduction}\label{sec:intro}

Linear structural causal models (SCMs, also called linear structural equation models) describe every variable $V_i$ as a linear function of its direct causes plus an error term,
$V_i = \sum_{j} \lambda_{ji} V_j + \varepsilon_i$
\citep{wright1921correlation,wright1934method,bollen1989structural,pearl2009causality}.
The model is drawn as a mixed graph: a directed edge $j \to i$ carries the direct causal effect $\lambda_{ji}$, and a bidirected edge $i \bidirected j$ indicates that the error terms $\varepsilon_i$ and $\varepsilon_j$ may be correlated, for example because of a hidden common cause.
A missing bidirected edge is an assumption: it states that the two error terms are uncorrelated.
The \emph{identification problem} asks whether the causal effects $\lambda_{ji}$ can be computed from the covariance matrix $\Sigma$ of the observed variables, given the graph.
Because there can always be a few exceptional parameter values for which this is impossible, one asks for \emph{generic} identifiability, which only has to hold for almost all parameter values.

Many sufficient graphical criteria are known, for instance instrumental variables and their generalizations, the half-trek criterion, determinantal criteria, and auxiliary cutsets \citep{foygel2012halftrek,chen2017identification,weihs2018determinantal,kumor2020auxiliary}.
None of them is complete, i.e., none of them decides identifiability for every graph.
Complete methods exist, but they are slow.
Solving the underlying polynomial equation system symbolically, for example with Gr\"obner bases \citep{garcia2010identifying}, takes doubly exponential time.
The best known general algorithm needs polynomial space and exponential time \citep{dorfler2024complexity}.
For \emph{numerical} identifiability, where the matrix $\Sigma$ is given as well, it is $\forall\R$-hard (and thus coNP-hard) to decide whether an effect has one or two solutions \citep{dorfler2024complexity}.

\paragraph{Why tree-shaped models?}
For general linear SCMs, no complete criterion is known that can be checked in polynomial time.
So it is natural to ask for which classes of graphs such a criterion exists.
We study models whose directed edges form a tree, i.e., every node except the root has exactly one parent, while the bidirected edges are arbitrary.
This restricts only the direct effects; any two variables may still be confounded.
For these models, we give a necessary and sufficient criterion for generic identifiability from the covariance matrix, which can be checked deterministically in polynomial time.
To our knowledge, tree-shaped models are the first class of linear SCMs with arbitrary bidirected edges for which such a criterion is known.

Tree-shaped models already show the typical difficulties of the problem: the equations are quadratic, effects can have two solutions, and known sufficient criteria miss identifiable effects.
For example, the half-trek criterion does not identify a single effect if the root is joined to all other nodes by bidirected edges.%
\footnote{The criterion processes the nodes one after the other and identifies the direct effects on the current node $v$. If $v$ has one parent, this requires another node $y$ that is not joined to $v$ by a bidirected edge. If $y$ can be reached from $v$ by a half-trek (a path that starts with a directed or bidirected edge and then follows only directed edges), then the direct effects on $y$ must have been identified before. Now suppose that bidirected edges join the root $0$ to all other nodes. Then $y$ is not the root. If $y$ is a descendant of $v$, it can be reached by the half-trek $v \to \cdots \to y$, and otherwise by the half-trek $v \bidirected 0 \to \cdots \to y$. So there is no node with which the criterion could start.}
Solving this case, in which the root cannot be used as an instrumental variable, is the main focus of this paper.

\paragraph{Previous work on tree-shaped models.}
\Citet{vanderzander2022tree} initiated the study of tree-shaped models.
They showed that every cycle of \emph{missing} bidirected edges yields quadratic equations for the direct effects on the nodes of the cycle.
So an effect can generically have one, two, or infinitely many solutions.
Their algorithm TreeID combines the equations of several cycles.
It is complete, which follows from the later work of \citet{gupta2024tree}, as \citet{briefs2025faster} point out.
But it can be slow, because it may have to enumerate exponentially many cycles.
For \emph{path graphs}, i.e., trees that consist of a single directed path, \citet{vanderzander2022tree} enumerated all cases in which the missing bidirected edges form a single cycle of length at most ten.
In these cases, the effects on the nodes of the cycle always have two solutions, with exactly six exceptions (up to nodes that do not matter for the cycle, see Section~\ref{sec:singlecycle}).
There was no explanation for this pattern.
\citet{gupta2024tree} then gave a randomized polynomial-time algorithm that completely decides generic identifiability in tree-shaped models.
It composes functions of the form $(ax+b)/(cx+d)$, known as M\"obius transformations, along the missing bidirected edges.
\citet{briefs2025faster} improved the running time to $O(n^3 \log^2 n)$ and provided an efficient implementation.

All these algorithms for tree-shaped models rely on randomized \emph{polynomial identity testing} (PIT): to decide whether a polynomial in the model parameters is identically zero, they evaluate it at random points \citep{schwartz1980fast,zippel1979probabilistic}.
Derandomizing PIT in general is a major open problem in complexity theory, closely tied to proving circuit lower bounds \citep{kabanets2004derandomizing,shpilka2010arithmetic}.
Moreover, a randomized test tells us \emph{whether} an effect has one or two solutions, but not \emph{which property of the graph} makes the difference.

\paragraph{Complete criteria in other settings.}
For some related problems, complete criteria that can be checked in polynomial time are known.
In nonparametric models, the ID algorithm decides which causal effects are identifiable \citep{shpitser2006identification,huang2006pearl}.
In linear models, \citet{drton2011global} characterized \emph{global} identifiability, which has to hold for all parameter values and not only for almost all.
For linear models with non-Gaussian errors, \citet{tramontano2024parameter} gave a complete criterion for generic identifiability, which uses more information than the covariance matrix.

For generic identifiability from the covariance matrix, we are only aware of complete conditions for special classes.
\citet{vicard2000single} treated models with a single latent factor and correlated residuals.
As in our criterion, it matters there whether the connected components of a graph of missing edges are bipartite.
\citet{tian2009class} gave a procedure based on maximum flows that is necessary and sufficient for acyclic models without a \emph{$\rho$-structure}.
A $\rho$-structure consists of three nodes $i, k, j$ in topological order such that the bidirected edges $i \bidirected k$ and $i \bidirected j$ are present, but $k \bidirected j$ is missing.
In a tree-shaped model, $i$ can be the root.
So the model belongs to this class only if, for every missing bidirected edge between two non-root nodes, the bidirected edge between the root and at least one of the two nodes is missing as well.
Then the root is an instrumental variable for this node, so only the easy cases of our setting remain.

\paragraph{Contributions.}
We give a complete graphical criterion for the generic number of solutions of every effect in a tree-shaped linear SCM, a deterministic algorithm that evaluates this criterion in time $O(n^2)$, and formulas that compute all solutions from $\Sigma$.
The algorithm never evaluates a polynomial; it only compares ancestors in the tree, counts nodes and connected components, and tests which of these components are bipartite.
In detail:
\begin{compactenum}
\item As in earlier work, we use the root as an instrumental variable. This determines some effects directly and, through the missing bidirected edges, also others. For the remaining effects, we have to find out how many solutions the quadratic equations have. We choose an arbitrary solution, call it \emph{primary}, and describe the other solutions, which we call \emph{secondary}, relative to it. The primary solution does not have to be known. A change of variables then turns the equations into \emph{linear} ones with one unknown for every effect. The missing edges between the nodes of the remaining effects form a graph, and each of its connected components has its own linear system. The solutions of this system in which all unknowns are nonzero correspond to the secondary solutions (Section~\ref{sec:linear}).
\item There can be many more linear equations than unknowns, but some of the equations may be redundant. So we count how many of the left-hand sides are linearly independent if only constant coefficients are allowed, i.e., coefficients that do not depend on the parameters. This count can be read off a graph: we split every node of the component into copies, one for each way in which it ``sees'' its neighbors, and subtract the number of bipartite connected components of the resulting graph from the number of its nodes (Section~\ref{sec:count}).
\item Comparing this count with the number of unknowns gives the number of solutions of the effects on the nodes of the component. If the count is smaller, there are infinitely many solutions. If the two numbers are equal, there are two solutions (the primary one and a secondary one), and if the count is larger, there is only the primary one. There can only be an exception if the two numbers are equal and the component is bipartite before we split its nodes. Then we count two more times, and each time, we split only the nodes on one side of the component. If one of these two counts is smaller than the number of unknowns, there is only one solution (Section~\ref{sec:count}).
\item The resulting algorithm runs in time $O(n^2)$, which is linear in the size of the input if the graph is dense or if the bidirected edges are given as a matrix (Section~\ref{sec:algorithm}).
\item The criterion becomes especially simple if the missing bidirected edges form a single cycle that does not contain the root. If the cycle is odd, the effects on its nodes have two solutions. If it is even, its nodes alternate between two sides. The number of solutions then depends only on whether the directed edges into the nodes of one side all share a common endpoint, and on whether the same holds for the other side. This explains the six exceptions that \citet{vanderzander2022tree} found for path graphs, and it shows that path graphs have no further exceptions (Section~\ref{sec:singlecycle}).
\item We show how to compute all solutions from $\Sigma$: they correspond to common roots of quadratic polynomials, which we obtain by walking around cycles of missing bidirected edges. If there is only one solution, it is always a rational function of the entries of $\Sigma$, and the graph tells us which formula yields it. For an effect with two solutions, a square root is required (Section~\ref{sec:compute}).
\end{compactenum}

All proofs are in the appendix, which also explains the notions from algebra and graph theory that the proofs use.

\section{Preliminaries}\label{sec:prelim}

\paragraph{Tree-shaped models.}
We follow the notation of \citet{vanderzander2022tree}.
The model has the nodes $0, 1, \ldots, n$, and node $i$ stands for the observed variable $V_i$.
The directed edges form a tree with root $0$: every node $i \geq 1$ has exactly one parent $p(i)$, and the root has none.
The edge $p(i) \to i$ carries the direct causal effect $\lambda_{p(i)i}$, which we write as $\lambda_i$ for short and simply call the \emph{effect} on node $i$.
The structural equations are
\[
  V_0 = \varepsilon_0, \qquad V_i = \lambda_i V_{p(i)} + \varepsilon_i \quad (i \geq 1),
\]
where the error terms $\varepsilon_0, \ldots, \varepsilon_n$ have mean zero and a positive definite covariance matrix $\Omega = (\omega_{ij})$.
The set $B$ of bidirected edges states where errors may be correlated: $\omega_{ij} = 0$ for all $i \neq j$ with $i \bidirected j \notin B$.
We call such an unordered pair $\{i,j\}$ a \emph{missing pair} or, because it is a missing bidirected edge, a \emph{missing edge}.
The nodes $i$ and $j$ are then \emph{missing partners} of each other.
We write $\Miss$ for the set of all missing pairs, including those with the root.
Let $\Lambda$ be the $(n{+}1) \times (n{+}1)$ matrix whose only nonzero entries are $\Lambda_{p(i),i} = \lambda_i$.
Then the covariance matrix of $V = (V_0, \ldots, V_n)$ is
\begin{equation}\label{eq:sigma}
  \Sigma = (I - \Lambda)^{-T}\, \Omega\, (I - \Lambda)^{-1}
\end{equation}
\citep{foygel2012halftrek}.
Only second moments matter, so no distributional assumption beyond finite variances is needed.

\paragraph{Ancestors and treks.}
As in \citet{pearl2009causality}, every node is an ancestor of itself: $\An(x)$ is the set of nodes on the directed path from the root $0$ to $x$, both included.
The \emph{proper} ancestors of $x$ are the ancestors other than $x$ itself; for $x \geq 1$, they are the nodes of $\An(p(x))$.
If $s$ is a (proper) ancestor of $x$, we call $x$ a (proper) \emph{descendant} of $s$.
For $s \in \An(x)$ we let $L(s,x)$ be the product of the effects along the directed path from $s$ to $x$, with $L(x,x) = 1$.
Inserting the structural equations into each other gives $V_x = \sum_{s \in \An(x)} L(s,x)\, \varepsilon_s$.
This implies the trek rule \citep{wright1934method} for trees,
\begin{equation}\label{eq:trek}
  \sigma_{xy} = \sum_{s \in \An(x)} \sum_{t \in \An(y)} L(s,x)\, L(t,y)\, \omega_{st}
\end{equation}
\citep[Lemma~3]{vanderzander2022tree}.
Every term of this sum that is not zero belongs to a \emph{trek}, a walk that goes from $x$ up to an ancestor $s$, crosses the bidirected edge $s \bidirected t$ if $s \neq t$, and goes down from $t$ to $y$.

\paragraph{Generic identifiability.}
The parameters are $\theta = (\lambda, \Omega)$, where $\lambda \in \R^n$ and $\Omega$ is positive definite with $\omega_{ij} = 0$ for all $\{i,j\} \in \Miss$; we write $\Theta$ for the set of all such $\theta$.
The next two definitions follow \citet{drton2011global}.
A property holds \emph{generically} if there is a polynomial $f \not\equiv 0$ in the parameters, i.e., a polynomial that is not the zero polynomial, such that the property holds for every $\theta \in \Theta$ with $f(\theta) \neq 0$.
(The variables of $f$ are the effects $\lambda_i$ and the covariances $\omega_{ij}$ that can be different from zero, where $\omega_{ij}$ and $\omega_{ji}$ are the same variable.)
The zero set of a nonzero polynomial has Lebesgue measure zero \citep{okamoto1973distinctness}, so generic properties hold almost everywhere.
For $\theta \in \Theta$, the \emph{fiber} $\mathcal{F}(\theta) = \{ \theta' \in \Theta : \Sigma(\theta') = \Sigma(\theta) \}$ contains all parameters that are observationally equivalent to $\theta$.

Following \citet{vanderzander2022tree}, we count the different values that the effect $\lambda'_i$ takes when $\theta' = (\lambda', \Omega')$ runs over the fiber $\mathcal{F}(\theta)$.
We write $\IDSCORE{\lambda_i} = k$ for $k \in \{1, 2, \ldots\}$ if there are generically exactly $k$ different values, and $\IDSCORE{\lambda_i} = \infty$ if there are generically infinitely many.
We call these values the \emph{solutions} of $\lambda_i$ and $\IDSCORE{\lambda_i}$ the \emph{number of solutions}.
The effect $\lambda_i$ is \emph{uniquely identifiable} if $\IDSCORE{\lambda_i} = 1$, \emph{2-identifiable} if $\IDSCORE{\lambda_i} = 2$, and \emph{not identifiable} if $\IDSCORE{\lambda_i} = \infty$.
Our results imply that every effect in a tree-shaped model falls into exactly one of these three cases.

One of the solutions is the value $\lambda_i$ that belongs to the parameters $\theta$ themselves.
We call it the \emph{primary} solution, and we call all other solutions \emph{secondary}.
These names only say which solution belongs to the parameters $\theta$ that we started with.
All solutions explain $\Sigma$ equally well, and if we started with the parameters of a secondary solution, that solution would be the primary one.
In the same way, we call the effects $\lambda$ that belong to $\theta$ the \emph{primary effects}.

\paragraph{The equation system.}
For candidate effects $\lambda' \in \R^n$, consider the \emph{residuals} $R_0 = V_0$ and $R_i(\lambda') = V_i - \lambda'_i V_{p(i)}$ for $i \geq 1$.
For the primary effects, the residuals are the error terms, $R_i(\lambda) = \varepsilon_i$.
The following lemma restates Lemmas~4 and~5 of \citet{vanderzander2022tree}, which build on \citet{foygel2012halftrek}.
It says that candidate effects $\lambda'$ are consistent with $\Sigma$ if and only if their residuals are uncorrelated wherever the model assumes uncorrelated errors.

\begin{restatable}{lemma}{lemequations}\label{lem:equations}
Let $\theta \in \Theta$ and let $\Sigma = \Sigma(\theta)$.
The map $(\lambda', \Omega') \mapsto \lambda'$ is a bijection from $\mathcal{F}(\theta)$ onto the set of all $\lambda' \in \R^n$ with
\begin{equation}\label{eq:residuals}
  \Cov\big(R_i(\lambda'), R_j(\lambda')\big) = 0 \quad \text{for all } \{i,j\} \in \Miss .
\end{equation}
In terms of $\Sigma$, the equation of a missing pair $\{i,j\}$ with $i, j \geq 1$ reads
\begin{equation*}\tag{3a}\label{eq:pairij}
  \sigma_{ij} - \lambda'_i\, \sigma_{p(i)j} - \lambda'_j\, \sigma_{i\,p(j)} + \lambda'_i \lambda'_j\, \sigma_{p(i)p(j)} = 0,
\end{equation*}
and the equation of a missing pair $\{0, j\}$ reads
\begin{equation*}\tag{3b}\label{eq:pair0j}
  \sigma_{0j} - \lambda'_j\, \sigma_{0\,p(j)} = 0 .
\end{equation*}
\end{restatable}

So $\IDSCORE{\lambda_i}$ is the number of different values that $\lambda'_i$ takes, for generic $\theta$, among the solution vectors $\lambda' = (\lambda'_1, \ldots, \lambda'_n)$ of the system~\eqref{eq:residuals}.
Thus our goal is to solve the system~\eqref{eq:residuals}, i.e., the equations~\eqref{eq:pairij} and~\eqref{eq:pair0j}.

\paragraph{Instrumental variables.}
The equations~\eqref{eq:pair0j} of the missing pairs $\{0,j\}$ are easy to solve, because each of them contains only one unknown, $\lambda'_j$.

\begin{definition}\label{def:instrumented}
A node $j \geq 1$ is \emph{instrumented} if $\{0,j\}$ is a missing pair, i.e., if $0 \bidirected j \notin B$.
\end{definition}

We call the bidirected edges $0 \bidirected j$ between the root and the other nodes the \emph{root edges}.
So a node is instrumented if and only if its root edge is missing.

For an instrumented node $j$, the root is an instrumental variable: equation~\eqref{eq:pair0j} gives $\lambda'_j = \sigma_{0j}/\sigma_{0\,p(j)}$ \citep[Corollary~1]{vanderzander2022tree}.
Here, $\sigma_{0\,p(j)}$ is generically nonzero: by the trek rule~\eqref{eq:trek}, it contains the term $L(0,p(j))\, \omega_{00}$, which cannot cancel because $\omega_{00}$ occurs in no other term.
So $\lambda'_j$ has the same value in all solution vectors, namely the primary effect $\lambda_j$, and $\IDSCORE{\lambda_j} = 1$ (Lemma~\ref{lem:instrumented}).
Since instrumental variables are well understood \citep{wright1928tariff,bowden1984instrumental}, it remains to solve the equations~\eqref{eq:pairij} of the missing pairs $\{i,j\}$ with $i, j \geq 1$.
In these equations, the value $\lambda'_j = \lambda_j$ is already known for every instrumented node~$j$.

\section{A Linear System}\label{sec:linear}

To count the solutions, we have to find out whether there are secondary solutions besides the primary one, and how many.
If there are none, $\Sigma$ determines the effect.
If there are infinitely many, almost every real number is a solution (Section~\ref{sec:compute}), so $\Sigma$ tells us almost nothing about the effect.

The equations~\eqref{eq:pairij} contain products $\lambda'_i \lambda'_j$.
In this section, we describe all solutions relative to the primary one: we rescale the variables and change the unknowns so that the equations become linear.
We do not have to know the primary effects for this, because the criterion that we derive from the linear equations in Section~\ref{sec:count} only uses the graph.
If an effect has only one or two solutions, Section~\ref{sec:compute} computes them from $\Sigma$.

\paragraph{Rescaling.}
Generically, all effects are nonzero.
Let $\ell_x = L(0,x)$ be the product of the effects along the directed path from the root to $x$, and divide every variable $V_x$ by $\ell_x$.
Since $\ell_x = \lambda_x \ell_{p(x)}$, the structural equation $V_x = \lambda_x V_{p(x)} + \varepsilon_x$ becomes
\[
  \frac{V_x}{\ell_x} = \frac{V_{p(x)}}{\ell_{p(x)}} + \frac{\varepsilon_x}{\ell_x} .
\]
So the rescaled variables form a model with the same graph in which all effects are $1$.
If the parameters of the original model are generic, then so are the error covariances $\omega_{ij}/(\ell_i \ell_j)$ of the rescaled model.
Moreover, $\lambda'$ solves the system~\eqref{eq:residuals} of the original model if and only if the numbers $\lambda'_i/\lambda_i$ solve the system~\eqref{eq:residuals} of the rescaled model (Lemma~\ref{lem:rescale}).
Hence every effect has the same number of solutions in both models, and from now on we assume that all primary effects are $1$.
Then every variable is the sum of the errors of its ancestors (including its own error), $V_x = \sum_{s \in \An(x)} \varepsilon_s$.

\paragraph{Shifting the unknowns.}
Write a solution vector as $\lambda' = 1 + \mu$, i.e., $\lambda'_i = 1 + \mu_i$, so that $\mu_i$ is the deviation from the primary effect.
Since $V_i - V_{p(i)} = \varepsilon_i$, the residuals become $R_i(\lambda') = \varepsilon_i - \mu_i V_{p(i)}$ for $i \geq 1$.
We insert them into the equation $\Cov(R_i(\lambda'), R_j(\lambda')) = 0$ of a missing pair $\{i,j\}$ with $i, j \geq 1$, and expand the covariance:
\begin{align*}
  &\Cov(\varepsilon_i - \mu_i V_{p(i)},\, \varepsilon_j - \mu_j V_{p(j)}) \\
  &\quad = \omega_{ij} - \mu_j \Cov(\varepsilon_i, V_{p(j)}) - \mu_i \Cov(\varepsilon_j, V_{p(i)}) \\
  &\quad\phantom{{}={}} + \mu_i \mu_j\, \sigma_{p(i)p(j)} .
\end{align*}
Here, $\omega_{ij} = \Cov(\varepsilon_i, \varepsilon_j)$ is zero, because the pair $\{i,j\}$ is missing.
We denote the other two covariances by $a_{ij}$ and $a_{ji}$, where
\begin{equation}\label{eq:a}
  a_{ij} = \Cov(\varepsilon_i, V_{p(j)}) = \sum_{s \in \An(p(j))} \omega_{is}
\end{equation}
is the covariance between the error of $i$ and the parent of $j$.
(In the language of \citet{foygel2012halftrek}, this is a sum over the half-treks from $i$ to $p(j)$, i.e., over the treks that do not go up at the beginning.)
So the equation of the missing pair $\{i,j\}$ becomes (Lemma~\ref{lem:shifted})
\begin{equation}\label{eq:Eij}
  \sigma_{p(i)p(j)}\, \mu_i \mu_j - a_{ij}\, \mu_j - a_{ji}\, \mu_i = 0.
\end{equation}
The primary effects correspond to the solution $\mu = 0$, and every solution has $\mu_j = 0$ for all instrumented nodes $j$.

The equations of some missing pairs carry no additional information.
To see which ones, we have to know which of the covariances $a_{ij}$ are identically zero.
The next lemma, which restates Lemma~6 of \citet{vanderzander2022tree}, shows how to read this off the graph.

\begin{restatable}{lemma}{lemazero}\label{lem:azero}
$a_{ij}$ is the zero polynomial if and only if no node $s \in \An(p(j))$ equals $i$ or is joined to $i$ by a bidirected edge.
In particular, $a_{ij} \not\equiv 0$ whenever $i$ is not instrumented.
\end{restatable}

\begin{definition}\label{def:H}
A missing pair $\{i,j\}$ with $i, j \geq 1$ has \emph{rank two} if $a_{ij} \not\equiv 0$ and $a_{ji} \not\equiv 0$.
We write $\cH$ for the graph with node set $\{1, \ldots, n\}$ whose edges are the missing pairs of rank two.
\end{definition}

This notion of rank is due to \citet{gupta2024tree}, who consider the rank of the $2 \times 2$ coefficient matrix of the equation of a missing pair.
For~\eqref{eq:Eij}, this matrix has the entries $\sigma_{p(i)p(j)}$, $-a_{ij}$, $-a_{ji}$, and $0$, so its determinant is $-a_{ij}a_{ji}$, which is nonzero if and only if $a_{ij}$ and $a_{ji}$ are both nonzero.
They also showed that the other missing pairs carry no additional information.
If, say, $a_{ij} \equiv 0$, then $i$ is instrumented by Lemma~\ref{lem:azero}, so $\mu_i = 0$, and~\eqref{eq:Eij} holds for every value of $\mu_j$.

\paragraph{Inverting the unknowns.}
We only have to consider the equations of the edges of $\cH$, and different connected components of $\cH$ have no unknowns in common.
Consider the unknowns $\mu_v$ of one connected component $K$.
They are either all zero or all nonzero.
Indeed, if $\mu_i = 0$, then~\eqref{eq:Eij} reads $a_{ij}\mu_j = 0$ for every neighbor $j$ of $i$ in $\cH$.
Since $a_{ij}$ is generically nonzero, we get $\mu_j = 0$, then the same for the neighbors of $j$, and so on.
If all $\mu_v$ are nonzero, we can use their reciprocals $\zeta_v = 1/\mu_v$ as new unknowns.
Dividing~\eqref{eq:Eij} by $\mu_i \mu_j$ then gives the equation~\eqref{eq:linear} below, which is linear in the new unknowns:

\begin{restatable}{theorem}{thmreduction}\label{thm:reduction}
Let all primary effects be $1$.
Generically, $\lambda' \in \R^n$ solves the system~\eqref{eq:residuals} if and only if the following holds for every connected component $K$ of $\cH$:
\begin{compactenum}[(a)]
\item If $K$ contains an instrumented node, then $\lambda'_v = 1$ for all $v \in K$.
\item If $K = \{v\}$ and $v$ is not instrumented, then $\lambda'_v$ can be any real number.
\item Otherwise, either $\lambda'_v = 1$ for all $v \in K$, or $\lambda'_v = 1 + 1/\zeta_v$ for all $v \in K$, where the numbers $\zeta_v$ are nonzero and satisfy the linear system
\begin{equation}\label{eq:linear}
  a_{ij}\, \zeta_i + a_{ji}\, \zeta_j = \sigma_{p(i)p(j)}
\end{equation}
for all edges $\{i,j\}$ of $K$.
\end{compactenum}
Hence, for all $v \in K$, $\IDSCORE{\lambda_v} = 1$ in case (a), and $\IDSCORE{\lambda_v} = \infty$ in case (b).
\end{restatable}

So we can treat the components separately.
Case (a) is the known propagation of instrumental variables along missing edges \citep[Corollary~2]{vanderzander2022tree}, and \citet{gupta2024tree} already decided identifiability component by component.
The new part is the linear system in case (c).

We call a solution $\zeta$ of the linear system~\eqref{eq:linear} \emph{valid} if all values $\zeta_v$ are nonzero, and \emph{invalid} otherwise.
(An invalid solution would correspond to $\lambda'_v = \infty$ for some node $v$.)
Every valid solution yields secondary solutions for the effects on the nodes of $K$, namely $\lambda'_v = 1 + 1/\zeta_v$.
The nodes of $K$ cannot choose independently between the primary value $1$ and the secondary value $1 + 1/\zeta_v$: either all of them take the primary value, or all of them take the secondary value.
Hence $\lambda_v$ has two solutions if the linear system has exactly one valid solution, and only one solution if the linear system has no valid solution.

\paragraph{Views.}
To count the solutions of the linear system, we will have to find its redundant equations.
For this, we need to know which of its coefficients $a_{ij}$ are equal.
By~\eqref{eq:a}, the coefficient $a_{ij}$ of $\zeta_i$ in~\eqref{eq:linear} is the sum of $\omega_{is}$ over all proper ancestors $s$ of $j$.
Let us go up the tree from $j$ until we reach the first node $w$ that is not a missing partner of $i$.
All nodes $s$ that we pass before $w$ are missing partners of $i$, so their terms $\omega_{is}$ are zero.
What remains is the sum over all ancestors of $w$, i.e., $\Cov(\varepsilon_i, V_w)$.
This sum is the same for every node $j$ that leads to $w$.
(Further missing partners of $i$ above $w$ would contribute zero terms as well, but we do not have to look for them.)
So $a_{ij}$ only depends on $i$ and $w$:

\begin{definition}\label{def:view}
Let $i$ be a non-instrumented node, and let $j \geq 1$.
The \emph{view} of $i$ on $j$, written $\view_i(j)$, is the closest proper ancestor of $j$ that is not a missing partner of $i$.
Node $i$ \emph{sees $j$ and $k$ alike} if $\view_i(j) = \view_i(k)$; otherwise, it sees them \emph{differently}.
\end{definition}

The view always exists: the root is a proper ancestor of $j$, and it is not a missing partner of $i$, because $i$ is not instrumented.
Example~\ref{ex:path} below determines the views in a small model.

\begin{restatable}{lemma}{lemviews}\label{lem:views}
Let $i$ be a non-instrumented node.
If $w = \view_i(j)$, then $a_{ij} = \Cov(\varepsilon_i, V_w)$.
For different nodes $w$ that are not missing partners of $i$, the polynomials $\Cov(\varepsilon_i, V_w)$ are linearly independent over $\R$.
In particular, $a_{ij} = a_{ik}$ if and only if $i$ sees $j$ and $k$ alike.
\end{restatable}

\section{Counting Equations}\label{sec:count}

From now on, $K$ is a component of $\cH$ with at least two nodes and without instrumented nodes, i.e., case~(c) of Theorem~\ref{thm:reduction}.
We write $|K|$ for the number of nodes of $K$.
The linear system~\eqref{eq:linear} of $K$ has $|K|$ unknowns, one unknown $\zeta_v$ for every node $v$ of $K$, and it has one equation for every edge of $K$.
So it often has many more equations than unknowns, but some of the equations may be redundant.
We count how many of the left-hand sides are linearly independent if only constant coefficients are allowed, i.e., coefficients that do not depend on the parameters.
We show that this number can be read off a graph, and that, with one exception, it decides how many solutions there are.

\paragraph{Redundant equations.}
An equation is redundant if it is a linear combination of other equations.
So we look for linear dependencies among the equations, and we first consider only their left-hand sides.
Let $y$ assign a real number $y_{uv}$ to every edge $\{u,v\}$ of $K$.
We call $y$ a \emph{constant dependency} if the left-hand sides of~\eqref{eq:linear}, multiplied by these numbers, add up to zero for all values of the unknowns and of the parameters.
It is called constant because the numbers $y_{uv}$ must not depend on the parameters, although the coefficients $a_{uv}$ and $a_{vu}$ in~\eqref{eq:linear} do.
(There can be further dependencies, whose numbers change with the parameters; we come back to them after Lemma~\ref{lem:rhs}.)

We now characterize the constant dependencies.
In the equation of the edge $\{u,v\}$, the unknown $\zeta_v$ has the coefficient $a_{vu}$.
So $y$ is a constant dependency if and only if every node $v$ of $K$ satisfies
\begin{equation}\label{eq:dependency}
  \sum_{u} y_{uv}\, a_{vu} \equiv 0,
\end{equation}
where the sum is over the neighbors $u$ of $v$ in $K$.
By Lemma~\ref{lem:views}, neighbors that $v$ sees alike have the same coefficient $a_{vu}$, and the coefficients that belong to different views are linearly independent.
The latter means that a linear combination of them with real numbers is identically zero only if all these numbers are zero.
Hence~\eqref{eq:dependency} holds if and only if, for every view $w$ of $v$, the numbers $y_{uv}$ of the neighbors $u$ with $\view_v(u) = w$ add up to zero.
This condition does not contain the parameters anymore.
To state it as a condition on the nodes of a graph, we split every node of $K$ into copies, one for each of its views:

\begin{definition}\label{def:viewgraph}
The \emph{view graph} $\hat K$ of $K$ has a node $(v,w)$ for every node $v$ of $K$ and every node $w$ that is the view of $v$ on at least one of its neighbors in $K$.
Every edge $\{u,v\}$ of $K$ becomes one edge of $\hat K$, which joins $(u, \view_u(v))$ and $(v, \view_v(u))$.
\end{definition}

\begin{figure}[t]
\centering
\begin{tikzpicture}[scale=0.82, every node/.style={circle, draw, inner sep=0.5pt, minimum size=4.6mm, font=\scriptsize}]
  \begin{scope}
    \foreach \i in {0,...,4} \node (t\i) at (0,3.9-0.98*\i) {\i};
    \foreach \i/\j in {0/1,1/2,2/3,3/4} \draw[->] (t\i)--(t\j);
    \foreach \j/\o/\e/\l in {1/236/124/1.3,2/214/142/1,3/194/156/1,4/174/168/1.05} \draw[bidi] (t0) to[out=\o, in=\e, looseness=\l] (t\j);
    \draw[bidi] (t1) to[out=-10, in=10, looseness=0.95] (t4);
    \draw[bidi] (t2) to[out=-54, in=54, looseness=1.3] (t3);
    \node[draw=none, fill=none] at (0,-0.75) {\scriptsize (a)};
  \end{scope}
  \begin{scope}[xshift=1.9cm]
    \node (a1) at (0,2.7) {1}; \node (a2) at (1.4,2.7) {2}; \node (a3) at (0,1.2) {3}; \node (a4) at (1.4,1.2) {4};
    \draw (a1)--(a2)--(a4)--(a3)--(a1);
    \node[draw=none, fill=none] at (0.7,-0.75) {\scriptsize (b)};
  \end{scope}
  \begin{scope}[xshift=4.65cm, every node/.style={rounded corners=2mm, draw, inner sep=2pt, minimum size=4.6mm, font=\scriptsize}]
    \node (b20) at (0,2.7) {$(2,0)$}; \node (b1) at (1.5,2.7) {$(1,1)$}; \node (b30) at (3.0,2.7) {$(3,0)$};
    \node (b23) at (0,1.2) {$(2,3)$}; \node (b4) at (1.5,1.2) {$(4,1)$}; \node (b33) at (3.0,1.2) {$(3,3)$};
    \draw (b20)--(b1)--(b30); \draw (b23)--(b4)--(b33);
    \node[draw=none, fill=none] at (1.5,-0.75) {\scriptsize (c)};
  \end{scope}
\end{tikzpicture}
\caption{Example~\ref{ex:path}. (a) The model with the path $0 \to 1 \to 2 \to 3 \to 4$ (solid) and all bidirected edges (dashed) except for the cycle $1 \bidirected 2 \bidirected 4 \bidirected 3 \bidirected 1$. (b) The component $K$, whose edges are the missing bidirected edges. (c) Its view graph $\hat K$, in which $(v,w)$ is the copy of node $v$ for the view $w$: nodes $2$ and $3$ have two views and are split, whereas nodes $1$ and $4$ have only one view.}
\label{fig:viewgraph}
\end{figure}
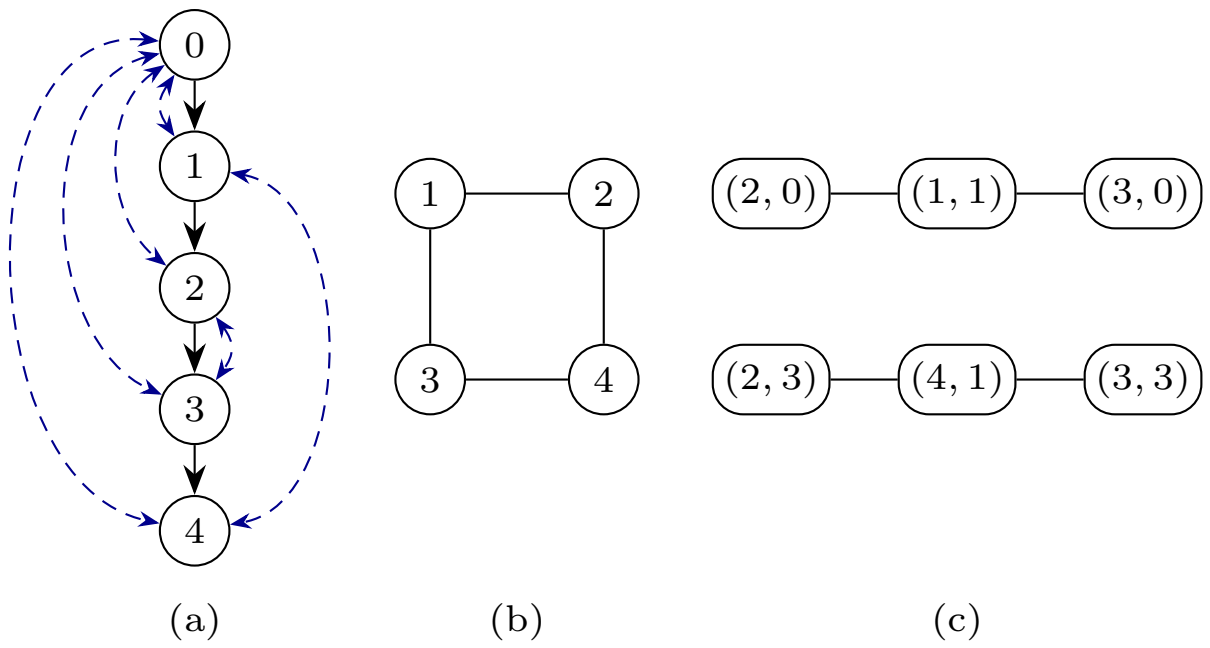

Figure~\ref{fig:viewgraph} shows an example.
The edges of $\hat K$ at the node $(v,w)$ correspond to the edges $\{u,v\}$ of $K$ with $\view_v(u) = w$.
So a constant dependency is an assignment of real numbers to the edges of $\hat K$ such that, at every node of $\hat K$, the numbers of its edges add up to zero.
This is one linear condition for every node of $\hat K$.
To find out how many linearly independent constant dependencies there are, we need to know how many of these conditions are independent of each other.

Recall that a graph is \emph{bipartite} if its nodes can be divided into two \emph{sides} such that every edge joins nodes of different sides.
In a bipartite connected component, one condition follows from the others.
Every edge has one endpoint on each side.
So if we add up the sums at all nodes of one side, we get the sum of all numbers in the component, and the other side gives the same total.
It is well known that there are no other redundant conditions \citep[Theorem~8.2.1]{godsil2001algebraic}.
So for every graph $G$, the number of independent conditions is
\begin{align*}
  \rk(G) = {} & \text{number of nodes of } G \\
  & {} - \text{number of bipartite components of } G ,
\end{align*}
where the components are the connected components of $G$.
(The notation $\rk$ stands for the rank of the incidence matrix of $G$, which has one row for every edge, one column for every node, the entry $1$ if the node is an endpoint of the edge, and the entry $0$ otherwise.
Its rank equals this number, see Appendix~\ref{app:graphs}.)

\begin{restatable}{lemma}{lemdimension}\label{lem:dimension}
Let $E(K)$ be the set of edges of $K$.
The constant dependencies form a real vector space of dimension $|E(K)| - \rk(\hat K)$.
\end{restatable}

(The trivial choice $y = 0$ is always a constant dependency, but as the zero vector of this space, it does not contribute to the dimension.)
A constant dependency $y \neq 0$ makes one of the equations with $y_{uv} \neq 0$ redundant, but only if it also holds for the right-hand sides, i.e., if the right-hand sides of~\eqref{eq:linear}, multiplied by the same numbers $y_{uv}$, add up to zero as well.
Lemma~\ref{lem:rhs} below shows that this is always the case if $\rk(\hat K) \leq |K|$.
Then we can remove $|E(K)| - \rk(\hat K)$ redundant equations, and $\rk(\hat K)$ equations remain for the $|K|$ unknowns.
If $\rk(\hat K) > |K|$, a constant dependency can fail for the right-hand sides, and then the equations contradict each other (Example~\ref{ex:wheel}).

\paragraph{The criterion.}
We compare $\rk(\hat K)$, the number of left-hand sides that are linearly independent with respect to constant coefficients, with the number $|K|$ of unknowns.
(This count can be larger than $|K|$, although for given parameters, at most $|K|$ left-hand sides in $|K|$ unknowns can be linearly independent.
In this case, there are further dependencies whose numbers change with the parameters.
They are not constant dependencies, so $\rk(\hat K)$ ignores them.)

One expects that the linear system has infinitely many solutions if $\rk(\hat K) < |K|$, exactly one solution if $\rk(\hat K) = |K|$, and no solution if $\rk(\hat K) > |K|$.
Since the primary value is always a solution as well, every effect $\lambda_v$ with $v \in K$ should then have infinitely many, two, or one solution, respectively.
This expectation is correct, with one exception: if $\rk(\hat K) = |K|$ and $K$ is bipartite, the only solution of the linear system can be invalid.
Then every effect $\lambda_v$ with $v \in K$ has only one solution instead of two.

To find out when this happens, we count again, but split only one side of $K$.
Let $K$ be bipartite with the sides $X$ and $Y$.
Let $\hat K^X$ be the graph in which only the nodes of $X$ are split into their copies, i.e., every edge $\{x,u\}$ of $K$ with $x \in X$ and $u \in Y$ becomes an edge that joins $(x, \view_x(u))$ and $u$.
If we split no node at all, we get $\rk(K) = |K| - 1$, because $K$ is connected and bipartite.
We say that the side $X$ \emph{switches} if $\rk(\hat K^X) \geq |K|$, i.e., if splitting the nodes of $X$ alone already increases the count.
In the same way, $\hat K^Y$ is the graph in which only the nodes of $Y$ are split, and the side $Y$ \emph{switches} if $\rk(\hat K^Y) \geq |K|$.

\begin{restatable}{theorem}{thmcount}\label{thm:count}
Let $K$ be a component of $\cH$ with at least two nodes and without instrumented nodes.
Then $\rk(\hat K) \geq |K| - 1$, and the following holds for all $v \in K$.
\begin{compactenum}[(a)]
\item If $\rk(\hat K) = |K| - 1$, then $\IDSCORE{\lambda_v} = \infty$.
\item If $\rk(\hat K) = |K|$, then $\IDSCORE{\lambda_v} = 2$ if $K$ is not bipartite or both sides of $K$ switch, and $\IDSCORE{\lambda_v} = 1$ otherwise.
\item If $\rk(\hat K) > |K|$, then $\IDSCORE{\lambda_v} = 1$.
\end{compactenum}
\end{restatable}

In case (a), the solutions of the linear system form a line, and every unknown is zero at only one point of this line, so infinitely many of these solutions are valid.
In case (b), the linear system has exactly one solution.
If this solution is valid, it yields a secondary value for every effect $\lambda_v$ with $v \in K$, besides the primary one.
It is invalid if and only if $K$ is bipartite and one of its sides does not switch.
Then $\zeta_v = 0$ for one or more nodes $v$ of the other side, possibly for all of them.
In case (c), the equations contradict each other, or their only solution is invalid (Example~\ref{ex:both} shows that both occur).

So we only have to count: if $K$ is bipartite in case (b), we count two more times, and $\IDSCORE{\lambda_v} = 2$ if and only if $\rk(\hat K^X) = \rk(\hat K^Y) = |K|$.
(Both numbers are at most $\rk(\hat K)$, because splitting more nodes does not decrease the count, see Lemma~\ref{lem:orthogonal}.)
The following lemma shows which property of $K$ makes a side switch:

\begin{restatable}{lemma}{lemswitch}\label{lem:switch}
Let $K$ be bipartite.
A side $X$ of $K$ switches if and only if $K$ has a cycle on which at least one node of $X$ sees its two neighbors differently.
\end{restatable}

This explains the name: when we walk along such a cycle and pass this node, we switch from one of its copies to another one, so the cycle is cut there if we split the nodes of $X$.
If $X$ does not switch, then splitting the nodes of $X$ cuts no cycle of $K$.

\begin{example}\label{ex:path}
Consider the path $0 \to 1 \to 2 \to 3 \to 4$, in which all bidirected edges are present except for a cycle.
First, let the missing cycle be $1 \bidirected 2 \bidirected 4 \bidirected 3 \bidirected 1$ (Figure~\ref{fig:viewgraph}).
Then nodes $1$ and $4$ have the missing partners $2$ and $3$, and nodes $2$ and $3$ have the missing partners $1$ and $4$.
The proper ancestors of node $3$ are the nodes $2$, $1$, and $0$.
Node $2$ is a missing partner of nodes $1$ and $4$, but node $1$ is not (no node is its own missing partner).
So the view of nodes $1$ and $4$ on node $3$ is node $1$, i.e., $\view_1(3) = \view_4(3) = 1$.
In the same way, $\view_1(2) = \view_4(2) = 1$.
Thus nodes $1$ and $4$ see their two neighbors alike, and each of them has only one copy.
In contrast, $\view_2(1) = \view_3(1) = 0$, but $\view_2(4) = \view_3(4) = 3$.
So nodes $2$ and $3$ are split into two copies each.
The view graph has six nodes and two bipartite components, so $\rk(\hat K) = 4 = |K|$, and the linear system has exactly one solution.
However, $K$ is bipartite with the sides $X = \{1,4\}$ and $Y = \{2,3\}$, so we count again for each side.
If we only split the nodes of $Y$, we already get $\hat K$, so $\rk(\hat K^Y) = 4$, and $Y$ switches.
But if we only split the nodes of $X$, nothing changes, so $\rk(\hat K^X) = \rk(K) = 3 < |K|$, and $X$ does not switch.
Therefore, the solution is invalid, and $\IDSCORE{\lambda_v} = 1$ for all four effects.

Now let the missing cycle be $1 \bidirected 3 \bidirected 2 \bidirected 4 \bidirected 1$ instead.
Then all nodes see their two neighbors alike, so $\hat K$ is a cycle with four nodes like $K$ itself.
Hence $\rk(\hat K) = 4 - 1 = |K| - 1$, and no effect is identifiable.

The only other cycle through all four nodes is $1 \bidirected 2 \bidirected 3 \bidirected 4 \bidirected 1$.
If this cycle is missing, all nodes see their two neighbors differently.
So $\hat K$ consists of four paths with two nodes each, and $\rk(\hat K) = 8 - 4 = |K|$.
If we only split the side $\{1,3\}$ or only the side $\{2,4\}$, we get two paths with three nodes each, and the count is $6 - 2 = |K|$ again.
So both sides switch, and $\IDSCORE{\lambda_v} = 2$ for all four effects.
All three results agree with the enumeration of \citet{vanderzander2022tree}.
\end{example}

\paragraph{Why counting is enough.}
There are three reasons why the theorem is not obvious, and its proof in Appendix~\ref{app:count} has three corresponding parts.
First, a constant dependency need not hold for the right-hand sides (Example~\ref{ex:wheel}).
We have to show that it does hold in the cases (a) and (b) (Appendix~\ref{app:rhs}):

\begin{restatable}{lemma}{lemrhs}\label{lem:rhs}
Let $\rk(\hat K) \leq |K|$.
Then every constant dependency $y$ also holds for the right-hand sides of~\eqref{eq:linear}, i.e., $\sum_{\{u,v\} \in E(K)} y_{uv}\, \sigma_{p(u)p(v)} \equiv 0$.
\end{restatable}

The proof writes this sum as a linear combination of the error covariances $\omega_{qs}$ and shows that all coefficients are zero.
Suppose that the coefficient of $\omega_{qs}$ is not zero for some $q \neq s$; then both nodes belong to $K$.
(The case $q = s$ needs a separate argument.)
Then we change the numbers $y_{uv}$ by replacing the proper descendants of $q$ by $q$ itself: whenever an endpoint $u$ of an edge $\{u,v\}$ of $K$ is a proper descendant of $q$, we subtract $y_{uv}$ from the number at the edge $\{u,v\}$ and add it to the number at the pair $\{q,v\}$.
(If $\{q,v\}$ is not an edge of $K$, then all numbers that we add at this pair cancel each other.)
At every node of $K$, the new numbers still add up to zero, but condition~\eqref{eq:dependency} now fails at $q$, and only there.
This step relies on the tree: the sets of descendants of two nodes are either disjoint, or one contains the other.
If we replace the descendants of $s$ instead, condition~\eqref{eq:dependency} fails at $s$, and only there.
Since these two failures occur at different nodes, splitting the nodes of $K$ adds at least two independent conditions.
But for $\rk(\hat K) \leq |K|$, it adds at most one, a contradiction.

Second, dependencies whose numbers change with the parameters can make further equations redundant.
(In Example~\ref{ex:both}, there is a linear system with six equations and five unknowns that has a solution, so one of the equations must be redundant, although $0$ is the only constant dependency.)
In the cases (b) and (c), we have to show that enough equations remain to determine all unknowns, i.e., that $|K|$ of the left-hand sides are linearly independent for generic parameters (Appendix~\ref{app:rank}).

For this, we write the linear system as a matrix with one row for every edge and one column for every unknown, and we show that some $|K|$ rows of this matrix have a nonzero determinant.
Such a determinant is a polynomial in the parameters, so it is enough to find one monomial that has a nonzero coefficient (Lemma~\ref{lem:minor}).
We get such a monomial if we choose a suitable parameter from every column.
From the column of $\zeta_v$, we can choose the parameter $\omega_{v0}$, which is the covariance between the errors of $v$ and of the root.
It only occurs in this column, where it has the coefficient $1$ in the rows of all edges at $v$.
So if we choose $\omega_{v0}$ for every node $v$, the coefficient of the product of these parameters is a determinant of a submatrix of the incidence matrix of $K$.
If $K$ is not bipartite, the incidence matrix has the rank $|K|$, so this determinant is not zero for suitable rows.

If $K$ is bipartite, the incidence matrix only has the rank $|K| - 1$, and we also use the other parameters.
A parameter in the column of $\zeta_v$ has the coefficient $1$ in the rows of all edges that belong to certain copies of $v$, and the coefficient $0$ in all other rows.
All of these coefficient vectors together span the same space as the columns of the incidence matrix of $\hat K$, whose rank is $\rk(\hat K) \geq |K|$.
So for some node $v$, one of them is not a linear combination of the columns of the incidence matrix of $K$, and if we choose its parameter instead of $\omega_{v0}$, we get the rank $|K|$ as well.
Hence in both cases, the columns are linearly independent, and the linear system has at most one solution.

If $K$ is not bipartite, or if both of its sides switch, we also have to show that such a solution is valid.
For this, we add the right-hand sides as another column, in which the parameter $\omega_{00}$ has the coefficient $1$ everywhere.
We can show in the same way that this column is not a linear combination of the columns of only $|K| - 1$ unknowns.
So no unknown $\zeta_v$ can be zero in a solution.
(If $K$ is bipartite, this is where we need that both sides switch: to exclude $\zeta_x = 0$ for a node $x \in X$, we omit the column of $\zeta_x$.
But in the incidence matrix, the columns of the nodes in $Y$ add up to the column with the entry $1$ everywhere, because every edge has one endpoint in $Y$.
So we need another parameter from the column of a node of $Y$, and there is a suitable one if and only if $Y$ switches.)
If, in addition, $\rk(\hat K) > |K|$, then the column of the right-hand sides is not even a linear combination of all other columns, and there is no solution.

Third, if a side $X$ does not switch, we have to show that there is no valid solution in the cases (b) and (c) (Appendix~\ref{app:side}).
Let $Y$ be the other side.
We show that $K$ has a cycle $C$ whose equations alone force $\zeta_u = 0$ for some node $u \in Y$.
Suppose for simplicity that no node of the model is instrumented.
Then there are a cycle $C$ and a node $w$ such that every node $u \in Y$ on $C$ satisfies $p(u) = w$ or $u = w$, and such that some node on $C$ sees its two neighbors differently (Lemma~\ref{lem:starcycle}).

On such a cycle, we can write down a solution.
We set $\zeta_u = 0$ for all nodes $u \in Y$ on $C$ with $p(u) = w$, and $\zeta_w = -1$ if $w$ is one of the nodes of $Y$ on $C$.
Then the equation of every edge $\{x,u\}$ of $C$ with $x \in X$ becomes $a_{xu}\, \zeta_x = \sigma_{p(x)w}$.
For $p(u) = w$, this holds because $\zeta_u = 0$, and for $u = w$, it holds because $\sigma_{p(x)p(w)} + a_{wx} = \sigma_{p(x)w}$.
Since $x$ sees its two neighbors on $C$ alike (Lemma~\ref{lem:switch}), its two equations have the same coefficient $a_{xu}$, so they are the same equation and determine $\zeta_x$.
By the second part, applied to the cycle $C$, this is the only solution of the equations of $C$.
So every solution of the whole linear system contains the same values, and since at least one of them is zero, it is invalid.
In Example~\ref{ex:path}, for instance, we have $C = K$, $Y = \{2,3\}$, and $w = 2$, so $\zeta_3 = 0$ and $\zeta_2 = -1$.

\begin{figure}[t]
\centering
\begin{tikzpicture}[scale=0.82, every node/.style={circle, draw, inner sep=0.5pt, minimum size=4.6mm, font=\scriptsize}, num/.style={draw=none, fill=none, minimum size=0mm, inner sep=1.5pt, font=\scriptsize}]
  \begin{scope}
    \node (t0) at (1.3,3.2) {0};
    \node (t4) at (0,1.75) {4}; \node (t5) at (2.6,1.75) {5}; \node (t1) at (1.3,1.75) {1};
    \node (t3) at (0.7,0.3) {3}; \node (t2) at (1.9,0.3) {2};
    \foreach \i/\j in {0/1,0/4,0/5,1/2,1/3} \draw[->] (t\i)--(t\j);
    \foreach \i/\j/\b in {0/4/35,0/3/22,0/1/35,4/3/25} \draw[bidi] (t\i) to[bend right=\b] (t\j);
    \foreach \i/\j/\b in {0/5/35,0/2/22,5/2/25} \draw[bidi] (t\i) to[bend left=\b] (t\j);
    \node[num] at (1.3,-0.75) {(a)};
  \end{scope}
  \begin{scope}[xshift=3.75cm]
    \node (k4) at (0,2.65) {4}; \node (k2) at (1.6,2.65) {2}; \node (k3) at (1.6,0.65) {3}; \node (k5) at (0,0.65) {5}; \node (k1) at (0.8,1.65) {1};
    \draw (k4) -- node[num, above] {$1$} (k2);
    \draw (k2) -- node[num, right] {$-1$} (k3);
    \draw (k3) -- node[num, below] {$1$} (k5);
    \draw (k5) -- node[num, left] {$-1$} (k4);
    \foreach \i in {2,3,4,5} \draw (k1)--(k\i);
    \node[num] at (0.8,-0.75) {(b)};
  \end{scope}
  \begin{scope}[xshift=6.65cm, every node/.style={rounded corners=2mm, draw, inner sep=2pt, minimum size=4.6mm, font=\scriptsize}]
    \node (h4) at (0,2.9) {$(4,0)$}; \node (h2) at (2.4,2.9) {$(2,0)$}; \node (h3) at (2.4,0.4) {$(3,0)$}; \node (h5) at (0,0.4) {$(5,0)$};
    \node (h10) at (0.62,1.65) {$(1,0)$}; \node (h11) at (1.78,1.65) {$(1,1)$};
    \draw (h4)--(h2)--(h3)--(h5)--(h4); \draw (h4)--(h10)--(h5); \draw (h2)--(h11)--(h3);
    \node[num] at (1.2,-0.75) {(c)};
  \end{scope}
\end{tikzpicture}
\caption{Example~\ref{ex:wheel}. (a) The model with its directed edges (solid) and bidirected edges (dashed). (b) The component $K$, whose edges are the missing bidirected edges, is a wheel with the hub $1$. The numbers at the edges of the rim, with $0$ at the other edges, are a constant dependency that does not hold for the right-hand sides. (c) Its view graph $\hat K$: only the hub has two views and is split.}
\label{fig:wheel}
\end{figure}
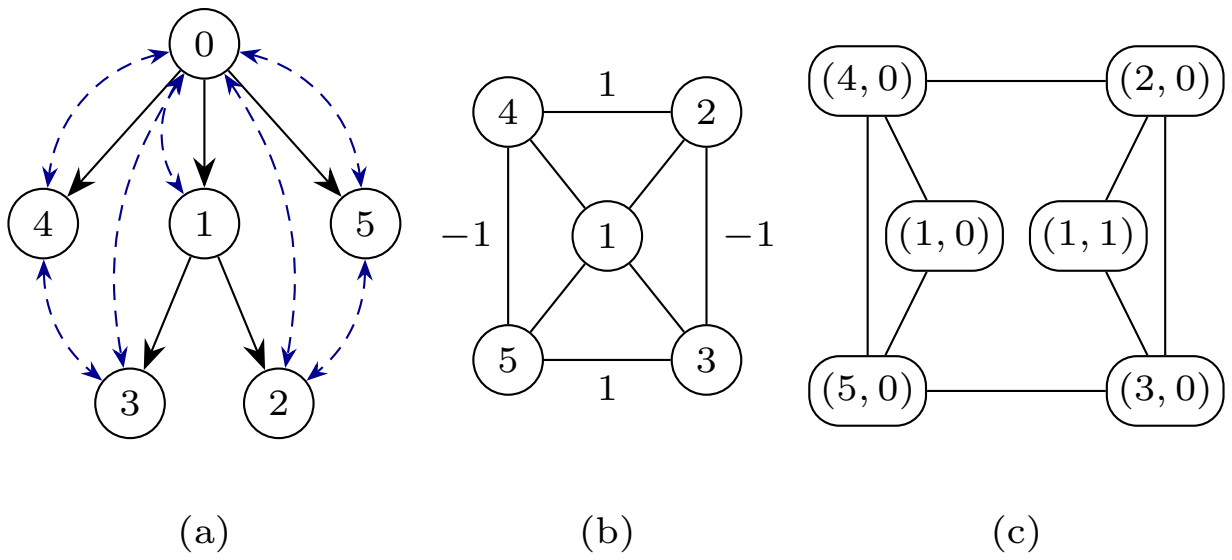

\begin{figure*}[t]
\begin{algorithm}[caption={GraphID: deciding $\IDSCORE{\lambda_v}$ for all $v$.}, label={alg:graphid}]
input: parents $p(1), \ldots, p(n)$ of a tree with root $0$; bidirected edges $B$
output: $\IDSCORE{\lambda_v} \in \{1, 2, \infty\}$ for $v = 1, \ldots, n$
foreach $i \in \{1, \ldots, n\}$ do
  $\view_i(0) \gets \bot$
  foreach $j \in \{1, \ldots, n\}$, every parent before its children, do
    if $p(j) = i$ or $p(j) \bidirected i \in B$ then $\view_i(j) \gets p(j)$ else $\view_i(j) \gets \view_i(p(j))$
$\cH \gets$ graph on $\{1, \ldots, n\}$ with an edge $\{i,j\}$ for all $i \neq j$ with $i \bidirected j \notin B$, $\view_i(j) \neq \bot$, and $\view_j(i) \neq \bot$
foreach connected component $K$ of $\cH$ do
  if some $v \in K$ has $0 \bidirected v \notin B$ then answer $1$ for $K$
  else if $|K| = 1$ then answer $\infty$ for $K$
  else
    construct $\hat K$ from $K$ and the views $\view_u(v)$
    if $\rk(\hat K) = |K| - 1$ then answer $\infty$ for $K$
    else if $\rk(\hat K) > |K|$ then answer $1$ for $K$
    else if $K$ is not bipartite then answer $2$ for $K$
    else
      construct $\hat K^X$ and $\hat K^Y$, where $X$ and $Y$ are the two sides of $K$
      if $\rk(\hat K^X) = |K|$ and $\rk(\hat K^Y) = |K|$ then answer $2$ for $K$
      else answer $1$ for $K$
\end{algorithm}
\end{figure*}

\begin{example}\label{ex:wheel}
Let $p(1) = p(4) = p(5) = 0$ and $p(2) = p(3) = 1$.
All root edges are present, and the missing pairs are $\{4,2\}$, $\{2,3\}$, $\{3,5\}$, $\{5,4\}$, $\{1,2\}$, $\{1,3\}$, $\{1,4\}$, and $\{1,5\}$.
So $K$ is a wheel with the hub $1$ and the rim $4 \bidirected 2 \bidirected 3 \bidirected 5 \bidirected 4$ (Figure~\ref{fig:wheel}).
Since node $1$ is a missing partner of all four rim nodes, the view of every rim node on each of its neighbors is the root.
Hence the numbers $1$, $-1$, $1$, and $-1$ on the edges of the rim (and $0$ on the other edges) are a constant dependency.
But for the right-hand sides, they give $\sigma_{01} - \sigma_{11} + \sigma_{10} - \sigma_{00} = -\Var(V_1 - V_0) = -\omega_{11} \neq 0$.
So the equations contradict each other, and every effect has only one solution.

The count gives the same result.
The hub has two views: $\view_1(2) = \view_1(3) = 1$ and $\view_1(4) = \view_1(5) = 0$.
Therefore, $\hat K$ has six nodes.
It is connected and not bipartite, so $\rk(\hat K) = 6 > 5 = |K|$, which is case~(c) of Theorem~\ref{thm:count}.
\end{example}

\section{The Algorithm}\label{sec:algorithm}

Algorithm~\ref{alg:graphid} evaluates the criterion.
For all nodes $i, j \geq 1$, it first computes the closest proper ancestor of $j$ that is not a missing partner of $i$.
If $i$ is not instrumented, this is the view of $i$ on $j$ (Definition~\ref{def:view}).
We also write $\view_i(j)$ for this node if $i$ is instrumented.
Then it need not exist, because all proper ancestors of $j$ can be missing partners of $i$; if so, we set $\view_i(j) = \bot$.
By Lemma~\ref{lem:azero}, $a_{ij} \not\equiv 0$ if and only if $\view_i(j) \neq \bot$, so these values show which missing pairs have rank two.
They are computed along the tree from the root downwards.

The remaining steps count nodes and bipartite connected components.
If $K$ is bipartite and $\rk(\hat K) = |K|$, the algorithm counts two more times, for the graphs $\hat K^X$ and $\hat K^Y$ of Section~\ref{sec:count}, in which only the nodes of one side are split.
In all other cases, the first count is enough.
In the listing, ``answer $k$ for $K$'' means that $\IDSCORE{\lambda_v} = k$ for all $v \in K$.

\begin{restatable}{theorem}{thmalgorithm}\label{thm:algorithm}
Algorithm~\ref{alg:graphid} computes $\IDSCORE{\lambda_v} \in \{1, 2, \infty\}$ for every $v \in \{1, \ldots, n\}$.
It is deterministic, evaluates no polynomial, and runs in time $O(n^2)$.
\end{restatable}

If the bidirected edges are given as a matrix, or if the graph is dense, i.e., has $\Theta(n^2)$ bidirected edges, then the input has size $\Theta(n^2)$, and the running time is linear in the size of the input.
For comparison, the randomized algorithm of \citet{briefs2025faster} runs in time $O(n^3 \log^2 n)$.
Algorithm~\ref{alg:graphid} decides the number of solutions, but it does not output the solutions themselves; Section~\ref{sec:compute} shows how to compute them from $\Sigma$.

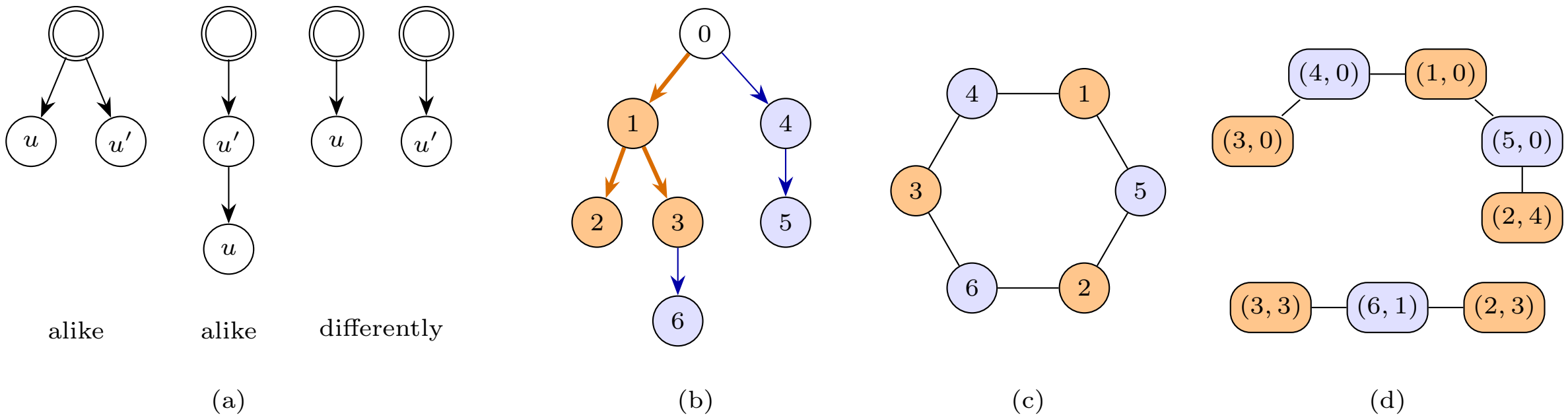
\begin{figure*}[t]
\centering
\begin{tikzpicture}[scale=0.9, every node/.style={circle, draw, inner sep=0.5pt, minimum size=5mm, font=\scriptsize},
    lab/.style={draw=none, fill=none, minimum size=0mm, inner sep=1pt, font=\scriptsize, align=center},
    yn/.style={fill=blue!12}, xn/.style={fill=orange!45}, seen/.style={double, double distance=0.8pt},
    ey/.style={->, blue!65!black}, ex/.style={->, very thick, orange!85!black},
    cp/.style={shape=rectangle, rounded corners=2mm, inner sep=2.5pt}]
  \begin{scope}
    \node[seen] (p) at (0.5,3.3) {}; \node (u) at (0,2.1) {$u$}; \node (up) at (1,2.1) {$u'$};
    \draw[->] (p)--(u); \draw[->] (p)--(up);
    \node[lab] at (0.5,0.0) {alike};
    \node[seen] (p) at (2.2,3.3) {}; \node (up) at (2.2,2.1) {$u'$}; \node (u) at (2.2,0.9) {$u$};
    \draw[->] (p)--(up); \draw[->] (up)--(u);
    \node[lab] at (2.2,0.0) {alike};
    \node[seen] (p) at (3.4,3.3) {}; \node[seen] (pp) at (4.4,3.3) {}; \node (u) at (3.4,2.1) {$u$}; \node (up) at (4.4,2.1) {$u'$};
    \draw[->] (p)--(u); \draw[->] (pp)--(up);
    \node[lab] at (3.9,0.0) {differently};
    \node[lab] at (2.2,-0.8) {(a)};
  \end{scope}
  \begin{scope}[xshift=6.3cm]
    \node (t0) at (1.2,3.3) {0};
    \node[xn] (t1) at (0.4,2.3) {1}; \node[yn] (t4) at (2.1,2.3) {4};
    \node[xn] (t2) at (0,1.2) {2}; \node[xn] (t3) at (0.9,1.2) {3}; \node[yn] (t5) at (2.1,1.2) {5};
    \node[yn] (t6) at (0.9,0.1) {6};
    \foreach \i/\j in {0/1,1/2,1/3} \draw[ex] (t\i)--(t\j);
    \foreach \i/\j in {0/4,4/5,3/6} \draw[ey] (t\i)--(t\j);
    \node[lab] at (1.1,-0.8) {(b)};
  \end{scope}
  \begin{scope}[xshift=11.1cm, yshift=1.55cm]
    \node[yn] (c4) at (120:1.25) {4}; \node[xn] (c1) at (60:1.25) {1}; \node[yn] (c5) at (0:1.25) {5};
    \node[xn] (c2) at (-60:1.25) {2}; \node[yn] (c6) at (-120:1.25) {6}; \node[xn] (c3) at (180:1.25) {3};
    \draw (c4)--(c1)--(c5)--(c2)--(c6)--(c3)--(c4);
    \node[lab] at (0,-2.35) {(c)};
  \end{scope}
  \begin{scope}[xshift=15.1cm, yshift=1.55cm]
    \node[cp, yn] (d4) at (-0.65,1.3) {$(4,0)$}; \node[cp, xn] (d1) at (0.65,1.3) {$(1,0)$}; \node[cp, yn] (d5) at (1.5,0.55) {$(5,0)$};
    \node[cp, xn] (d2a) at (1.5,-0.3) {$(2,4)$}; \node[cp, xn] (d3a) at (-1.5,0.55) {$(3,0)$};
    \node[cp, xn] (d2b) at (1.3,-1.3) {$(2,3)$}; \node[cp, yn] (d6) at (0,-1.3) {$(6,1)$}; \node[cp, xn] (d3b) at (-1.3,-1.3) {$(3,3)$};
    \draw (d3a)--(d4)--(d1)--(d5)--(d2a); \draw (d2b)--(d6)--(d3b);
    \node[lab] at (0,-2.35) {(d)};
  \end{scope}
\end{tikzpicture}
\caption{The arguments for a single missing cycle. (a) Let $u$ and $u'$ be the only missing partners of a node $v$. The nodes with a double border are the views of $v$ on $u$ and $u'$; in the first two cases, both views are the same node. In the second case, $u'$ is the parent of $u$, but it is not the view of $v$ on $u$, because it is a missing partner of $v$. So $v$ sees $u$ and $u'$ alike if and only if the directed edges into them share an endpoint. (b) The tree of a model whose missing pairs form the cycle in~(c) with the sides $X = \{1,2,3\}$ (orange) and $Y = \{4,5,6\}$ (blue). The other $15$ bidirected edges are all present, but not drawn. The directed edges into $X$ (thick orange arrows) share the endpoint $1$, so $X$ is a star, and $Y$ does not switch. The three directed edges into $Y$ (thin blue arrows) do not all share one endpoint, so $Y$ is not a star. The edges into nodes $4$ and $5$ share the endpoint $4$, so node $1$ sees its neighbors $4$ and $5$ alike. But the edge into node $6$ shares no endpoint with them, so nodes $2$ and $3$ see their two neighbors differently, and $X$ switches. (c) The component $K = C$ with $k = 6$ nodes. (d) Its view graph $\hat K$. The cycle is cut at the $m = 2$ nodes that are split, which gives two paths with $k + m = 8$ nodes in total, so $\rk(\hat K) = 8 - 2 = 6 = |K|$. Since exactly one side is a star, every effect $\lambda_v$ with $v \in C$ has exactly one solution.}
\label{fig:singlecycle}
\end{figure*}

\section{A Single Missing Cycle}\label{sec:singlecycle}

In this section, the missing pairs form a single cycle, and all other bidirected edges are present.
Then the criterion becomes especially simple: it only depends on the directed edges into the nodes of the cycle.
Call a set $U$ of non-root nodes a \emph{star} if the directed edges into its nodes share a common endpoint, i.e., if some node $w$ satisfies $w = u$ or $w = p(u)$ for every $u \in U$.

\begin{restatable}{corollary}{corsinglecycle}\label{cor:singlecycle}
Let all root edges be present, and let the missing pairs form a single cycle $C = (v_0, \ldots, v_{k-1})$ with $k \geq 3$.
If $k$ is odd, then $\IDSCORE{\lambda_v} = 2$ for every $v \in C$.
If $k$ is even, let $X = \{v_0, v_2, \ldots\}$ and $Y = \{v_1, v_3, \ldots\}$ be the two sides of $C$.
Then, for every $v \in C$, $\IDSCORE{\lambda_v} = \infty$ if both sides are stars, $\IDSCORE{\lambda_v} = 1$ if exactly one side is a star, and $\IDSCORE{\lambda_v} = 2$ if neither side is a star.
\end{restatable}

For a single cycle, the count is easy (Figure~\ref{fig:singlecycle}).
Here, $K = C$ has $k$ nodes.
If all nodes see their two neighbors alike, then $\hat K$ is again a cycle of length $k$, which is bipartite if and only if $k$ is even.
So $\rk(\hat K) = k - 1$ if $k$ is even, and $\rk(\hat K) = k$ if $k$ is odd.
If $m \geq 1$ nodes see their two neighbors differently, then each of them is split into two copies with one edge each.
So $\hat K$ consists of $m$ paths with $k + m$ nodes in total, and since every path is bipartite, $\rk(\hat K) = k + m - m = k$.

If $k$ is odd, then $K$ is not bipartite, and Theorem~\ref{thm:count}(b) gives two solutions.
If $k$ is even, it remains to see which sides switch.
Since $C$ is the only cycle, a side switches if and only if at least one of its nodes sees its two neighbors differently (Lemma~\ref{lem:switch}).
The only missing partners of a node $v$ of the cycle are its two neighbors $u$ and $u'$ on the cycle.
Node $v$ sees them alike if and only if the directed edges $p(u) \to u$ and $p(u') \to u'$ share an endpoint (Figure~\ref{fig:singlecycle}(a)).
Every node of $X$ lies between two nodes of $Y$ on the cycle.
So $X$ does not switch if and only if the directed edges into any two nodes of $Y$ that follow each other on the cycle share an endpoint.
Since the directed edges form a tree, this is only possible if the directed edges into all nodes of $Y$ share one common endpoint; otherwise, some of them would form a cycle.
Hence $X$ does not switch if and only if $Y$ is a star, and in the same way, $Y$ does not switch if and only if $X$ is a star.

\paragraph{Path graphs.}
A single missing cycle can be placed in a path graph in infinitely many ways, because the path can be arbitrarily long.
But \citet{vanderzander2022tree} showed that, roughly speaking, only the nodes of the cycle and their parents matter; all other nodes can be moved to the end of the path and removed.
This leaves finitely many \emph{canonical} placements for every cycle length.
They enumerated all canonical placements up to cycle length ten and found that the effects $\lambda_v$ on the nodes $v$ of the cycle are 2-identifiable, with exactly six exceptions.
Corollary~\ref{cor:singlecycle} explains this pattern and extends it to all lengths.
In a path $0 \to 1 \to \cdots \to n$, two different directed edges share an endpoint only if they follow each other on the path.
So a side is a star if and only if it consists of exactly two consecutive nodes of the path.
This is possible only for $k = 4$:

\begin{restatable}{corollary}{corpath}\label{cor:path}
Let the tree be a path $0 \to 1 \to \cdots \to n$, let all root edges be present, and let the missing pairs form a single cycle $C$ of length $k$.
If $k \neq 4$, then $\IDSCORE{\lambda_v} = 2$ for all $v \in C$.
If $k = 4$, then $\IDSCORE{\lambda_v} = \infty$ if both sides of $C$ consist of two consecutive nodes of the path, $\IDSCORE{\lambda_v} = 1$ if exactly one side does, and $\IDSCORE{\lambda_v} = 2$ otherwise.
\end{restatable}

The six exceptions of \citet{vanderzander2022tree} are exactly of this form.
In two of them, both sides consist of two consecutive nodes, so the effects are not identifiable: the cycle $1 \bidirected 3 \bidirected 2 \bidirected 4 \bidirected 1$ has the sides $\{1,2\}$ and $\{3,4\}$, and the cycle $1 \bidirected 4 \bidirected 2 \bidirected 5 \bidirected 1$ has the sides $\{1,2\}$ and $\{4,5\}$.
In the other four, exactly one side consists of two consecutive nodes, so the effects are uniquely identifiable: these are the cycles $1 \bidirected 2 \bidirected 4 \bidirected 3 \bidirected 1$, $1 \bidirected 2 \bidirected 5 \bidirected 3 \bidirected 1$, $1 \bidirected 3 \bidirected 2 \bidirected 5 \bidirected 1$, and $1 \bidirected 4 \bidirected 2 \bidirected 6 \bidirected 1$.

Corollary~\ref{cor:path} also explains why there are exactly six exceptions.
The canonical placements of an exceptional cycle only differ in which of its nodes are consecutive on the path.
If both sides consist of two consecutive nodes, these two pairs of nodes can follow each other directly on the path or not, which gives two canonical placements.
If only one side $\{a, a+1\}$ does, each of the nodes $a - 1$ and $a + 2$ can belong to the other side or not, which gives four more.

\section{Computing the Effects}\label{sec:compute}

The criterion decides how many values each effect can take.
If there are only one or two, we now compute them from $\Sigma = (\sigma_{ij})$, the primary value as well as the secondary one.
We also ask when the result is a \emph{rational function} of the entries of $\Sigma$, i.e., when there are polynomials $P$ and $Q$ in the $\sigma_{ij}$ with $\lambda_v = P(\Sigma)/Q(\Sigma)$ for generic parameters.
In this section, $\Sigma$ is the covariance matrix of the original variables, before the rescaling of Section~\ref{sec:linear}, so the primary effects are arbitrary again.
By Theorem~\ref{thm:reduction}, we can treat every component $K$ of $\cH$ separately.
If $K = \{v\}$, then $\lambda_v = \sigma_{0v}/\sigma_{0\,p(v)}$ if $v$ is instrumented, and $\IDSCORE{\lambda_v} = \infty$ otherwise.
So let $K$ have at least two nodes.

\paragraph{Walking along the edges.}
The equation of an edge $\{i,j\}$ of $K$ is~\eqref{eq:pairij} in Lemma~\ref{lem:equations}.
If we know $\lambda'_i$, we can solve it for $\lambda'_j$:
\[
  \lambda'_j = \frac{\sigma_{p(i)j}\, \lambda'_i - \sigma_{ij}}{\sigma_{p(i)p(j)}\, \lambda'_i - \sigma_{i\,p(j)}} .
\]
Functions of this form are known as \emph{M\"obius transformations}, and \citet{gupta2024tree} used them to decide identifiability.
We describe them by $2 \times 2$ matrices.
For a matrix $G = \left(\begin{smallmatrix} a & b \\ c & d \end{smallmatrix}\right)$ with $\det G \neq 0$, let $G \cdot x = (ax + b)/(cx + d)$, with $G \cdot x = \infty$ if $cx + d = 0$, and let $G \cdot \infty = a/c$, with $G \cdot \infty = \infty$ if $c = 0$.
Applying two transformations one after the other corresponds to the matrix product, $G \cdot (G' \cdot x) = (G G') \cdot x$, and multiplying $G$ by a nonzero number does not change the transformation.
So the equation of $\{i,j\}$ says $\lambda'_j = G_{ij} \cdot \lambda'_i$ with
\[
  G_{ij} = \begin{pmatrix} \sigma_{p(i)j} & -\sigma_{ij} \\ \sigma_{p(i)p(j)} & -\sigma_{i\,p(j)} \end{pmatrix},
\]
whose determinant is generically nonzero because $\{i,j\}$ has rank two (Lemma~\ref{lem:det}).

Fix a spanning tree $T$ of $K$, i.e., a tree that consists of edges of $K$ and contains all nodes of $K$, and a node $r$ of $K$, the \emph{base}.
($T$ is a tree in the undirected graph $K$ of missing pairs; it is unrelated to the tree of the model.)
For $v \in K$, let $G_v$ be the product of the matrices along the path in $T$ from $r$ to $v$: $G_v = G_{u_{k-1} v} \cdots G_{u_1 u_2} G_{r u_1}$ for the path $(r, u_1, \ldots, u_{k-1}, v)$, and $G_r$ is the identity matrix.
Then the equations of the edges of $T$ say that $\lambda'_v = G_v \cdot \lambda'_r$ for all $v \in K$.
So the value $x = \lambda'_r$ determines all other values.

Every edge $e = \{i,j\}$ of $K$ that is not in $T$ gives a second way to compute $\lambda'_j$: we can walk from $r$ to $j$ along $T$, or along $T$ to $i$ and then across $e$.
Both ways must give the same value, $G_j \cdot x = G_{ij}\, G_i \cdot x$.
(For some edges, this holds for every $x$; such an edge does not restrict $x$.)
To simplify this equation, we multiply both matrices from the left by the adjugate matrix $\operatorname{adj}(G_j) = \det(G_j)\, G_j^{-1}$.
Its entries are the entries of $G_j$ up to signs and order, so all entries remain polynomials in the $\sigma_{ij}$.
The left-hand side then becomes $x$, and we get $x = F_e \cdot x$ with
\[
  F_e = \operatorname{adj}(G_j)\, G_{ij}\, G_i = \begin{pmatrix} \alpha_e & \beta_e \\ \gamma_e & \delta_e \end{pmatrix} .
\]
In words: if we start with the value $x$ at $r$ and walk along $T$ to $i$, across $e$ to $j$, and back along $T$ to $r$, we must get the value $x$ again.
Since $F_e \cdot x = (\alpha_e x + \beta_e)/(\gamma_e x + \delta_e)$, this means that $x$ is a root of the \emph{cycle polynomial}
\[
  q_e(x) = \gamma_e\, x^2 + (\delta_e - \alpha_e)\, x - \beta_e .
\]
That every cycle of missing edges yields such a quadratic equation was shown by \citet[Theorem~1]{vanderzander2022tree}, and \citet{gupta2024tree} obtained it as a product of matrices along the cycle.

\begin{restatable}{proposition}{proproots}\label{prop:roots}
Let $K$ be a component of $\cH$ with at least two nodes.
Generically, real numbers $\lambda'_v$, one for every $v \in K$, satisfy the equations of all edges of $K$ if and only if there is a real number $x$ such that
\begin{compactenum}[(i)]
\item $q_e(x) = 0$ for every edge $e$ of $K$ that is not in $T$, and
\item $\lambda'_v = G_v \cdot x \neq \infty$ for every $v \in K$.
\end{compactenum}
\end{restatable}

In particular, the primary effect $\lambda_r$ is a root of all cycle polynomials, and $\lambda_v = G_v \cdot \lambda_r$ for all $v \in K$.

The proposition shows how to compute all solutions from a given matrix $\Sigma$, provided that $\Sigma$ belongs to generic parameters.
(Exceptional matrices, for which, for instance, some $\det G_{ij}$ is zero, would need further case distinctions.)
If $K$ contains an instrumented node, we choose it as the base $r$, and by the equation~\eqref{eq:pair0j} of the pair $\{0,r\}$, $x = \sigma_{0r}/\sigma_{0\,p(r)}$ is the only solution.
Otherwise, we compute the cycle polynomials $q_e$ of all edges $e$ of $K$ that are not in $T$.
There are only $|E(K)| - |K| + 1$ of them, although $K$ can have exponentially many cycles; by Proposition~\ref{prop:roots}, the other cycles give no further restrictions.
If all of these $q_e$ are zero, then every real number $x$ is a solution, except for those with $G_v \cdot x = \infty$ for some $v \in K$.
If some $q_e$ is not zero, then it has at most two roots, and we test which of them satisfy (i) and (ii).
This takes $O(|E(K)|)$ arithmetic operations, because each matrix $G_v$ and $F_e$ needs at most two matrix products.

This computation does not need polynomial identity testing.
For a given matrix $\Sigma$, the coefficients of $q_e$ are numbers, which we can directly compare with zero.
If $K$ contains no instrumented node, we can even read off the graph whether all $q_e$ are generically zero, because this is the case if and only if $\IDSCORE{\lambda_r} = \infty$ (Theorem~\ref{thm:compute}(a)).
In contrast, \citet{vanderzander2022tree} enumerate the cycles of missing edges, and \citet{gupta2024tree} and \citet{briefs2025faster} use polynomial identity testing to search for a shortest cycle whose polynomial is not zero.

The solutions of different components can be combined arbitrarily (Theorem~\ref{thm:reduction}).
So if no effect has infinitely many solutions, and there are $c$ components in which the effects have two solutions, then the system~\eqref{eq:residuals} generically has $2^c$ solutions.

\paragraph{Formulas.}
If we know the number of solutions, we also get formulas for the effects.
The entries of $G_v$ and $F_e$ are polynomials of degree less than $2|K|$ in the $\sigma_{ij}$.
The following theorem holds for generic parameters.
So all equations in it that do not contain a square root are identities between rational functions of the parameters.
For example, $\gamma_e = 0$ means that $\gamma_e$ is zero for all covariance matrices of the model, and not only for one of them.
In the same way, $q_e$ is the zero polynomial only if its coefficients are zero for all of these matrices.

\begin{restatable}{theorem}{thmcompute}\label{thm:compute}
Let $K$ be a component of $\cH$ with at least two nodes and without instrumented nodes.
\begin{compactenum}[(a)]
\item $\IDSCORE{\lambda_r} = \infty$ if and only if $q_e$ is the zero polynomial for every edge $e$ of $K$ not in $T$.
\end{compactenum}
Otherwise, let $e_0$ be an edge of $K$ not in $T$ for which $q = q_{e_0}$ is not zero, let $\alpha, \beta, \gamma, \delta$ be the entries of $F_{e_0}$, and let $\Delta = (\alpha - \delta)^2 + 4\beta\gamma$ be the discriminant of $q$.
For all other edges $e$ of $K$ not in $T$, let
\[
  L_e = \gamma_e (\delta - \alpha) - \gamma (\delta_e - \alpha_e), \qquad N_e = \gamma_e \beta - \gamma \beta_e .
\]
For $u \in K$, let $c_u$ and $d_u$ be the entries of the second row of $G_u$.
\begin{compactenum}[(a)]\setcounter{enumi}{1}
\item If $\IDSCORE{\lambda_r} = 2$, then $\gamma \neq 0$, and the two roots of $q$,
\[
  \frac{\alpha - \delta \pm \sqrt{\Delta}}{2\gamma},
\]
are the primary value $\lambda_r$ and the secondary value $\lambda'_r$.
The secondary value of $\lambda_v$ is $G_v \cdot \lambda'_r$ for every $v \in K$.
\item If $\IDSCORE{\lambda_r} = 1$, then the following statements hold, and the condition of at least one of them is satisfied:
\begin{compactenum}[(i)]
\item If $\gamma = 0$, then $\lambda_r = \beta/(\delta - \alpha)$.
\item If $\gamma \neq 0$ and $\Delta = 0$, then $\lambda_r = (\alpha - \delta)/(2\gamma)$.
\item If $L_e \neq 0$ for some $e$, then $\lambda_r = N_e/L_e$.
\item If $\gamma \neq 0$, $c_u \neq 0$, and $q(-d_u/c_u) = 0$ for some $u \in K$, then $\lambda_r = (\alpha - \delta)/\gamma + d_u/c_u$.
\end{compactenum}
\end{compactenum}
\end{restatable}

In (b), both roots explain $\Sigma$ equally well, so $\Sigma$ does not tell us which of them is the primary value.
So it depends on the parameters which sign of the square root belongs to $\lambda_r$.

In (c), formula (ii) applies, for instance, in Example~\ref{ex:wheel} if $T$ contains all edges of the rim except $e_0$.
Then the linear equations of $T$ and $e_0$ contradict each other.
A second root of $q$ would belong to a solution of these equations (valid or invalid), so $\lambda_r$ is a double root of $q$.
The equation $L_e \lambda_r = N_e$ in (iii) results from the equations $q(\lambda_r) = 0$ and $q_e(\lambda_r) = 0$ if we eliminate the term with $\lambda_r^2$.
We do not even need to know for which edge $e$ we have $L_e \neq 0$.
If there is such an edge, then $\lambda_r = \sum_e L_e N_e / \sum_e L_e^2$; the denominator is a sum of squares and generically positive.
In (iv), $-d_u/c_u$ is the second root of $q$; it does not give a solution, because $G_u$ maps it to $\infty$.

\paragraph{Which formula applies.}
The conditions in Theorem~\ref{thm:compute}(c) can be tested on $\Sigma$.
But we can also use the graph to choose $T$, $r$, $e_0$, and, if necessary, $e$ such that we know in advance which formula applies.
Formula (iii) only uses the equations of the edges of $T$, $e_0$, and $e$.
Suppose that in the rescaled model, the linear equations~\eqref{eq:linear} of $T$ and $e_0$ have exactly one solution, valid or not.
Then $L_e \neq 0$ if and only if this solution does not satisfy the equation of $e$ (Lemma~\ref{lem:second}).
(To see why, we walk along the cycles of $e_0$ and $e$ with the unknowns $\zeta_v$.
Each cycle gives one linear equation for $\zeta_r$.
The two equations contradict each other if and only if the determinant of their coefficients and constant terms is not zero, and this determinant is $L_e$ up to a nonzero factor.)
Counting again yields suitable edges $e_0$ and $e$, or a cycle for which formula (i) applies:

\begin{restatable}{proposition}{propwhich}\label{prop:which}
Let $K$ be a component of $\cH$ with at least two nodes and without instrumented nodes, and let $\IDSCORE{\lambda_r} = 1$.
\begin{compactenum}[(a)]
\item For two edges $e_0$ and $e$ of $K$ not in $T$, let $K_e$ be the graph with the nodes of $K$ and the edges of $T$, $e_0$, and $e$.
If $\rk(\hat K_e) > |K|$, and $K_e$ is not bipartite or both of its sides switch, then $q = q_{e_0}$ and $L_e$ are not zero, and $\lambda_r = N_e/L_e$.
If $K$ is not bipartite or both sides of $K$ switch, then there are two such edges for every spanning tree $T$.
\item Let $K$ be bipartite with the sides $X$ and $Y$, and suppose that $X$ does not switch.
For a node $u \geq 1$, let $\pi(u)$ be the closest proper ancestor of $u$ that is not instrumented (which can be the root $0$ of the tree).
Then there are a node $w$ and a cycle $C$ of $K$ such that every node $u \in Y$ on $C$ satisfies $u = w$ or $\pi(u) = w$, and some node on $C$ sees its two neighbors on $C$ differently.
If $T$ contains all edges of $C$ except $e_0$, and the base is a node $r \in Y$ on $C$ with $\pi(r) = w$, then $q$ is not zero, $\gamma = 0$, and $\lambda_r = \beta/(\delta - \alpha)$.
\end{compactenum}
\end{restatable}

Here, $\hat K_e$ and the switching sides of $K_e$ are defined as in Section~\ref{sec:count}, but only with the edges of $K_e$; the views themselves do not change.
So the condition in (a) is the one of Theorem~\ref{thm:count}(c), applied to $K_e$, but we exclude the case that $K_e$ is bipartite and one of its sides does not switch.
In the excluded case, the linear equations~\eqref{eq:linear} of $T$, $e_0$, and $e$ can have a solution.
This solution is invalid, so it does not give a secondary value, but it still implies $L_e = 0$.
Part (a) covers the case that $K$ is not bipartite or both of its sides switch, and part (b) covers the remaining case.
So the formulas (iii) and (i) of Theorem~\ref{thm:compute}(c) always suffice, if we choose $T$, $r$, $e_0$, and, for formula (iii), $e$ according to the graph.
A suitable choice can be found in time $O(|E(K)|)$, once the views and the nodes $\pi(u)$ are known (Lemma~\ref{lem:find}).

If all root edges are present, then $\pi(u) = p(u)$, and part (b) says that the nodes of $Y$ on $C$ form a star (Section~\ref{sec:singlecycle}) with the common endpoint $w$.
In this case, $\gamma$ is even the zero polynomial in the $\sigma_{ij}$, i.e., $\gamma = 0$ holds for all symmetric matrices $\Sigma$, and not only for the covariance matrices of the model.
To see this, we regard the $\sigma_{ij}$ as independent variables.
(The matrices $G_{ij}$ are still invertible: their determinants are nonzero for generic covariance matrices of the model, so they are nonzero polynomials in the $\sigma_{ij}$ as well.)
Let $\lambda'_u = \infty$ for all nodes $u \in Y$ on $C$ with $p(u) = w$, let $\lambda'_w = 0$ if $w \in Y$ lies on $C$, and let $\lambda'_x = \sigma_{wx}/\sigma_{w\,p(x)}$ for the nodes $x \in X$ on $C$.
Inserting these values shows $\lambda'_j = G_{ij} \cdot \lambda'_i$ for all edges $\{i,j\}$ of $C$, in both directions.
So walking around $C$ maps $\lambda'_r = \infty$ to itself, i.e., $F_{e_0} \cdot \infty = \infty$, which means $\gamma = 0$.

\paragraph{Rationality.}
The formulas of Theorem~\ref{thm:compute} show that the uniquely identifiable effects are rational functions of $\Sigma$, whereas the formula for the 2-identifiable ones contains a square root.
No rational function can replace the formula with the square root:

\begin{restatable}{corollary}{corrational}\label{cor:rational}
Let $v$ be a node with $\IDSCORE{\lambda_v} \in \{1, 2\}$.
\begin{compactenum}[(a)]
\item If $\IDSCORE{\lambda_v} = 1$, then $\lambda_v$ is a rational function of the entries of $\Sigma$.
Every quadratic equation for $\lambda_v$ whose coefficients are rational functions of $\Sigma$ has a discriminant that is, generically, the square of a rational function of $\Sigma$.
\item If $\IDSCORE{\lambda_v} = 2$, then $\lambda_v$ is not a rational function of the entries of $\Sigma$.
Every polynomial equation for $\lambda_v$ whose coefficients are rational functions of $\Sigma$ is also satisfied by the secondary value $\lambda'_v$.
In particular, a quadratic equation for $\lambda_v$ of this kind has the roots $\lambda_v$ and $\lambda'_v$, and its discriminant is generically positive and not the square of a rational function of $\Sigma$.
\end{compactenum}
\end{restatable}

The proof of (b) is short.
If $\lambda_v$ were a rational function $P(\Sigma)/Q(\Sigma)$, then the polynomial identity $\lambda_v Q(\Sigma(\theta)) = P(\Sigma(\theta))$ in the parameters $\theta$ would also hold at a point $\theta'$ of the fiber at which the effect has its secondary value $\lambda'_v$.
Since $\Sigma(\theta') = \Sigma(\theta)$, this would give $\lambda'_v = \lambda_v$, a contradiction.
(As a function of the parameters $\theta$, the discriminant of $q$ is always a square, because $q(\lambda_r) = 0$ implies $\Delta = (2\gamma \lambda_r + \delta - \alpha)^2$.
But in (b), $\lambda_r$ is not a rational function of $\Sigma$.)

The algorithm of \citet{vanderzander2022tree} solves the quadratic equations of single cycles and represents effects in the form $(p + q\sqrt{s})/(r + t\sqrt{s})$ with polynomials $p, q, r, s, t$ in the $\sigma_{ij}$.
By Corollary~\ref{cor:rational}, the square root is required exactly for the 2-identifiable effects; for the uniquely identifiable ones, it is an artifact of the method.
For the latter, the discriminant $s$ of a quadratic equation is the square of a rational function of $\Sigma$, but this only has to hold for the covariance matrices of the model.
The entries of these matrices satisfy polynomial relations, and $s$ may be a square only because of these relations.
If we regard the $\sigma_{ij}$ as independent variables, $s$ need not be a square.

It is still a square if the equations of the cycle have a solution whose values are rational functions of these independent variables (or $\infty$).
This is the case for the cycles $C$ of Proposition~\ref{prop:which}(b) if all root edges are present, for which we have seen such a solution above.
If, however, the uniqueness comes from an instrumental variable or from another cycle, it rests on the relations of the model.
Then the discriminant need not be a square as a polynomial.
For example, the discriminant of a cycle of length four is even irreducible, i.e., not a product of two polynomials of smaller degree, unless one side of the cycle is a star (Appendix~\ref{app:shortcycles}).
The following example shows both cases:

\begin{example}\label{ex:formulas}
(a) Consider the path $0 \to 1 \to 2 \to 3 \to 4$ with the missing cycle $1 \bidirected 2 \bidirected 4 \bidirected 3 \bidirected 1$ of Example~\ref{ex:path}, where $\IDSCORE{\lambda_v} = 1$ for all four nodes.
The side $\{1,4\}$ does not switch, and the other side $\{2,3\}$ is a star with the common endpoint $w = 2$.
Since $p(3) = 2$, we can choose the base $r = 3$.
With the path $3 \bidirected 1 \bidirected 2 \bidirected 4$ as the spanning tree $T$, Proposition~\ref{prop:which}(b) then gives $\gamma = 0$ and
\[
  \lambda_3 = \frac{\beta}{\delta - \alpha} = \frac{D_{34} E - D_{13} E'}{D_{12} D_{34} - D_{13} D_{24}},
\]
where $D_{ij} = \det G_{ij} = \sigma_{ij}\sigma_{p(i)p(j)} - \sigma_{p(i)j}\sigma_{i\,p(j)}$, $E = \sigma_{01}\sigma_{13} - \sigma_{03}\sigma_{11}$, and $E' = \sigma_{13}\sigma_{34} - \sigma_{14}\sigma_{33}$.
Like $D_{ij}$, the terms $E$ and $E'$ are determinants of $2 \times 2$ submatrices of $\Sigma$, which appear when we multiply the matrices along the cycle.
With the base $r = 1$ instead, $q$ has degree two, and its second root is $\lambda'_1 = \sigma_{12}/\sigma_{02}$.
This also holds if the $\sigma_{ij}$ are independent variables, so the discriminant is the square of a polynomial (of degree $4$).
This root does not give a solution, because it leads to $\lambda'_3 = \infty$.

(b) Now let the missing edges of the same path form the triangle $2 \bidirected 3 \bidirected 4 \bidirected 2$.
All three missing pairs have rank two, $K = \{2,3,4\}$ is not bipartite, and $\rk(\hat K) = |K|$, so $\IDSCORE{\lambda_v} = 2$ for $v = 2, 3, 4$.
With the base $r = 4$, the discriminant $\Delta$ is an irreducible polynomial of degree $6$ in the $\sigma_{ij}$ with $22$ terms (Appendix~\ref{app:irreducible}).
If the root edge of node $4$ is removed as well, then node $4$ is instrumented and $\IDSCORE{\lambda_v} = 1$ for $v = 2, 3, 4$.
The cycle polynomial $q$ and its discriminant $\Delta$ do not change, but now, generically, $\lambda_4 = \sigma_{04}/\sigma_{03}$ is a root of $q$.
So $\sigma_{03}^2\, \Delta = \big(2\gamma\, \sigma_{04} + (\delta - \alpha)\, \sigma_{03}\big)^2$ holds for all covariance matrices of the model, although $\Delta$ is irreducible as a polynomial in independent variables.
\end{example}

\section{Discussion}\label{sec:discussion}

For tree-shaped linear SCMs, generic identifiability is a purely graphical property, and it is decided by counting.
Some effects are determined by an instrumental variable, directly or through the missing edges.
For the others, every missing bidirected edge that carries information gives a linear equation.
We treat every connected component of these edges separately and count how many of the left-hand sides of its equations are linearly independent with respect to constant coefficients.
For this, we split every node into copies, one for each of its views (Definition~\ref{def:view}), and subtract the number of bipartite connected components of the resulting graph from the number of its nodes.
Comparing this count with the number of unknowns tells us whether an effect has infinitely many, two, or one solution.
The single exception concerns components that are bipartite before the splitting and for which the two numbers are equal; there, we count two more times, each time splitting only the nodes on one side.
This yields a deterministic algorithm with running time $O(n^2)$.
To our knowledge, these are the first complete graphical criterion and the first deterministic polynomial-time algorithm for generic identifiability in this class of models.
The criterion also explains a pattern that was so far only observed by enumeration, the six exceptional missing cycles in path graphs.
Once the number of solutions is known, the solutions can be computed from the covariances by walking along the missing edges.
A uniquely identifiable effect is always a rational function of $\Sigma$, and the graph tells us which formula yields it.
A 2-identifiable effect requires a square root.

Two questions remain open.
First, can the criterion be extended beyond trees?
The linear system of Section~\ref{sec:linear} only uses that both nodes of a missing edge have a single parent.
So a similar counting criterion may exist for other models in which the nodes of the missing edges have in-degree one.
However, the proof of Lemma~\ref{lem:rhs} does use the tree: it relies on the fact that the sets of descendants of two nodes are disjoint or nested.
Second, how do the formulas of Section~\ref{sec:compute} behave on finite samples?
They yield estimators when $\Sigma$ is replaced by a sample covariance matrix, but the discriminant of a 2-identifiable effect, for instance, can then become negative.

\acknowledgments{This research has been conducted within the AnoMed project (\url{https://anomed.de/}) funded by the BMFTR (German Bundesministerium f\"ur Forschung, Technologie und Raumfahrt).}

\subsubsection*{AI Disclosure Statement}
We used generative AI tools to assist with mathematical claims, proofs, literature reviews, writing the text, and generating figures.
The \theauthors\ \take\ full responsibility for the content of the paper.

\bibliographystyle{abbrvnat}
\bibliography{refs}

\clearpage
\onecolumn
\raggedbottom 
\makesupplementtitle
\appendix
\makeatletter
\@addtoreset{theorem}{section}
\makeatother
\renewcommand{\thetheorem}{\Alph{section}.\arabic{theorem}}
\renewcommand{\thelemma}{\thetheorem}
\renewcommand{\theproposition}{\thetheorem}
\renewcommand{\thecorollary}{\thetheorem}
\renewcommand{\theclaim}{\thetheorem}
\renewcommand{\thedefinition}{\thetheorem}
\renewcommand{\theexample}{\thetheorem}
\renewcommand{\theremark}{\thetheorem}
\renewcommand{\theHtheorem}{\Alph{section}.\arabic{theorem}}
\renewcommand{\theHlemma}{\theHtheorem}
\renewcommand{\theHproposition}{\theHtheorem}
\renewcommand{\theHcorollary}{\theHtheorem}
\renewcommand{\theHclaim}{\theHtheorem}
\renewcommand{\theHdefinition}{\theHtheorem}
\renewcommand{\theHexample}{\theHtheorem}
\renewcommand{\theHremark}{\theHtheorem}

\section{Background}\label{app:background}

This appendix collects the notions and facts from algebra and graph theory that the proofs use.
Most of these facts are well known.
We cite a source for them, and we only add a short argument where we need a different formulation than the source.
Readers familiar with the notions can skip this appendix and return to it when a lemma is cited.

\subsection{Polynomials, Rational Functions, and Generic Properties}\label{app:generic}

A \emph{polynomial} in the variables $x_1, \ldots, x_D$ is a finite sum of terms $c\, x_1^{e_1} \cdots x_D^{e_D}$ with real coefficients $c$ and nonnegative integer exponents; each product $x_1^{e_1} \cdots x_D^{e_D}$ is a \emph{monomial}.
Two polynomials are equal if they have the same coefficient for every monomial.
The \emph{zero polynomial} has all coefficients zero; we write $f \equiv 0$ if $f$ is the zero polynomial and $f \not\equiv 0$ otherwise.
A polynomial defines a function $\R^D \to \R$.
The following lemma shows that a polynomial is the zero polynomial if and only if this function is zero on some nonempty open set.

\begin{lemma}[\citealp{okamoto1973distinctness}]\label{lem:zeroset}
Let $f \not\equiv 0$ be a polynomial in $x_1, \ldots, x_D$.
Then its zero set $\{x \in \R^D : f(x) = 0\}$ has Lebesgue measure zero.
In particular, it contains no nonempty open set, because every nonempty open set has positive measure.
\end{lemma}

\begin{definition}\label{def:generic}
Let $\Theta \subseteq \R^D$ be a nonempty open set.
A property of points $\theta \in \Theta$ holds \emph{generically} if there is a polynomial $f \not\equiv 0$ such that the property holds for every $\theta \in \Theta$ with $f(\theta) \neq 0$.
\end{definition}

If two properties hold generically, with polynomials $f_1$ and $f_2$, then both hold together generically, with the polynomial $f_1 f_2$ (which is not the zero polynomial, because the product of two nonzero polynomials is nonzero).
The same holds for any finite number of properties.
By Lemma~\ref{lem:zeroset}, a generic property holds on a set whose complement in $\Theta$ has measure zero and contains no nonempty open set.

A \emph{rational function} is a quotient $g/k$ of two polynomials with $k \not\equiv 0$.
Two rational functions $g/k$ and $g'/k'$ are equal if $g k' \equiv g' k$.
The rational functions in $x_1, \ldots, x_D$ form a \emph{field}: they can be added, subtracted, multiplied, and divided by nonzero elements, and the usual rules of arithmetic hold.
A rational function $g/k$ is the zero element of this field if and only if $g \equiv 0$.
It can be evaluated at every point $x$ with $k(x) \neq 0$; if $g/k$ is not zero, then $g(x)/k(x) \neq 0$ for generic $x$ (namely whenever $g(x)k(x) \neq 0$).

\paragraph{Our parameters.}
The parameters of a tree-shaped model are $\lambda_1, \ldots, \lambda_n$ and the entries $\omega_{ij}$ of $\Omega$ with $i = j$ or $i \bidirected j \in B$; the remaining entries of $\Omega$ are the constant $0$.
Since $\Omega$ is symmetric, $\omega_{ij}$ and $\omega_{ji}$ are the same parameter.
The parameter set $\Theta$ (Section~\ref{sec:prelim}) is a nonempty open subset of the space of these parameters: it contains the point with $\lambda = 0$ and $\Omega = I$, and positive definiteness is preserved under small perturbations.
In Sections~\ref{sec:linear} and~\ref{sec:count}, all primary effects are $1$, and the parameters are only the $\omega_{ij}$ with $i = j$ or $i \bidirected j \in B$.
We write $\F$ for the field of rational functions in these $\omega_{ij}$, regarded as independent variables.
The covariances $\sigma_{xy}$ and the coefficients $a_{ij}$ are sums of such variables, so they are elements of $\F$.
Whenever we say that an expression in the parameters is \emph{identically zero} (written $\equiv 0$), we mean that it is the zero element of the field of rational functions in the parameters.

\subsection{Linear Algebra over a Field}\label{app:linear}

Let $M$ be an $m \times k$ matrix over a field (for us, the real numbers $\R$ or a field of rational functions).
The \emph{kernel} of $M$ is $\{x : Mx = 0\}$, the \emph{column space} $\col(M)$ is $\{Mx : x\}$, and the \emph{left kernel} is $\LK(M) = \{y : y^T M = 0\}$, the set of linear dependencies among the rows of $M$.
The \emph{rank} of $M$ is the dimension of its column space, which equals the dimension of its row space and the largest size of a square submatrix with nonzero determinant (a nonzero \emph{minor}).
We have $\dim \ker M = k - \rank M$ and $\dim \LK(M) = m - \rank M$.

The following lemma connects linear algebra over $\F$ with statements about generic parameters.
For a matrix $M$ over $\F$ and a point $\theta$ at which all entries are defined, $M(\theta)$ denotes the real matrix of the evaluated entries.

\begin{lemma}\label{lem:specialize}
Let $M$ be an $m \times k$ matrix and $b$ a vector of length $m$, both with entries in $\F$.
\begin{compactenum}[(i)]
\item If $M$ has rank $k$ and $Mx = b$ has a solution $x^* \in \F^k$, then for generic $\theta$, the real system $M(\theta) x = b(\theta)$ has exactly one solution, namely $x^*(\theta)$.
\item If $Mx = b$ has no solution in $\F^k$, then $M(\theta)x = b(\theta)$ has no real solution for generic $\theta$.
\end{compactenum}
\end{lemma}

\begin{proof}
The rank of a matrix is the largest size of a nonzero minor.
A minor that is a nonzero element of $\F$ is nonzero at generic $\theta$, and a minor that is the zero element of $\F$ is zero wherever it is defined.
So for generic $\theta$, the matrices $M(\theta)$ and $[M(\theta) \mid b(\theta)]$ have the same ranks as $M$ and $[M \mid b]$, respectively.

(i) The identity $Mx^* = b$ holds in $\F$, so $x^*(\theta)$ is a solution at every $\theta$ at which all entries of $M$, $b$, and $x^*$ are defined.
It is the only one, because $M(\theta)$ has rank $k$ for generic $\theta$.

(ii) Since $b \notin \col(M)$, $\rank [M \mid b] = \rank M + 1$.
So $\rank [M(\theta) \mid b(\theta)] > \rank M(\theta)$ for generic $\theta$, i.e., $b(\theta) \notin \col(M(\theta))$.
\end{proof}

\subsection{Graphs}\label{app:graphs}

All graphs in this subsection are undirected and simple.
A \emph{graph} $G = (V, E)$ consists of a finite set $V$ of nodes and a set $E$ of edges, each edge being a set $\{u, v\}$ of two different nodes; $u$ and $v$ are then \emph{neighbors}.
A \emph{walk} is a sequence of nodes in which consecutive nodes are neighbors, and a \emph{path} is a walk without repeated nodes.
A \emph{cycle} $(v_0, \ldots, v_{k-1})$ of length $k \geq 3$ consists of $k$ pairwise different nodes such that $v_t$ and $v_{t+1}$ are neighbors for all $t$ (indices modulo $k$); it is \emph{odd} or \emph{even} according to the parity of $k$.
$G$ is \emph{connected} if every two nodes are joined by a walk; the maximal connected subgraphs are the \emph{connected components}.
A \emph{tree} is a connected graph without cycles.
We use the following standard facts \citep[Chapter~1]{diestel2017graph}: a tree with $k$ nodes has $k - 1$ edges, and any two nodes of a tree are joined by exactly one path.
A \emph{spanning tree} of a connected graph $G$ is a subgraph that is a tree and contains all nodes of $G$; it exists and can be found by breadth-first search.
If $T$ is a spanning tree and $e = \{u,v\}$ is an edge of $G$ not in $T$, then $T$ together with $e$ contains exactly one cycle, the \emph{fundamental cycle} $C_e$ of $e$: the path from $u$ to $v$ in $T$, closed by $e$.

\begin{lemma}[{\citealp[Proposition~1.6.1]{diestel2017graph}}]\label{lem:bipartite}
Let $T$ be a spanning tree of a connected graph $G$, and color the nodes of $T$ with two colors such that neighbors in $T$ have different colors.
Then the following are equivalent: (a) $G$ is bipartite; (b) $G$ has no odd cycle; (c) all fundamental cycles with respect to $T$ are even; (d) every edge of $G$ joins nodes of different colors.
In this case, the two colors give the only division of the nodes into two sides (up to swapping the sides).
\end{lemma}

The coloring exists and is unique up to swapping the colors: color a node $r$, and then every node by the parity of the length of its path to $r$ in $T$.
Since the colors alternate along the paths in $T$, an edge $\{u,v\}$ outside of $T$ joins different colors if and only if its fundamental cycle is even, so (c) and (d) are equivalent.
The last statement holds because every division into two sides is such a coloring of $T$.

\paragraph{Zero-sum weights.}
The \emph{incidence matrix} $A_0$ of a graph $G = (V, E)$ has one row for each edge and one column for each node; the row of the edge $\{u, v\}$ has the entry $1$ in the columns $u$ and $v$ and $0$ elsewhere.
Thus $(A_0 z)_{\{u,v\}} = z_u + z_v$ for $z \in \R^V$.
We regard a vector $y \in \R^E$ as \emph{weights} on the edges of $G$.
The entry of $y^T A_0$ at the node $v$ is the sum of the weights $y_e$ over the edges $e$ at $v$.
We call the weights $y$ \emph{zero-sum} on $G$ if this sum is zero for every node $v$.
So the zero-sum weights form the left kernel $\LK(A_0)$.
As in Section~\ref{sec:count}, $\rk(G)$ is the number of nodes of $G$ minus the number of bipartite connected components of $G$.

\begin{lemma}\label{lem:incidence}
Let $G = (V, E)$ be a graph.
\begin{compactenum}[(i)]
\item The matrix $A_0$ has rank $\rk(G)$, and the zero-sum weights form a vector space of dimension $|E| - \rk(G)$.
\item For an even cycle $C = (v_0, \ldots, v_{k-1})$ of $G$, the \emph{alternating weights} $y^C$, with the value $(-1)^t$ at the edge $\{v_t, v_{t+1}\}$ for $t = 0, \ldots, k-1$ and $0$ at all other edges, are zero-sum.
If $G$ is connected and bipartite, and $T$ is a spanning tree of $G$, then the alternating weights of the fundamental cycles form a basis of the space of zero-sum weights.
\end{compactenum}
\end{lemma}

\begin{proof}
(i) The rank of $A_0$ is stated by \citet[Theorem~8.2.1]{godsil2001algebraic}; we repeat the short argument.
A vector $z \in \R^V$ belongs to the kernel of $A_0$ if and only if $z_u + z_v = 0$ for every edge $\{u,v\}$.
So if a node $v$ has the value $z_v = \beta$, then its neighbors have the value $-\beta$, their neighbors have the value $\beta$, and so on.
If $\beta \neq 0$, then the nodes with the values $\beta$ and $-\beta$ are two sides of the connected component of $v$, i.e., this component is bipartite.
Hence $z$ is zero on every component that is not bipartite.
On every bipartite component, it has some value $\beta$ on one side and the value $-\beta$ on the other side, and we can choose the number $\beta$ independently for each of these components.
So the kernel of $A_0$ has one dimension for every bipartite component, and $\rank A_0 = \rk(G)$.
The zero-sum weights are the left kernel of $A_0$, which has dimension $|E| - \rank A_0$.

(ii) Since $k$ is even, the signs also alternate at $v_0$, so the two nonzero weights at every node $v_t$ of $C$ are $1$ and $-1$, and they add up to zero.
Now let $G$ be connected and bipartite.
The alternating weights of the fundamental cycles are linearly independent, because every edge outside of $T$ lies on its own fundamental cycle and on no other one.
Their number is $|E| - (|V| - 1) = |E| - \rk(G)$, which is the dimension of the space of zero-sum weights by (i).
So they form a basis.
\end{proof}

Finally, we need to know what happens to $\rk$ if we add an edge.
Let $G$ be a graph, let $G'$ be a graph that consists of all nodes and some of the edges of $G$, and let $e$ be another edge of $G$.
We write $G' + e$ for $G'$ together with the edge $e$.
Since $\rk$ is the rank of the incidence matrix (Lemma~\ref{lem:incidence}(i)), to which $e$ adds one row, $\rk(G' + e)$ is either $\rk(G')$ or $\rk(G') + 1$.
In the latter case, we say that $e$ \emph{raises the rank} of $G'$.

\begin{lemma}\label{lem:raise}
\begin{compactenum}[(i)]
\item If $\rk(G') < \rk(G)$, then some edge of $G$ raises the rank of $G'$.
\item An edge raises the rank of $G'$ if and only if it joins two different connected components of $G'$ of which at least one is bipartite, or two nodes on the same side of a bipartite connected component of $G'$.
\end{compactenum}
\end{lemma}

\begin{proof}
An edge raises the rank of $G'$ if and only if its row in the incidence matrix is not a linear combination of the rows of the edges of $G'$.

(i) If no edge of $G$ raised the rank of $G'$, then all rows of the matrix of $G$ would be linear combinations of the rows of the edges of $G'$, and we would have $\rk(G) = \rk(G')$.

(ii) The definition of $\rk$ subtracts the number of bipartite connected components.
The edge $e$ reduces this number by one in the stated cases, and it does not change it otherwise.
\end{proof}

\section{Proofs for Sections~\ref{sec:prelim} and~\ref{sec:linear}}\label{app:equations}

\subsection{Covariances in a Tree}\label{app:covariances}

\begin{lemma}\label{lem:unroll}
For every node $x$, $V_x = \sum_{s \in \An(x)} L(s,x)\, \varepsilon_s$.
Consequently, for all nodes $x, y$,
\[
  \Cov(V_x, \varepsilon_y) = \sum_{s \in \An(x)} L(s,x)\, \omega_{sy}, \qquad
  \sigma_{xy} = \sum_{s \in \An(x)} \sum_{t \in \An(y)} L(s,x)\, L(t,y)\, \omega_{st}.
\]
If all effects are $1$, then $V_x = \sum_{s \in \An(x)} \varepsilon_s$, $\Cov(V_x, \varepsilon_y) = \sum_{s \in \An(x)} \omega_{sy}$, and $\sigma_{xy} = \sum_{s \in \An(x)} \sum_{t \in \An(y)} \omega_{st}$.
\end{lemma}

\begin{proof}
The formula for $\sigma_{xy}$ was proven by \citet[Lemma~3]{vanderzander2022tree}; it is the trek rule of \citet{wright1934method} for trees.
We repeat the short argument, because we also need the other two formulas.

We insert the structural equations $V_x = \lambda_x V_{p(x)} + \varepsilon_x$, $V_{p(x)} = \lambda_{p(x)} V_{p(p(x))} + \varepsilon_{p(x)}$, and so on into each other, until we reach $V_0 = \varepsilon_0$.
Then the error term $\varepsilon_s$ of every ancestor $s$ of $x$ is multiplied by the effects along the path from $s$ to $x$, i.e., by $L(s,x)$.
This is the first formula.
The other two follow by bilinearity of the covariance, since $\Cov(\varepsilon_s, \varepsilon_t) = \omega_{st}$.
If all effects are $1$, then $L(s,x) = 1$ for all $s \in \An(x)$.
\end{proof}

With $x = p(j)$ and $y = i$, the formula for $\Cov(V_x, \varepsilon_y)$ is the formula for $a_{ij}$ in~\eqref{eq:a}.
Here and below, $\omega_{st}$ for a missing pair $\{s,t\}$ is the constant $0$, not a parameter.

\subsection{Proof of Lemma~\ref{lem:equations}}

\lemequations*

\begin{proof}
The equations and their relation to the number of solutions were proven by \citet[Lemmas~4 and~5]{vanderzander2022tree}, based on \citet{foygel2012halftrek}.
We include a proof, because the lemma states the relation as a bijection.

Let $\Lambda'$ be the matrix of the effects $\lambda'$, whose only nonzero entries are $\Lambda'_{p(i),i} = \lambda'_i$.
If we order the nodes such that every parent comes before its children, then $I - \Lambda'$ is upper triangular with ones on the diagonal, so it is invertible for every $\lambda' \in \R^n$.
Hence $\Sigma(\lambda', \Omega') = (I - \Lambda')^{-T}\, \Omega'\, (I - \Lambda')^{-1}$ equals $\Sigma$ if and only if
\begin{equation}\label{eq:omegaprime}
  \Omega' = (I - \Lambda')^T\, \Sigma\, (I - \Lambda').
\end{equation}
So for all $(\lambda', \Omega') \in \mathcal{F}(\theta)$, $\Omega'$ is determined by $\lambda'$, i.e., the map $(\lambda', \Omega') \mapsto \lambda'$ is injective.

The vector $(I - \Lambda')^T V$ has the entries $V_0 = R_0$ and $V_i - \lambda'_i V_{p(i)} = R_i(\lambda')$ for $i \geq 1$.
So the right-hand side of~\eqref{eq:omegaprime} is the covariance matrix of the residuals, and its entry at $i, j$ is $\Cov(R_i(\lambda'), R_j(\lambda'))$.
Expanding these covariances gives the equations~\eqref{eq:pairij} and~\eqref{eq:pair0j}.

If $(\lambda', \Omega') \in \mathcal{F}(\theta)$, then $\Omega'$ has zeros at all missing pairs, so $\lambda'$ satisfies~\eqref{eq:residuals}.
Conversely, let $\lambda'$ satisfy~\eqref{eq:residuals}, and define $\Omega'$ by~\eqref{eq:omegaprime}.
Then $\Omega'$ has zeros at all missing pairs.
It is also symmetric and positive definite, because $\Sigma$ is, and because $I - \Lambda'$ is invertible.
($\Sigma = (I - \Lambda)^{-T}\, \Omega\, (I - \Lambda)^{-1}$ is positive definite for the same reason, because $\Omega$ is.)
So $(\lambda', \Omega') \in \Theta$, and $\Sigma(\lambda', \Omega') = \Sigma$, i.e., $(\lambda', \Omega') \in \mathcal{F}(\theta)$.
Hence every solution $\lambda'$ of~\eqref{eq:residuals} belongs to an element of $\mathcal{F}(\theta)$.
\end{proof}

\subsection{Instrumented Nodes}

\begin{lemma}\label{lem:instrumented}
For every node $y$, $\sigma_{0y}$ is not the zero polynomial.
If $j$ is an instrumented node, then, generically, $\lambda_j = \sigma_{0j}/\sigma_{0\,p(j)}$, and every solution $\lambda'$ of~\eqref{eq:residuals} has $\lambda'_j = \lambda_j$.
Hence $\IDSCORE{\lambda_j} = 1$.
\end{lemma}

\begin{proof}
The formula for $\lambda_j$ is Corollary~1 of \citet{vanderzander2022tree}; the root is an instrumental variable.
We only add the argument why the denominator is not zero.

By Lemma~\ref{lem:unroll}, $\sigma_{0y} = \sum_{t \in \An(y)} L(t,y)\, \omega_{0t}$.
Only the term $L(0,y)\, \omega_{00}$ of $t = 0$ contains the parameter $\omega_{00}$.
So this term does not cancel, and $\sigma_{0y} \not\equiv 0$.

Now let $j$ be instrumented, and let $\theta \in \Theta$ with $\sigma_{0\,p(j)}(\theta) \neq 0$, which holds generically.
By Lemma~\ref{lem:equations}, every solution $\lambda'$ of~\eqref{eq:residuals} satisfies the equation~\eqref{eq:pair0j} of the missing pair $\{0,j\}$, i.e., $\lambda'_j = \sigma_{0j}/\sigma_{0\,p(j)}$.
The primary effects are a solution as well, so $\lambda_j = \sigma_{0j}/\sigma_{0\,p(j)} = \lambda'_j$.
Hence $\lambda'_j$ has only one value in the solutions, and $\IDSCORE{\lambda_j} = 1$ by Lemma~\ref{lem:equations}.
\end{proof}

\subsection{Rescaling}

\begin{lemma}\label{lem:rescale}
Let $\theta = (\lambda, \Omega) \in \Theta$ with $\lambda_i \neq 0$ for all $i$, and let $\ell_x$ be the product of the effects along the directed path from the root to $x$.
Let $\tilde\theta = (\tilde\lambda, \tilde\Omega)$ be the parameters with $\tilde\lambda_i = 1$ for all $i$ and $\tilde\omega_{xy} = \omega_{xy}/(\ell_x \ell_y)$.
\begin{compactenum}[(i)]
\item $\tilde\theta \in \Theta$, and $\Sigma(\tilde\theta)$ has the entries $\sigma_{xy}/(\ell_x \ell_y)$.
\item A vector $\lambda' \in \R^n$ solves the system~\eqref{eq:residuals} for $\theta$ if and only if the vector with the entries $\lambda'_i/\lambda_i$ solves the system~\eqref{eq:residuals} for $\tilde\theta$.
\item If $f \not\equiv 0$ is a rational function in the parameters $\omega_{xy}$, then substituting $\omega_{xy}/(\ell_x \ell_y)$ for $\omega_{xy}$ gives a rational function in the parameters $(\lambda, \Omega)$ that is not zero.
In particular, if a property of the model with all effects $1$ holds for generic $\tilde\Omega$, then it holds for the parameters $\tilde\theta$ that belong to a generic $\theta$.
\end{compactenum}
Hence we can determine $\IDSCORE{\lambda_i}$ in the model with all effects $1$: if, for generic $\tilde\Omega$, $\lambda'_i$ takes $N$ values in the solutions of~\eqref{eq:residuals} for this model (where $N$ can be $\infty$), then $\IDSCORE{\lambda_i} = N$.
\end{lemma}

\begin{proof}
(i) $\tilde\Omega = D \Omega D$ with the diagonal matrix $D$ whose diagonal entries are $1/\ell_x$.
So $\tilde\Omega$ is positive definite and has zeros at the same places as $\Omega$, i.e., $\tilde\theta \in \Theta$.
Let $V$ be the variables of the model with the parameters $\theta$.
As shown in Section~\ref{sec:linear}, the variables $V_x/\ell_x$ satisfy the structural equations with all effects $1$ and with the error terms $\varepsilon_x/\ell_x$, whose covariance matrix is $\tilde\Omega$.
So $\Sigma(\tilde\theta)$ is the covariance matrix of the variables $V_x/\ell_x$, which has the entries $\sigma_{xy}/(\ell_x\ell_y)$.

(ii) The residuals of $\lambda'$ in the model of $\theta$ are $R_0 = V_0$ and, since $\ell_i = \lambda_i \ell_{p(i)}$,
\[
  V_i - \lambda'_i V_{p(i)} = \ell_i \left( \frac{V_i}{\ell_i} - \frac{\lambda'_i}{\lambda_i} \cdot \frac{V_{p(i)}}{\ell_{p(i)}} \right) \qquad (i \geq 1).
\]
So they are nonzero multiples of the residuals of the vector $(\lambda'_i/\lambda_i)_i$ in the model of $\tilde\theta$ (for $i = 0$, $\ell_0 = 1$).
Hence two residuals are uncorrelated in one model if and only if the corresponding residuals are uncorrelated in the other model.

(iii) Write $f = g/k$ with polynomials $g \not\equiv 0$ and $k \not\equiv 0$.
If we apply the substitution to $g$ and $k$ and multiply the results by a sufficiently high power of $\ell_1 \cdots \ell_n$, we get two polynomials in $(\lambda, \Omega)$.
They are not zero, because at $\lambda_1 = \cdots = \lambda_n = 1$, they are $g$ and $k$.
For the second statement, let the property hold for all $\tilde\Omega$ with $f(\tilde\Omega) \neq 0$, where $f \not\equiv 0$ is a polynomial.
By the first statement, $f(\tilde\Omega)$ is a nonzero rational function of $\theta$, so $f(\tilde\Omega) \neq 0$ for generic $\theta$.

Finally, suppose that, for generic $\tilde\Omega$, $\lambda'_i$ takes $N$ values in the solutions of~\eqref{eq:residuals} for $\tilde\theta$ (where $N$ can be $\infty$).
By (iii), this holds for the parameters $\tilde\theta$ that belong to a generic $\theta$.
By (ii), $\lambda'_i$ then also takes $N$ values in the solutions for $\theta$, because multiplying all values by $\lambda_i \neq 0$ does not change their number.
So $\IDSCORE{\lambda_i} = N$ by Lemma~\ref{lem:equations}.
\end{proof}

From now on, all primary effects are $1$.

\subsection{Proof of Lemma~\ref{lem:azero}}

\lemazero*

\begin{proof}
For missing pairs $\{i,j\}$, this is Lemma~6 of \citet{vanderzander2022tree}: they consider $\lambda_i\, \sigma_{p(i)p(j)} - \sigma_{i\,p(j)} = -\Cov(\varepsilon_i, V_{p(j)})$, which is $-a_{ij}$ if all effects are $1$.
In this case, the proof is short.

By~\eqref{eq:a}, $a_{ij}$ is a sum with one term $\omega_{is}$ for each $s \in \An(p(j))$.
If $s = i$, then $\omega_{is} = \omega_{ii}$ is a parameter (a diagonal entry); if $s \neq i$ and $s \bidirected i \in B$, then $\omega_{is}$ is a parameter; and if $s \neq i$ and $s \bidirected i \notin B$, then $\omega_{is}$ is the constant $0$.
Different nodes $s$ give different pairs $\{i, s\}$ and therefore different parameters.
So $a_{ij}$ is a sum of different parameters, and it is the zero polynomial if and only if this sum is empty, i.e., if no $s \in \An(p(j))$ satisfies $s = i$ or $s \bidirected i \in B$.
If $i$ is not instrumented, then $0 \bidirected i \in B$, and $s = 0 \in \An(p(j))$ is such a node.
\end{proof}

\subsection{The Shifted Equations}

\begin{lemma}\label{lem:shifted}
Let $\lambda'_i = 1 + \mu_i$ for all $i \geq 1$.
For a missing pair $\{i,j\}$ with $i,j \geq 1$, the equation $\Cov(R_i(\lambda'), R_j(\lambda')) = 0$ is equivalent to~\eqref{eq:Eij}.
\end{lemma}

\begin{proof}
For $i \geq 1$, $R_i(\lambda') = V_i - V_{p(i)} - \mu_i V_{p(i)} = \varepsilon_i - \mu_i V_{p(i)}$.
By bilinearity,
\[
  \Cov(\varepsilon_i - \mu_i V_{p(i)},\, \varepsilon_j - \mu_j V_{p(j)})
  = \omega_{ij} - \mu_j \Cov(\varepsilon_i, V_{p(j)}) - \mu_i \Cov(V_{p(i)}, \varepsilon_j) + \mu_i \mu_j \Cov(V_{p(i)}, V_{p(j)}).
\]
For a missing pair, $\omega_{ij} = 0$; moreover $\Cov(\varepsilon_i, V_{p(j)}) = a_{ij}$, $\Cov(V_{p(i)}, \varepsilon_j) = a_{ji}$, and $\Cov(V_{p(i)}, V_{p(j)}) = \sigma_{p(i)p(j)}$.
So the covariance is the left-hand side of~\eqref{eq:Eij}.
\end{proof}

\subsection{Proof of Theorem~\ref{thm:reduction}}

\thmreduction*

\begin{proof}
We fix a parameter point $\theta$ (with all effects $1$) with the following generic properties: $a_{ij}(\theta) \neq 0$ for every ordered pair of nodes $i, j \geq 1$ with $a_{ij} \not\equiv 0$, and $\sigma_{0\,p(j)}(\theta) \neq 0$ for every $j \geq 1$ (Lemma~\ref{lem:instrumented}).
Only finitely many nonzero polynomials are involved, so all these properties together hold generically (take the product of the polynomials).
We write $\lambda'_i = 1 + \mu_i$, and we call the vector $\mu = (\mu_1, \ldots, \mu_n)$ a solution if $\lambda'$ solves~\eqref{eq:residuals}.

\emph{Step 1: which equations remain.}
Let $j$ be instrumented.
The equation $\sigma_{0j} - \lambda'_j\, \sigma_{0\,p(j)} = 0$ of the pair $\{0,j\}$ (Lemma~\ref{lem:equations}) has exactly one solution $\lambda'_j$, because $\sigma_{0\,p(j)}(\theta) \neq 0$.
The primary effects satisfy all equations, so this solution is $\lambda'_j = 1$.
Hence the equation of $\{0,j\}$ is equivalent to $\mu_j = 0$.
By Lemma~\ref{lem:shifted}, the equations of the other missing pairs are the equations~\eqref{eq:Eij}.

Only the pairs of rank two matter \citep[see also][]{gupta2024tree}: let $\{i,j\}$ be a missing pair with $i, j \geq 1$ that does not have rank two, say $a_{ij} \equiv 0$ (otherwise exchange $i$ and $j$).
Then $i$ is instrumented by Lemma~\ref{lem:azero}, so $\mu_i = 0$ in every solution.
Every term of~\eqref{eq:Eij} contains the factor $\mu_i$ or the factor $a_{ij}$, so~\eqref{eq:Eij} follows from $\mu_i = 0$, and we can drop it.
Hence $\mu$ is a solution if and only if $\mu_j = 0$ for every instrumented node $j$ and~\eqref{eq:Eij} holds for every edge $\{i,j\}$ of $\cH$.

\emph{Step 2: the components are independent.}
For a component $K$ of $\cH$, let $S_K$ be the set of all real vectors $(\mu_v)_{v \in K}$ with $\mu_j = 0$ for every instrumented node $j \in K$ that satisfy~\eqref{eq:Eij} for every edge $\{i,j\}$ of $K$.
Every node and every edge of $\cH$ lies in exactly one component (a node that lies on no edge of $\cH$ forms a component with one node).
So by Step~1, $\mu$ is a solution if and only if $(\mu_v)_{v \in K} \in S_K$ for every component $K$, i.e., the solutions form the product of the sets $S_K$.
Every set $S_K$ contains the zero vector, because every term of~\eqref{eq:Eij} contains the factor $\mu_i$ or the factor $\mu_j$.
So we can extend every vector in $S_K$ to a solution by choosing the value zero for all nodes outside of $K$.
Hence for $v \in K$, the values that $\mu_v$ takes in the solutions are exactly the values that $\mu_v$ takes in the vectors in $S_K$.

\emph{Step 3: the sets $S_K$.}
Let $(\mu_v)_{v \in K} \in S_K$, and let $\{i,j\}$ be an edge of $K$ with $\mu_i = 0$.
Then~\eqref{eq:Eij} reads $-a_{ij}(\theta)\, \mu_j = 0$, and $a_{ij}(\theta) \neq 0$ because the pair has rank two.
So $\mu_j = 0$, i.e., zeros propagate along the edges of $K$ \citep[see also][Corollary~2]{vanderzander2022tree}.
Since $K$ is connected, either $\mu_v = 0$ for all $v \in K$, or $\mu_v \neq 0$ for all $v \in K$.
\begin{compactenum}[(a)]
\item If $K$ contains an instrumented node $j$, then $\mu_j = 0$, so $S_K$ only contains the zero vector.
Hence $\lambda'_v = 1$ for all $v \in K$, and $\lambda'_v$ has only one value.
\item If $K = \{v\}$ and $v$ is not instrumented, then there is no condition on $\mu_v$, so $S_K$ contains all real numbers, and $\lambda'_v$ has infinitely many values.
\item Otherwise, $S_K$ contains the zero vector, which belongs to $\lambda'_v = 1$ for all $v \in K$, and all vectors without zeros that satisfy~\eqref{eq:Eij} for all edges of $K$.
For such a vector, let $\zeta_v = 1/\mu_v$, so $\lambda'_v = 1 + 1/\zeta_v$.
Dividing~\eqref{eq:Eij} by $\mu_i \mu_j \neq 0$ gives the equivalent equation
\[
  \sigma_{p(i)p(j)} - \frac{a_{ij}}{\mu_i} - \frac{a_{ji}}{\mu_j} = 0, \quad \text{i.e.,} \quad a_{ij}\, \zeta_i + a_{ji}\, \zeta_j = \sigma_{p(i)p(j)},
\]
which is~\eqref{eq:linear}.
So the vectors without zeros in $S_K$ correspond to the solutions of~\eqref{eq:linear} in which all $\zeta_v$ are nonzero.
\end{compactenum}
By Lemma~\ref{lem:rescale}, $\IDSCORE{\lambda_v}$ is the number of values of $\lambda'_v$ for generic parameters.
So $\IDSCORE{\lambda_v} = 1$ in case (a), and $\IDSCORE{\lambda_v} = \infty$ in case (b).
\end{proof}

For Section~\ref{sec:compute}, we also note the following consequence for arbitrary effects.

\begin{lemma}\label{lem:componentequations}
Let the primary effects be arbitrary, and let $K$ be a component of $\cH$ without instrumented nodes.
Generically, the following holds for all real numbers $\lambda'_v$, one for every $v \in K$: they can be extended to a solution of the system~\eqref{eq:residuals} if and only if they satisfy the equations of all edges of $K$.
\end{lemma}

\begin{proof}
If all primary effects are $1$, this is Step~2 of the previous proof: since $K$ contains no instrumented node, $S_K$ describes exactly the numbers $\lambda'_v = 1 + \mu_v$ that satisfy the equations of all edges of $K$.
For arbitrary primary effects, we replace $\lambda'_v$ by $\lambda'_v/\lambda_v$.
By the proof of Lemma~\ref{lem:rescale}(ii), this turns the solutions of each single equation of~\eqref{eq:residuals} into the solutions of the corresponding equation of the rescaled model.
\end{proof}

\subsection{Proof of Lemma~\ref{lem:views}}

\lemviews*

\begin{proof}
Let $w = \view_i(j)$.
The nodes of $\An(p(j))$ are the proper ancestors of $j$; they form the directed path from the root to $p(j)$, which contains $w$.
All nodes after $w$ on this path are missing partners of $i$, because $w$ is the closest proper ancestor of $j$ that is not.
So $\omega_{is} = 0$ for all $s \in \An(p(j)) \setminus \An(w)$, and
\[
  a_{ij} = \sum_{s \in \An(p(j))} \omega_{is} = \sum_{s \in \An(w)} \omega_{is} = \Cov(\varepsilon_i, V_w).
\]

For the linear independence, let $\sum_w c_w \Cov(\varepsilon_i, V_w) \equiv 0$ with real numbers $c_w$, where $w$ runs over a finite set of nodes that are not missing partners of $i$.
Suppose that not all $c_w$ are zero, and choose a node $w$ with $c_w \neq 0$ that is as far from the root as possible.
Since $w$ is not a missing partner of $i$, $\omega_{iw}$ is a parameter.
It occurs in $\Cov(\varepsilon_i, V_{w'}) = \sum_{s \in \An(w')} \omega_{is}$ only if $w \in \An(w')$, and then $w' = w$ or $w'$ is farther from the root than $w$.
So among the terms with $c_{w'} \neq 0$, only the one of $w$ contains $\omega_{iw}$, with the coefficient $c_w \neq 0$, and the sum is not the zero polynomial, a contradiction.

For the last statement, if $i$ sees $j$ and $k$ alike, then $a_{ij} = a_{ik}$ by the first statement; if the views are different nodes, then $a_{ij}$ and $a_{ik}$ are linearly independent, and in particular different.
\end{proof}

\section{Proofs for Section~\ref{sec:count} (The Counting Criterion)}\label{app:count}

Throughout this appendix, all primary effects are $1$.
We write the linear system~\eqref{eq:linear} of a component $K$ as $A \zeta = \Psi$.
The matrix $A$ has one row for every edge of $K$ and one column for every node of $K$, and the vector $\Psi$ contains the right-hand sides.
We denote the column of a node $v$ by $A_v$.
So the row of an edge $\{u,v\}$ has the entry $a_{vu}$ in the column $A_v$, the entry $a_{uv}$ in the column $A_u$, and the entry $0$ in all other columns, and its right-hand side is $\sigma_{p(u)p(v)}$.
(Matrices like $A$, with two nonzero entries per row, correspond to \emph{gain graphs} \citep{harary1953balance,zaslavsky1989biased,zaslavsky1991biased}.
Our proofs do not use their theory.)

Theorem~\ref{thm:count} follows from four facts about this system, which we prove one after the other:
\begin{compactitem}
\item The matrix $A$ has the rank $\min\{|K|, \rk(\hat K)\}$, so the linear system has at most one solution if $\rk(\hat K) \geq |K|$ (Appendix~\ref{app:rank}).
\item If $\rk(\hat K) \geq |K|$, and $K$ is not bipartite or both of its sides switch, then every solution of the linear system is valid. If, in addition, $\rk(\hat K) > |K|$, there is no solution (Appendix~\ref{app:rank}).
\item If $\rk(\hat K) \leq |K|$, then the constant dependencies hold for the right-hand sides, so the linear system has a solution (Appendix~\ref{app:rhs}).
\item If $\rk(\hat K) \geq |K|$, $K$ is bipartite, and one of its sides does not switch, then the linear system has no valid solution (Appendix~\ref{app:side}).
\end{compactitem}
Appendix~\ref{app:columns} prepares these proofs, and Appendix~\ref{app:proofcount} combines the four facts.

\paragraph{Which graphs $K$ we consider.}
In Appendices~\ref{app:rhs}, \ref{app:side}, and~\ref{app:proofcount}, $K$ is a component of $\cH$ with at least two nodes and without instrumented nodes, as in Theorem~\ref{thm:count}.
In Appendices~\ref{app:columns} and~\ref{app:rank}, we need less: $K$ can be any connected graph with at least two nodes, whose nodes are not instrumented, and whose edges are missing pairs of rank two.
We need this generality whenever we only use some of the edges of a component, for example, the edges of a cycle (Appendix~\ref{app:side}) or the edges of a spanning tree and one or two further edges (Appendix~\ref{app:compute}).
For such a graph $K$, we use the definitions of Section~\ref{sec:count}, where neighbors and cycles always mean neighbors and cycles in $K$.
The view of a node $v$ on a node $u$ only depends on the model, not on $K$.

\paragraph{Notation.}
We write $E(K)$ for the set of edges of $K$ and $|K|$ for its number of nodes.
Weights $y \in \R^{E(K)}$ assign a real number $y_{uv} = y_{vu}$ to every edge $\{u,v\}$ of $K$.

\subsection{The Columns of the Linear System}\label{app:columns}

By~\eqref{eq:a}, $a_{vu} = \sum_{q \in \An(p(u))} \omega_{vq}$.
So every entry of the column $A_v$ is a sum of parameters, and we can sort the whole column by these parameters.
For a node $v \in K$ and a node $q$ of the model, let $h_{vq} \in \{0,1\}^{E(K)}$ be the vector that has the entry $1$ at every edge $\{u,v\}$ of $K$ for which $q$ is a proper ancestor of $u$, i.e., $q \in \An(p(u))$, and the entry $0$ at all other edges.
Then
\begin{equation}\label{eq:columns}
  A_v = \sum_q \omega_{vq}\, h_{vq} ,
\end{equation}
where the sum is over all nodes $q$ of the model that are not missing partners of $v$ (for the missing partners, $\omega_{vq} = 0$).
The $\omega_{vq}$ in this sum are different parameters.

One of these nodes $q$ is the root, because $v$ is not instrumented.
The root is a proper ancestor of every node $u \geq 1$, so $h_{v0}$ has the entry $1$ at all edges at $v$, i.e., $h_{v0}$ is the column of $v$ in the incidence matrix of $K$ (Appendix~\ref{app:graphs}).
The other vectors $h_{vq}$ can only have the entry $1$ at edges at $v$ as well, but not necessarily at all of them.
Let $\mathcal{W} \subseteq \R^{E(K)}$ be the span of all vectors $h_{vq}$ that occur in~\eqref{eq:columns} for some $v \in K$, and let $\mathcal{U} \subseteq \mathcal{W}$ be the span of the vectors $h_{v0}$ with $v \in K$, i.e., the column space of the incidence matrix of $K$.

\paragraph{Weights.}
For weights $y \in \R^{E(K)}$, the number $y^T h_{vq}$ is the sum of the weights $y_{uv}$ over all neighbors $u$ of $v$ that are proper descendants of $q$.
By~\eqref{eq:columns},
\begin{equation}\label{eq:weightedcolumn}
  y^T A_v = \sum_q (y^T h_{vq})\, \omega_{vq} .
\end{equation}
The left-hand side is the sum in~\eqref{eq:dependency}, so $y$ is a constant dependency if and only if $y^T A_v \equiv 0$ for all $v \in K$.
Let $\mathcal{D}$ be the space of all constant dependencies, and let $\mathcal{S}$ be the space of all zero-sum weights on $K$ (Appendix~\ref{app:graphs}), i.e., of all $y$ with $y^T h_{v0} = 0$ for all $v \in K$.

\paragraph{Splitting some of the nodes.}
In Section~\ref{sec:count}, we have split all nodes of $K$, or only the nodes on one side of a bipartite graph $K$.
To treat these cases together, let $Z \subseteq K$ be any set of nodes, and let $\hat K^Z$ be the graph in which only the nodes in $Z$ are split into their copies.
So every edge $\{u,v\}$ of $K$ becomes one edge of $\hat K^Z$, whose endpoint for $v$ is the copy $(v, \view_v(u))$ if $v \in Z$, and $v$ itself if $v \notin Z$; its endpoint for $u$ is determined in the same way.
In particular, $\hat K^K = \hat K$, and $\hat K^\emptyset = K$.
Different edges of $K$ become different edges of $\hat K^Z$, because the endpoints of the new edge determine $u$ and $v$.
So all of these graphs have $|E(K)|$ edges, and we can regard weights on $K$ as weights on $\hat K^Z$ as well.

\begin{lemma}\label{lem:orthogonal}
Let $v \in K$ and $y \in \R^{E(K)}$.
The following are equivalent:
\begin{compactenum}[(i)]
\item $y^T A_v \equiv 0$;
\item $y^T h_{vq} = 0$ for every node $q$ of the model that is not a missing partner of $v$;
\item for every view $w$ of $v$, the sum of the weights $y_{uv}$ over the neighbors $u$ of $v$ with $\view_v(u) = w$ is zero.
\end{compactenum}
Hence for every set $Z \subseteq K$, the weights $y$ are zero-sum on $\hat K^Z$ if and only if they are zero-sum on $K$ and satisfy $y^T A_v \equiv 0$ for all $v \in Z$.
Moreover, if $Z \subseteq Z' \subseteq K$, then $\rk(\hat K^Z) \leq \rk(\hat K^{Z'})$, and equality holds if and only if all zero-sum weights on $\hat K^Z$ are also zero-sum on $\hat K^{Z'}$.
\end{lemma}

In words: splitting more nodes can only remove zero-sum weights, and the count increases if and only if this happens.

\begin{proof}
The parameters $\omega_{vq}$ in~\eqref{eq:weightedcolumn} are different, and the numbers $y^T h_{vq}$ are real.
So the sum is the zero polynomial if and only if all these numbers are zero, i.e., (i) and (ii) are equivalent.

For (iii), we collect the terms of $y^T A_v = \sum_u y_{uv}\, a_{vu}$ by views.
If $\view_v(u) = w$, then $a_{vu} = \Cov(\varepsilon_v, V_w)$ by Lemma~\ref{lem:views}.
So $y^T A_v = \sum_w s_w \Cov(\varepsilon_v, V_w)$, where $w$ runs over the views of $v$ on its neighbors, and $s_w$ is the sum in (iii).
By Lemma~\ref{lem:views}, the polynomials $\Cov(\varepsilon_v, V_w)$ are linearly independent over $\R$, so $y^T A_v \equiv 0$ if and only if all $s_w$ are zero.

Now let $Z \subseteq K$.
A node $v \notin Z$ has the same edges in $\hat K^Z$ as in $K$.
A node $v \in Z$ has one copy $(v,w)$ in $\hat K^Z$ for every view $w$, and the edges at $(v,w)$ correspond to the edges $\{u,v\}$ of $K$ with $\view_v(u) = w$.
So the weights add up to zero at all copies of $v$ if and only if (iii) holds, i.e., if and only if $y^T A_v \equiv 0$, and then they also add up to zero at $v$ in $K$.
This proves the statement about $\hat K^Z$.

It implies for $Z \subseteq Z'$ that all zero-sum weights on $\hat K^{Z'}$ are zero-sum on $\hat K^Z$.
By Lemma~\ref{lem:incidence}(i), the zero-sum weights on these two graphs form vector spaces of the dimensions $|E(K)| - \rk(\hat K^{Z'})$ and $|E(K)| - \rk(\hat K^Z)$.
So the first dimension is at most as large as the second one, and the dimensions are equal if and only if the two spaces are equal.
\end{proof}

\lemdimension*

\begin{proof}
The weights $y$ are a constant dependency if and only if $y^T A_v \equiv 0$ for all $v \in K$.
In this case, they are also zero-sum on $K$, by Lemma~\ref{lem:orthogonal}(ii) for $q = 0$.
So by Lemma~\ref{lem:orthogonal} for $Z = K$, the constant dependencies are exactly the zero-sum weights on $\hat K$, and by Lemma~\ref{lem:incidence}(i), they form a vector space of dimension $|E(K)| - \rk(\hat K)$.
\end{proof}

By the equivalence of (i) and (ii) in Lemma~\ref{lem:orthogonal}, $\mathcal{D}$ is the orthogonal complement of $\mathcal{W}$, and by definition, $\mathcal{S}$ is the orthogonal complement of $\mathcal{U}$.
Since $\mathcal{U} \subseteq \mathcal{W}$, this implies $\mathcal{D} \subseteq \mathcal{S}$.
The dimensions of a subspace of $\R^{E(K)}$ and of its orthogonal complement add up to $|E(K)|$.
So $\dim \mathcal{D} = |E(K)| - \rk(\hat K)$ (Lemma~\ref{lem:dimension}) and $\dim \mathcal{S} = |E(K)| - \rk(K)$ (Lemma~\ref{lem:incidence}(i)) show that $\dim \mathcal{W} = \rk(\hat K)$ and $\dim \mathcal{U} = \rk(K)$.
Moreover, $\rk(K) = |K| - 1$ if $K$ is bipartite, and $\rk(K) = |K|$ otherwise, because $K$ is connected.
So we get
\begin{equation}\label{eq:codim}
  \rk(\hat K) = \dim \mathcal{W} \geq \dim \mathcal{U} = \rk(K) \geq |K| - 1
  \qquad \text{and} \qquad
  \dim \mathcal{S} - \dim \mathcal{D} = \rk(\hat K) - \rk(K) .
\end{equation}
(In fact, $\mathcal{W}$ is the column space of the incidence matrix of $\hat K$, because both spaces have the orthogonal complement $\mathcal{D}$.
So $\mathcal{U}$ and $\mathcal{S}$ are the column space and the space of zero-sum weights for $K$, and $\mathcal{W}$ and $\mathcal{D}$ are the same spaces for $\hat K$.
Splitting the nodes provides additional columns, and $\rk(\hat K)$ counts how many linearly independent columns we have then.)

The next lemma describes in several ways what it means that splitting some of the nodes increases the count.
Recall that the alternating weights $y^C$ of an even cycle $C$ have the values $1$ and $-1$ alternately along the edges of $C$ and the value $0$ at all other edges, and that they are zero-sum (Lemma~\ref{lem:incidence}(ii)).

\begin{lemma}\label{lem:switching}
Let $K$ be bipartite, and let $Z \subseteq K$.
The following are equivalent:
\begin{compactenum}[(i)]
\item $\rk(\hat K^Z) \geq |K|$;
\item there are a node $v \in Z$ and a node $q$ of the model that is not a missing partner of $v$ such that $h_{vq} \notin \mathcal{U}$;
\item there are a node $v \in Z$ and weights $y \in \mathcal{S}$ such that $y^T A_v \not\equiv 0$;
\item $K$ has a cycle on which at least one node of $Z$ sees its two neighbors differently.
\end{compactenum}
\end{lemma}

\begin{proof}
\emph{(i) and (iii).}
Since $K$ is bipartite, $\rk(K) = |K| - 1$.
So (i) says that $\rk(\hat K^Z)$ is larger than $\rk(K) = \rk(\hat K^\emptyset)$.
By Lemma~\ref{lem:orthogonal}, this means that some weights $y \in \mathcal{S}$ are not zero-sum on $\hat K^Z$, i.e., that $y^T A_v \not\equiv 0$ for some $y \in \mathcal{S}$ and some $v \in Z$.

\emph{(ii) and (iii).}
Let $v \in Z$.
Since $\mathcal{S}$ is the orthogonal complement of $\mathcal{U}$, a vector $h_{vq}$ does not belong to $\mathcal{U}$ if and only if $y^T h_{vq} \neq 0$ for some $y \in \mathcal{S}$.
And for every $y \in \mathcal{S}$, Lemma~\ref{lem:orthogonal} says that $y^T A_v \not\equiv 0$ if and only if $y^T h_{vq} \neq 0$ for some node $q$ that is not a missing partner of $v$.

\emph{(iii) and (iv).}
By Lemma~\ref{lem:incidence}(ii), $\mathcal{S}$ is spanned by the alternating weights $y^C$ of cycles $C$ of $K$.
So (iii) holds if and only if $(y^C)^T A_v \not\equiv 0$ for some $v \in Z$ and some cycle $C$ of $K$.
If $v$ does not lie on $C$, then all weights $y^C$ of the edges at $v$ are zero, and $(y^C)^T A_v = 0$.
If $v$ lies on $C$ and has the neighbors $u$ and $u'$ on $C$, then the weights $y^C$ of the edges $\{u,v\}$ and $\{u',v\}$ are $1$ and $-1$ in some order, and all other weights at $v$ are zero.
So $(y^C)^T A_v = \pm (a_{vu} - a_{vu'})$, which is zero if and only if $v$ sees $u$ and $u'$ alike (Lemma~\ref{lem:views}).
\end{proof}

If $K$ is bipartite, we say that a set $Z \subseteq K$ \emph{switches} if the statements (i)--(iv) hold for it, and that a node $v \in K$ \emph{switches} if the set $\{v\}$ switches.
For the sides of $K$, (i) is the definition of Section~\ref{sec:count}.
By (ii), a set switches if and only if at least one of its nodes switches.

\lemswitch*

\begin{proof}
This is the equivalence of (i) and (iv) in Lemma~\ref{lem:switching} for $Z = X$.
\end{proof}

We often use only some of the edges of $K$.
If $G$ is a graph that consists of all nodes and some of the edges of $K$, we write $\hat G$ for the graph that consists of all nodes of $\hat K$ and of those edges of $\hat K$ that belong to edges of $G$.
(It can have more nodes without edges than the view graph of $G$, but this does not change $\rk$, because a node without edges is a bipartite connected component.)
In the same way, we get $\hat G^Z$ from $\hat K^Z$.
We use the same letter $e$ for an edge of $K$ and for the corresponding edges of $\hat K$ and $\hat K^Z$.
As in Appendix~\ref{app:graphs}, $G + e$ is the graph $G$ together with the edge $e$, and for an edge $e$ of $K$ that does not belong to a spanning tree $T$ of $K$, $C_e$ is its fundamental cycle, i.e., the only cycle of $T + e$.

\begin{lemma}\label{lem:onecycle}
Let $T$ be a spanning tree of $K$.
Then $\rk(\hat T) = |K| - 1$.
Let $e$ be an edge of $K$ that is not in $T$.
Then $\rk(\hat T + e) = |K|$ if $C_e$ is odd or at least one node on $C_e$ sees its two neighbors on $C_e$ differently, and $\rk(\hat T + e) = |K| - 1$ otherwise.
\end{lemma}

\begin{proof}
By Lemma~\ref{lem:incidence}(i), $\rk$ is the rank of the incidence matrix, which has one row for every edge.
$T$ has $|K| - 1$ edges, and $T + e$ has $|K|$ edges, so $\rk(\hat T) \leq |K| - 1$ and $\rk(\hat T + e) \leq |K|$.
On the other hand, \eqref{eq:codim} for the graphs $T$ and $T + e$ gives $\rk(\hat T) \geq |K| - 1$ and $\rk(\hat T + e) \geq \rk(T + e) \geq |K| - 1$.

If $C_e$ is odd, then $T + e$ is not bipartite, so $\rk(\hat T + e) \geq \rk(T + e) = |K|$.
If $C_e$ is even, then $T + e$ is bipartite (Lemma~\ref{lem:bipartite}), and $C_e$ is its only cycle.
So by Lemma~\ref{lem:switching} for the graph $T + e$ and the set of all its nodes, $\rk(\hat T + e) \geq |K|$ if and only if at least one node on $C_e$ sees its two neighbors differently.
\end{proof}

\subsection{The Rank of the Linear System}\label{app:rank}

We have to show that certain columns of the matrix $A$, possibly together with the column $\Psi$, are linearly independent over $\F$.
The next lemma reduces this to vectors with real entries: we replace every column $A_v$ by one of the vectors $h_{vq}$ in~\eqref{eq:columns}, and $\Psi$ by the vector $\one$ with all entries $1$.
We only have to take care that $q$ is the root in all but at most two columns.
The proof replaces the columns in several steps and uses that a determinant is linear in every column.

\begin{lemma}\label{lem:minor}
Let $v_1, \ldots, v_m \in K$ be different nodes, and let $q_1, \ldots, q_m$ be nodes of the model such that, for every $i$, $q_i$ is not a missing partner of $v_i$.
Let $q_i \neq 0$ hold for at most two indices $i$.
\begin{compactenum}[(i)]
\item If the vectors $h_{v_1 q_1}, \ldots, h_{v_m q_m}$ are linearly independent over $\R$, then the columns $A_{v_1}, \ldots, A_{v_m}$ are linearly independent over $\F$.
\item If the vectors $h_{v_1 q_1}, \ldots, h_{v_m q_m}$, and $\one$ are linearly independent over $\R$, then the columns $A_{v_1}, \ldots, A_{v_m}$, and $\Psi$ are linearly independent over $\F$.
\end{compactenum}
\end{lemma}

\begin{proof}
We prove (ii); the proof of (i) is the same without $\Psi$ and $\one$.
The $m+1$ vectors $h_{v_1 q_1}, \ldots, h_{v_m q_m}$, and $\one$ are linearly independent, so there are $m+1$ rows in which they form a nonzero determinant.
We only consider these rows, and we show that the determinant of the columns $A_{v_1}, \ldots, A_{v_m}$, and $\Psi$ in these rows is not the zero polynomial.
For this, we replace the columns by the real vectors in several steps, such that the determinant after every step is a coefficient of the determinant before this step.
Since the last determinant is not zero, the first one is not the zero polynomial.

\emph{One step.}
We choose a parameter $t$.
Every column in which it occurs will have the form $b + t\, h$, where $t$ occurs neither in $b$ nor in $h$, and we replace all of these columns by their vectors $h$.
Let $j$ be the number of these columns.
Since a determinant is linear in every column, the determinant before the step contains $t$ at most to the power $j$, and we only get $t^j$ if we choose the term $t\, h$ from each of these columns.
So the coefficient of $t^j$ is the determinant after the step.

\emph{The order of the steps.}
We choose the parameters in an order in which every column is replaced by the desired vector:
\begin{compactitem}
\item First, we choose $t = \omega_{00}$.
By Lemma~\ref{lem:unroll}, the entry $\sigma_{p(u)p(v)}$ of $\Psi$ at an edge $\{u,v\}$ is the sum of $\omega_{qs}$ over all $q \in \An(p(u))$ and all $s \in \An(p(v))$, in which $\omega_{00}$ occurs exactly once, for $q = s = 0$.
The columns $A_v$ do not contain $\omega_{00}$, because every parameter in $A_v$ has the index $v \geq 1$.
So this step replaces $\Psi$ by $\one$.
\item Then, we choose $t = \omega_{v_i 0}$ for all $i$ with $q_i = 0$, one after the other.
The column $\Psi$ is already replaced, and the columns $A_{v_j}$ with $j \neq i$ do not contain this parameter, because every parameter in $A_{v_j}$ has the index $v_j$.
So by~\eqref{eq:columns}, this step replaces $A_{v_i}$ by $h_{v_i 0}$.
\item Finally, there are at most two indices $i$ with $q_i \neq 0$, and we choose $t = \omega_{v_i q_i}$ for them.
If these are two different parameters for two columns $A_v$ and $A_w$, then at least one of them only occurs in its own column, because $\omega_{vw}$ is the only parameter that $A_v$ and $A_w$ can have in common.
We choose this parameter first and then the other one, so that every step replaces one column.
If it is the same parameter for both columns, then one step replaces both of them. \qedhere
\end{compactitem}
\end{proof}

Now we only have to find suitable vectors $h_{vq}$.
For this, we need some bases of $\mathcal{U}$.
Every edge of $K$ has two endpoints, and if $K$ is bipartite with the sides $X$ and $Y$, every edge has one endpoint on each side.
So
\begin{equation}\label{eq:allones}
  \sum_{v \in K} h_{v0} = 2 \cdot \one, \qquad \text{and if $K$ is bipartite,} \qquad
  \sum_{x \in X} h_{x0} = \one = \sum_{u \in Y} h_{u0} .
\end{equation}
\begin{compactitem}
\item If $K$ is not bipartite, then $\dim \mathcal{U} = \rk(K) = |K|$, so the vectors $h_{v0}$ with $v \in K$ form a basis of $\mathcal{U}$.
By~\eqref{eq:allones}, we still have a basis if we replace any one of them by $\one$.
\item If $K$ is bipartite, then $\dim \mathcal{U} = |K| - 1$, so up to multiples, the second equation in~\eqref{eq:allones} is the only linear relation between the vectors $h_{v0}$.
All of its coefficients are nonzero, so if we omit any one of the vectors $h_{v0}$, the others form a basis of $\mathcal{U}$.
We also get a basis of $\mathcal{U}$ if we omit one vector $h_{v0}$ with $v \in X$ and one vector $h_{w0}$ with $w \in Y$ and add $\one$, because~\eqref{eq:allones} expresses both omitted vectors by the others and $\one$.
\end{compactitem}

\begin{lemma}\label{lem:rank}
The matrix $A$ has the rank $\min\{|K|, \rk(\hat K)\}$ over $\F$.
If $\rk(\hat K) = |K| - 1$, then the homogeneous equations $A\eta = 0$ have a nonzero solution $\eta \in \F^K$, and all values $\eta_v$ of every nonzero solution are nonzero.
\end{lemma}

\begin{proof}
\emph{Upper bound.}
$A$ has $|K|$ columns, so $\rank A \leq |K|$.
By~\eqref{eq:columns}, every column of $A$ is a linear combination over $\F$ of the vectors in a basis of $\mathcal{W}$, which has $\dim \mathcal{W} = \rk(\hat K)$ elements, so $\rank A \leq \rk(\hat K)$.

\emph{Lower bound.}
If $K$ is not bipartite, the $|K|$ vectors $h_{v0}$ are linearly independent, so $\rank A = |K|$ by Lemma~\ref{lem:minor}(i), and $\rk(\hat K) \geq \rk(K) = |K|$ by~\eqref{eq:codim}.
If $K$ is bipartite, $|K| - 1$ of the vectors $h_{v0}$ are linearly independent, so $\rank A \geq |K| - 1$ by the same lemma, which is the claimed rank if $\rk(\hat K) = |K| - 1$.
Now let $K$ be bipartite and $\rk(\hat K) \geq |K|$.
Then by Lemma~\ref{lem:switching} for $Z = K$, there is a vector $h_{vq} \notin \mathcal{U}$, where $v \in K$ and $q$ is not a missing partner of $v$.
The vectors $h_{u0}$ with $u \neq v$ form a basis of $\mathcal{U}$, so they are linearly independent together with $h_{vq}$.
These are $|K|$ vectors, one for every node of $K$, so $\rank A = |K|$ by Lemma~\ref{lem:minor}(i).

\emph{Homogeneous equations.}
If $\rk(\hat K) = |K| - 1$, then $\rank A < |K|$, so there is a nonzero solution $\eta$.
If a value $\eta_v$ were zero, then the equation $a_{uv}\, \eta_u + a_{vu}\, \eta_v = 0$ of every edge $\{u,v\}$ at $v$ would give $\eta_u = 0$, because $a_{uv} \not\equiv 0$.
Since $K$ is connected, all values of $\eta$ would then be zero, a contradiction.
\end{proof}

\begin{lemma}\label{lem:consequences}
Let $\rk(\hat K) \geq |K|$, and let $\zeta$ be a solution of the linear system~\eqref{eq:linear} over $\F$.
\begin{compactenum}[(i)]
\item If $K$ is not bipartite, then $\zeta_v \not\equiv 0$ for all $v \in K$.
If $K$ is bipartite with the sides $X$ and $Y$, and $Y$ switches, then $\zeta_x \not\equiv 0$ for all $x \in X$.
\item If $K$ is not bipartite, or if both sides of $K$ switch, then $\rk(\hat K) = |K|$.
\end{compactenum}
\end{lemma}

So if $K$ is not bipartite or both of its sides switch, then every solution over $\F$ only has nonzero values, and there is no solution at all if $\rk(\hat K) > |K|$.

\begin{proof}
(i) Let $v \in K$, and if $K$ is bipartite, let $v \in X$.
We show that $\Psi$ and the columns $A_u$ with $u \neq v$ are linearly independent over $\F$.
Then $\zeta_v \not\equiv 0$, because otherwise, $\Psi = \sum_{u \neq v} \zeta_u A_u$ would be a linear combination of these columns.
By Lemma~\ref{lem:minor}(ii), we need vectors $h_{uq}$, one for every node $u \neq v$, that are linearly independent together with $\one$.
If $K$ is not bipartite, we take $h_{u0}$ for all $u \neq v$; together with $\one$, they form a basis of $\mathcal{U}$.
If $K$ is bipartite and $Y$ switches, then by Lemma~\ref{lem:switching} for $Z = Y$, there is a vector $h_{wq} \notin \mathcal{U}$, where $w \in Y$ and $q$ is not a missing partner of $w$.
We take $h_{wq}$ and the vectors $h_{u0}$ with $u \neq v, w$.
The latter and $\one$ form a basis of $\mathcal{U}$, so they are linearly independent together with $h_{wq}$.

(ii) Suppose $\rk(\hat K) > |K|$.
We show that $\Psi$ and all columns of $A$ are linearly independent over $\F$.
Then $\Psi$ is not a linear combination of the columns of $A$, i.e., \eqref{eq:linear} has no solution, a contradiction.
By Lemma~\ref{lem:minor}(ii), we need vectors $h_{uq}$, one for every node $u \in K$, that are linearly independent together with $\one$.
If $K$ is not bipartite, then $\dim \mathcal{W} = \rk(\hat K) > |K| = \dim \mathcal{U}$, so there is a vector $h_{vq} \notin \mathcal{U}$, where $q$ is not a missing partner of $v$.
We take $h_{vq}$ and the vectors $h_{u0}$ with $u \neq v$.
The latter and $\one$ form a basis of $\mathcal{U}$, so they are linearly independent together with $h_{vq}$.

If $K$ is bipartite and both sides switch, we need one vector $h_{vq}$ with $v \in X$ and one vector $h_{ws}$ with $w \in Y$ that are \emph{linearly independent modulo $\mathcal{U}$}, i.e., no nontrivial linear combination of them lies in $\mathcal{U}$.
Since the vectors $h_{u0}$ with $u \neq v, w$ and $\one$ form a basis of $\mathcal{U}$, they are linearly independent together with $h_{vq}$ and $h_{ws}$, as desired.
To find them, let $h \notin \mathcal{U}$ be a vector $h_{vq}$ of a node $v \in X$, and let $h' \notin \mathcal{U}$ be a vector $h_{ws}$ of a node $w \in Y$; they exist by Lemma~\ref{lem:switching} for $Z = X$ and $Z = Y$.
If $h$ and $h'$ are linearly independent modulo $\mathcal{U}$, we are done.
Otherwise, $\mathcal{U}$ and $h$ span the same space as $\mathcal{U}$ and $h'$.
Its dimension is $|K| < \rk(\hat K) = \dim \mathcal{W}$, so some vector $h''$ of a node $u \in K$ does not lie in it.
If $u \in X$, then $h''$ and $h'$ are linearly independent modulo $\mathcal{U}$, and if $u \in Y$, then $h$ and $h''$ are.
\end{proof}

\subsection{Constant Dependencies Hold for the Right-Hand Sides}\label{app:rhs}

In this subsection, $K$ is a component of $\cH$.
The following observation connects the edges of $\cH$ and the missing pairs:
\begin{equation}\label{eq:neighbors}
  \text{two nodes $u, v \geq 1$ that are not instrumented are neighbors in $\cH$ if and only if $\{u,v\}$ is a missing pair.}
\end{equation}
The edges of $\cH$ are missing pairs by definition.
Conversely, let $\{u,v\}$ be a missing pair, where $u, v \geq 1$ are not instrumented.
Then $a_{uv} \not\equiv 0$ and $a_{vu} \not\equiv 0$ by Lemma~\ref{lem:azero}, so $\{u,v\}$ has rank two and is an edge of $\cH$.
Since $K$ is a component of $\cH$, two nodes of $K$ are neighbors in $K$ if and only if they are neighbors in $\cH$.

\lemrhs*

\begin{proof}
Let $y$ be a constant dependency.
We set $y_{uv} = 0$ for all nodes $u, v \in K$ that are not neighbors in $K$, including $u = v$.
For sets $M, N \subseteq K$, let
\[
  y(M,N) = \sum_{u \in M} \sum_{v \in N} y_{uv}
\]
be the total weight between them.
For a node $q$ of the model, let $D_q$ be the set of all proper descendants of $q$ in $K$, i.e., $u \in D_q$ if and only if $q \in \An(p(u))$.
Then $y(\{v\}, D_q)$ is the sum of the weights $y_{uv}$ over the neighbors $u$ of $v$ that are proper descendants of $q$, i.e., $y(\{v\}, D_q) = y^T h_{vq}$.
So Lemma~\ref{lem:orthogonal} says
\begin{equation}\label{eq:nzero}
  y(\{v\}, D_q) = 0 \quad \text{for all } v \in K \text{ and all nodes } q \text{ of the model that are not missing partners of } v .
\end{equation}
In particular, $y(\{v\}, K) = 0$ for all $v \in K$, because $D_0 = K$ and $v$ is not instrumented.

By Lemma~\ref{lem:unroll}, $\sigma_{p(u)p(v)}$ is the sum of $\omega_{qs}$ over all ordered pairs of nodes $q, s$ of the model with $u \in D_q$ and $v \in D_s$.
Every edge $\{u,v\}$ of $K$ corresponds to two ordered pairs $(u,v)$ of nodes, so
\[
  2 \sum_{\{u,v\} \in E(K)} y_{uv}\, \sigma_{p(u)p(v)} = \sum_{q,s} \omega_{qs}\; y(D_q, D_s) .
\]
If $q$ and $s$ are missing partners of each other, then $\omega_{qs} = 0$.
So we have to show $y(D_q, D_s) = 0$ for all $q$ and $s$ that are equal or not missing partners of each other.
From now on, let $q$ and $s$ be such nodes, and suppose $y(D_q, D_s) \neq 0$.

\emph{Step 1: $q$ and $s$ belong to $K$.}
Since $y(D_q, D_s) \neq 0$, some node $u \in D_q$ satisfies $y(\{u\}, D_s) \neq 0$.
By~\eqref{eq:nzero}, $s$ is a missing partner of $u$.
In particular, $s \neq 0$, because $u$ is not instrumented.
The missing pair $\{u, s\}$ has rank two: $a_{us} \not\equiv 0$ because $u$ is not instrumented (Lemma~\ref{lem:azero}), and $a_{su} \not\equiv 0$ because the node $q \in \An(p(u))$ equals $s$ or is joined to $s$ by a bidirected edge (again Lemma~\ref{lem:azero}).
So $\{u,s\}$ is an edge of $\cH$, and $s \in K$.
Since $y(D_q, D_s) = y(D_s, D_q)$, the same argument gives $q \in K$.

\emph{Step 2: replacing the descendants of $q$ by $q$.}
For all $u, v \in K$, let
\begin{equation}\label{eq:moved}
  z^{(q)}_{uv} = [u = q]\; y(\{v\}, D_q) - [u \in D_q]\; y_{uv} + [v = q]\; y(\{u\}, D_q) - [v \in D_q]\; y_{uv} ,
\end{equation}
where $[\,\ldots]$ is $1$ if the condition in the brackets holds, and $0$ otherwise.
(In words, $z^{(q)}$ contains the changes of the weights if we replace the proper descendants of $q$ by $q$ itself.
Whenever an endpoint $u$ of an edge $\{u,v\}$ belongs to $D_q$, we subtract $y_{uv}$ from the weight of $\{u,v\}$ and add it to the weight of $\{q,v\}$.
The first two terms belong to the endpoint $u$, and the last two terms to the endpoint $v$.)
These are again weights on $K$, i.e., $z^{(q)}_{uv} = 0$ if $u$ and $v$ are not neighbors in $K$.
Indeed, $y_{uv} = 0$ in this case, and if $u = q$, then $q$ is not a missing partner of $v$ by~\eqref{eq:neighbors}, so $y(\{v\}, D_q) = 0$ by~\eqref{eq:nzero}.
The third term is zero for the same reason.

Now let $v \in K$, and let $t$ be a node of the model that is not a missing partner of $v$.
To get $z^{(q)}(\{v\}, D_t)$, we add up~\eqref{eq:moved} over all $u \in D_t$:
\begin{compactitem}
\item The first two terms give $[q \in D_t]\; y(\{v\}, D_q) - y(\{v\}, D_q \cap D_t)$, which is zero, because the model is a tree:
If $q \in D_t$, then $D_q \subseteq D_t$, and both terms are equal.
If $q \notin D_t$, only the second term remains, and it is zero if $D_q \cap D_t = \emptyset$.
Otherwise, $q$ and $t$ have a common proper descendant, so one of them is an ancestor of the other.
Since $t$ is not a proper ancestor of $q$, we get $D_t \subseteq D_q$, and the second term is $y(\{v\}, D_t) = 0$ by~\eqref{eq:nzero}.
\item The last two terms give $[v = q]\; y(D_t, D_q) - [v \in D_q]\; y(\{v\}, D_t)$, and $y(\{v\}, D_t) = 0$ by~\eqref{eq:nzero}.
\end{compactitem}
Hence for all $v \in K$ and all nodes $t$ of the model that are not missing partners of $v$,
\begin{equation}\label{eq:movedkey}
  z^{(q)}(\{v\}, D_t) = \begin{cases} y(D_q, D_t) & \text{if } v = q, \\ 0 & \text{if } v \neq q . \end{cases}
\end{equation}
In words: the weights $z^{(q)}$ satisfy all conditions of a constant dependency except possibly those at the node $q$.
For $t = 0$, $y(D_q, D_0) = y(D_q, K) = 0$, so $z^{(q)}(\{v\}, K) = 0$ for all $v \in K$, i.e., $z^{(q)} \in \mathcal{S}$.

\emph{Step 3: counting dimensions.}
If $q \neq s$, we can also replace the descendants of $s$ instead of those of $q$.
This gives weights $z^{(s)} \in \mathcal{S}$, for which~\eqref{eq:movedkey} holds with $s$ instead of $q$.
We claim that $z^{(q)}$ and, if $q \neq s$, $z^{(s)}$ are linearly independent modulo $\mathcal{D}$, i.e., no nontrivial linear combination of them belongs to $\mathcal{D}$.
To see this, let $z = c\, z^{(q)} + c' z^{(s)} \in \mathcal{D}$ with $c, c' \in \R$, where we set $c' = 0$ if $q = s$.
Since $q$ and $s$ are not missing partners of each other, \eqref{eq:nzero} for $z$ says $z(\{q\}, D_s) = 0$.
But by~\eqref{eq:movedkey}, this total weight is $c\, y(D_q, D_s)$, because $z^{(s)}(\{q\}, D_s) = 0$ if $q \neq s$.
Since $y(D_q, D_s) \neq 0$, we get $c = 0$.
If $q \neq s$, we get $c' = 0$ in the same way from $z(\{s\}, D_q) = 0$ and $y(D_s, D_q) = y(D_q, D_s)$.

So the dimensions of $\mathcal{S}$ and $\mathcal{D}$ differ at least by the number of different nodes among $q$ and $s$.
With~\eqref{eq:codim} and the assumption $\rk(\hat K) \leq |K|$, we get
\begin{equation}\label{eq:onedim}
  |\{q,s\}| \leq \dim \mathcal{S} - \dim \mathcal{D} = \rk(\hat K) - \rk(K) \leq |K| - \rk(K) \leq 1 .
\end{equation}
Hence $q = s$ and $\rk(K) = |K| - 1$, i.e., $K$ is bipartite.

Let $X$ be the side of $K$ that contains $q$.
No node $u \in X$ is a neighbor of $q$, so by~\eqref{eq:neighbors}, $q$ is not a missing partner of $u$, and $y(\{u\}, D_q) = 0$ by~\eqref{eq:nzero}.
Since every edge of $K$ has exactly one endpoint in $X$,
\[
  y(D_q, D_q) = 2\, y(D_q \cap X,\, D_q) = 2 \sum_{u \in D_q \cap X} y(\{u\}, D_q) = 0 ,
\]
which contradicts $y(D_q, D_s) \neq 0$.
\end{proof}

\begin{lemma}\label{lem:solvable}
If $\rk(\hat K) \leq |K|$, then the linear system~\eqref{eq:linear} has a solution over $\F$.
\end{lemma}

\begin{proof}
Let $[A \mid \Psi]$ be the matrix $A$ with the additional column $\Psi$.
Every constant dependency $y$ belongs to the left kernel of this matrix over $\F$: $y^T A = 0$ holds by definition, and $y^T \Psi = 0$ holds by Lemma~\ref{lem:rhs}.
There are $\dim \mathcal{D} = |E(K)| - \rk(\hat K)$ constant dependencies that are linearly independent over $\R$ (Lemma~\ref{lem:dimension}), and since they are real vectors, they are linearly independent over $\F$ as well.
The matrix has $|E(K)|$ rows, so its rank is at most $|E(K)| - \dim \mathcal{D} = \rk(\hat K)$.
But $A$ alone already has the rank $\rk(\hat K)$ by Lemma~\ref{lem:rank}.
So the additional column $\Psi$ does not increase the rank, i.e., $\Psi$ is a linear combination of the columns of $A$ over $\F$.
\end{proof}

\subsection{A Side That Does Not Switch}\label{app:side}

In this subsection, $K$ is a component of $\cH$ that is bipartite with the sides $X$ and $Y$, and we assume that $X$ does not switch.
We show that the linear system has no valid solution if $\rk(\hat K) \geq |K|$.
For this, we look for a cycle $C$ of $K$ whose equations alone force some value $\zeta_u$ to be zero.
The nodes of $Y$ on this cycle are arranged around a common node $w$, as in Section~\ref{sec:singlecycle}, but we have to skip the instrumented nodes of the tree.
As in Proposition~\ref{prop:which}, for a node $u \geq 1$, let $\pi(u)$ be the closest proper ancestor of $u$ that is not instrumented.
(If all root edges are present, then $\pi(u) = p(u)$.)

\begin{lemma}\label{lem:starcycle}
Let $u_* \in Y$ be a node that switches.
Then there are a cycle $C$ of $K$ and a node $w$ of the model such that
\begin{compactenum}[(i)]
\item every node $u \in Y$ on $C$ satisfies $u = w$ or $\pi(u) = w$, and
\item $u_*$ lies on $C$ and sees its two neighbors on $C$ differently.
\end{compactenum}
\end{lemma}

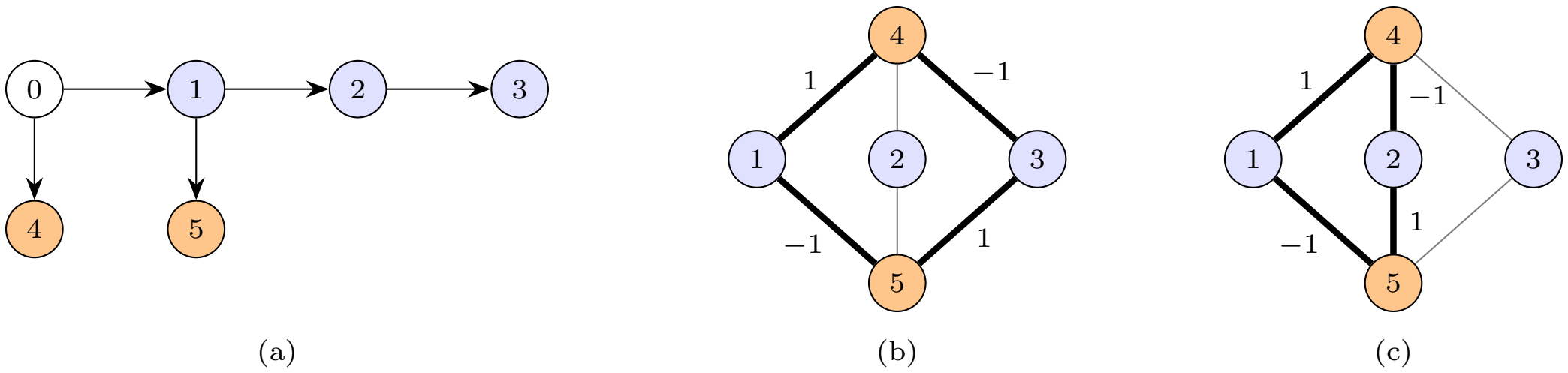
\begin{figure}[t]
\centering
\begin{tikzpicture}[scale=0.95, every node/.style={circle, draw, inner sep=0.5pt, minimum size=5mm, font=\scriptsize},
    lab/.style={draw=none, fill=none, minimum size=0mm, inner sep=1.5pt, font=\scriptsize, align=center},
    yn/.style={fill=blue!12}, xn/.style={fill=orange!45},
    main/.style={line width=1.6pt}, other/.style={gray}]
  \begin{scope}
    \node (t0) at (0,1.7) {0}; \node[yn] (t1) at (1.5,1.7) {1}; \node[yn] (t2) at (3.0,1.7) {2}; \node[yn] (t3) at (4.5,1.7) {3};
    \node[xn] (t4) at (0,0.4) {4}; \node[xn] (t5) at (1.5,0.4) {5};
    \draw[->] (t0)--(t1); \draw[->] (t1)--(t2); \draw[->] (t2)--(t3); \draw[->] (t0)--(t4); \draw[->] (t1)--(t5);
    \node[lab] at (2.25,-0.75) {(a)};
  \end{scope}
  \begin{scope}[xshift=6.7cm]
    \node[yn] (l1) at (0,1.05) {1}; \node[yn] (l2) at (1.3,1.05) {2}; \node[yn] (l3) at (2.6,1.05) {3};
    \node[xn] (l4) at (1.3,2.2) {4}; \node[xn] (l5) at (1.3,-0.1) {5};
    \draw[other] (l4)--(l2)--(l5);
    \draw[main] (l1)-- node[lab, above left] {$1$} (l4); \draw[main] (l4)-- node[lab, above right] {$-1$} (l3);
    \draw[main] (l3)-- node[lab, below right] {$1$} (l5); \draw[main] (l5)-- node[lab, below left] {$-1$} (l1);
    \node[lab] at (1.3,-0.75) {(b)};
  \end{scope}
  \begin{scope}[xshift=11.3cm]
    \node[yn] (r1) at (0,1.05) {1}; \node[yn] (r2) at (1.3,1.05) {2}; \node[yn] (r3) at (2.6,1.05) {3};
    \node[xn] (r4) at (1.3,2.2) {4}; \node[xn] (r5) at (1.3,-0.1) {5};
    \draw[other] (r4)--(r3)--(r5);
    \draw[main] (r1)-- node[lab, above left] {$1$} (r4); \draw[main] (r4)-- node[lab, right] {$-1$} (r2);
    \draw[main] (r2)-- node[lab, right] {$1$} (r5); \draw[main] (r5)-- node[lab, below left] {$-1$} (r1);
    \node[lab] at (1.3,-0.75) {(c)};
  \end{scope}
\end{tikzpicture}
\caption{An example for the proof of Lemma~\ref{lem:starcycle} with $X = \{4,5\}$, $Y = \{1,2,3\}$, and $u_* = 1$. The missing pairs are the six pairs with one node in $X$ and one node in $Y$. (a) The tree. (b) The component $K$ and weights $y$ with $y^T A_1 = a_{14} - a_{15} \not\equiv 0$. The thin gray edges have the weight $0$. (c) The weights $y^{(w)}$ for $w = 1$: the weights of the edges at node $3$ have moved to the edges at node $2$. Now only edges at nodes $u$ with $u = 1$ or $\pi(u) = 1$ have nonzero weights, and we get the cycle $C = (1,4,2,5)$.}
\label{fig:smaller}
\end{figure}

To prove this, we start with weights that show that $u_*$ switches, and we move them towards a node $w$, until only edges $\{x,u\}$ with $u = w$ or $\pi(u) = w$ have weights that are not zero (Figure~\ref{fig:smaller}).

\begin{proof}
Since $u_*$ switches, there are weights $y \in \mathcal{S}$ with $y^T A_{u_*} \not\equiv 0$ (Lemma~\ref{lem:switching}(iii)).
We set $y_{xz} = 0$ for all $x \in X$ and all nodes $z$ of the model that are not neighbors of $x$ in $K$.
For $x \in X$ and a node $q$ of the model, let $d_{xq} = y^T h_{xq}$, i.e., $d_{xq}$ is the sum of the weights $y_{xu}$ over all proper descendants $u$ of $q$.
Since $X$ does not switch, Lemma~\ref{lem:switching}(iii) also says that $y^T A_x \equiv 0$ for all $x \in X$.
So by Lemma~\ref{lem:orthogonal},
\begin{equation}\label{eq:below}
  d_{xq} = 0 \quad \text{for all } x \in X \text{ and all nodes } q \text{ of the model that are not missing partners of } x .
\end{equation}

\emph{Moving the weights.}
Let $w$ be a node of the model that is not instrumented; it can be the root.
We move the weight of every edge $\{x,u\}$ with $x \in X$ and $u \in Y$ to a pair $\{x,z\}$ as follows.
If $u$ is a proper descendant of $w$, let $z$ be the first node after $w$ on the directed path from $w$ to $u$ that is not instrumented.
So $\pi(z) = w$, and $u$ is $z$ or a proper descendant of $z$.
Otherwise, let $z = w$.
Hence for every $x \in X$ and every node $z$ of the model that is not instrumented, the new weight is
\[
  y^{(w)}_{xz} = \begin{cases} y_{xz} + d_{xz} & \text{if } z \geq 1 \text{ and } \pi(z) = w, \\ -d_{xw} & \text{if } z = w, \\ 0 & \text{otherwise.} \end{cases}
\]
(For $z = w$, we get the sum of the weights $y_{xu}$ of all nodes $u$ that are not proper descendants of $w$, which is $-d_{xw}$, because all weights at $x$ add up to zero.)
These are again zero-sum weights on $K$:
\begin{compactitem}
\item If $z$ is not a neighbor of $x$ in $K$, then $y_{xz} = 0$, and $z$ is not a missing partner of $x$: for $z \geq 1$, this is~\eqref{eq:neighbors}, and for $z = 0$, it holds because $x$ is not instrumented.
So $d_{xz} = 0$ by~\eqref{eq:below}, and $y^{(w)}_{xz} = 0$.
\item At a node $x \in X$, the sum of the weights does not change, so it is still zero.
\item At a node $z \in Y$, the new weights add up to zero, because for every $u \in Y$, all weights at $u$ are moved to the same node, and they add up to zero.
\end{compactitem}

\emph{The choice of $w$.}
The new weight of the edge $\{x,u_*\}$ is $y_{xu_*} + d_{xu_*}$ for $w = \pi(u_*)$, and $-d_{xu_*}$ for $w = u_*$.
These two numbers add up to $y_{xu_*}$.
Hence $(y^{(\pi(u_*))})^T A_{u_*} + (y^{(u_*)})^T A_{u_*} = y^T A_{u_*} \not\equiv 0$, and we can choose $w = \pi(u_*)$ or $w = u_*$ such that $(y^{(w)})^T A_{u_*} \not\equiv 0$.

\emph{The cycle $C$.}
Consider the graph that consists of all nodes in $X$, all nodes $u \in Y$ with $u = w$ or $\pi(u) = w$, and all edges of $K$ between these nodes.
All edges of $K$ with nonzero weights $y^{(w)}$ belong to this graph.
Let $G$ be the connected component of this graph that contains $u_*$.
All edges with nonzero weights at the nodes of $G$ belong to $G$.
So if we only consider the edges of $G$, then the weights $y^{(w)}$ are still zero-sum, and we still have $(y^{(w)})^T A_{u_*} \not\equiv 0$; in particular, $G$ has at least one edge.
So by Lemma~\ref{lem:switching} for the graph $G$ and the set $\{u_*\}$, $G$ has a cycle $C$ on which $u_*$ sees its two neighbors differently.
Since $C$ lies in $G$, it also satisfies (i).
\end{proof}

On such a cycle, we can write down a solution of the linear equations explicitly, as in Section~\ref{sec:count}.
There, we have assumed that no node is instrumented, so $\pi(u) = w$ meant $p(u) = w$.
In general, there can be instrumented nodes between $w$ and $u$, and we have to show that they do not matter.

\begin{lemma}\label{lem:zero}
Let $C$ be a cycle of $K$, and let $w$ be a node of the model such that every node $u \in Y$ on $C$ satisfies $u = w$ or $\pi(u) = w$, and such that some node on $C$ sees its two neighbors on $C$ differently.
Then the linear equations~\eqref{eq:linear} of the edges of $C$ have exactly one solution over $\F$.
In this solution, $\zeta_u = 0$ for all nodes $u \in Y$ on $C$ with $\pi(u) = w$, and $\zeta_w = -1$ if $w$ is one of the nodes of $Y$ on $C$.
There is at least one node $u \in Y$ on $C$ with $\pi(u) = w$.
\end{lemma}

\begin{proof}
The cycle $C$ contains at least two nodes of $Y$, and at most one of them is $w$.
So at least one node $u \in Y$ on $C$ satisfies $\pi(u) = w$.

\emph{The solution.}
We insert the stated values $\zeta_u$ of the nodes $u \in Y$ on $C$, and show that the two equations of every node $x \in X$ on $C$ determine the same value $\zeta_x$.
Since $X$ does not switch, $x$ sees its two neighbors on $C$ alike (Lemma~\ref{lem:switch}).
Let $t$ be the view of $x$ on both of them.
Both $t$ and $w$ are ancestors of these neighbors, so $t$ is an ancestor of $w$ or a proper descendant of $w$.
Let $w' = w$ in the first case, and $w' = t$ in the second case, i.e., $w'$ is the one of the two nodes that is farther from the root.
We show that for both neighbors $u$ of $x$ on $C$, the equation of the edge $\{x,u\}$ says
\begin{equation}\label{eq:starequation}
  \Cov(\varepsilon_x, V_t)\; \zeta_x = \sigma_{p(x)w'} .
\end{equation}
The coefficient of $\zeta_x$ is $a_{xu} = \Cov(\varepsilon_x, V_t)$ by Lemma~\ref{lem:views}.
For the right-hand side, there are two cases:
\begin{compactitem}
\item Let $u = w$.
Then $t$ is a proper ancestor of $w$, so $w' = w$.
Inserting $\zeta_w = -1$ into~\eqref{eq:linear} gives the right-hand side $\sigma_{p(x)p(w)} + a_{wx} = \Cov(V_{p(x)}, V_{p(w)} + \varepsilon_w) = \sigma_{p(x)w}$.
\item Let $\pi(u) = w$.
Inserting $\zeta_u = 0$ into~\eqref{eq:linear} gives the right-hand side $\sigma_{p(x)p(u)}$.
Here, $V_{p(u)}$ is the sum of $V_{w'}$ and of the errors $\varepsilon_s$ of all nodes $s$ that lie strictly between $w'$ and $u$ on the directed path from $w'$ to $u$.
Such a node $s$ lies strictly between $\pi(u)$ and $u$, so it is instrumented and does not belong to $K$.
It also lies strictly between the view $t$ and $u$, so it is a missing partner of $x$.
Since $x \in K$ and $s \notin K$, the missing pair $\{x,s\}$ is not an edge of $\cH$, i.e., it does not have rank two.
But $a_{xs} \not\equiv 0$, because $x$ is not instrumented (Lemma~\ref{lem:azero}).
So $a_{sx} = \Cov(\varepsilon_s, V_{p(x)}) \equiv 0$ for all of these nodes $s$, and $\sigma_{p(x)p(u)} = \sigma_{p(x)w'}$.
\end{compactitem}
Hence the two equations at $x$ are the same, and since $a_{xu} \not\equiv 0$ (Lemma~\ref{lem:azero}), they have exactly one solution $\zeta_x$.

\emph{There is no other solution.}
We apply Appendices~\ref{app:columns} and~\ref{app:rank} to the graph $C$.
Without one of its edges, it is a path, which is a spanning tree of $C$.
Since some node on $C$ sees its two neighbors differently, Lemma~\ref{lem:onecycle} gives $\rk(\hat C) = |C|$.
So by Lemma~\ref{lem:rank}, the matrix of the linear equations of the edges of $C$ has the rank $|C|$, and there is at most one solution.
\end{proof}

\begin{lemma}\label{lem:side}
Let $\rk(\hat K) \geq |K|$.
Then, for generic $\theta$, the linear system~\eqref{eq:linear} has no real solution in which all values are nonzero.
\end{lemma}

\begin{proof}
Since $\rk(\hat K) \geq |K|$, the set of all nodes of $K$ switches, so some node $u_* \in K$ switches.
Since $X$ does not switch, $u_* \in Y$.
Let $C$ and $w$ be the cycle and the node from Lemma~\ref{lem:starcycle}.
By Lemma~\ref{lem:zero}, the equations of the edges of $C$ have exactly one solution over $\F$, and it has a value $\zeta_u = 0$.
So for generic $\theta$, these equations have exactly one real solution, and it has the value $\zeta_u = 0$ as well (Lemma~\ref{lem:specialize}(i)).
Every real solution of the whole system~\eqref{eq:linear} also satisfies the equations of the edges of $C$, so it has the value $\zeta_u = 0$, too.
\end{proof}

If $\rk(\hat K) > |K|$, the linear system can have no solution at all, or only an invalid one.
The following example shows that both cases occur, and that the view graph does not distinguish them.

\begin{example}\label{ex:both}
Let $X = \{4,5\}$ and $Y = \{1,2,3\}$, let the missing pairs be the six pairs with one node in $X$ and one node in $Y$, and let $p(4) = 0$ and $p(5) = 1$.
For the nodes $1$, $2$, and $3$, we consider two trees: in the first tree, $p(1) = p(2) = p(3) = 0$, and in the second tree, they form the path $0 \to 1 \to 2 \to 3$ (Figure~\ref{fig:smaller}(a)).
In both trees, the view of the nodes $4$ and $5$ on every node of $Y$ is the root, whereas every node of $Y$ has the view $0$ on node $4$ and the view $1$ on node $5$.
So splitting the nodes of $X$ changes nothing, and $X$ does not switch.
Splitting the nodes of $Y$ gives two trees with four nodes each: node $4$ or node $5$, joined to one copy of every node of $Y$.
So $Y$ switches, and $\rk(\hat K) = \rk(\hat K^Y) = 8 - 2 = 6 > 5 = |K|$.

In the first tree, the values $\zeta_1 = \zeta_2 = \zeta_3 = 0$, $\zeta_4 = \sigma_{00}/\omega_{40}$, and $\zeta_5 = \sigma_{10}/\omega_{50}$ satisfy all equations.
This is the only solution, because $\rank A = |K|$ by Lemma~\ref{lem:rank}, and it is invalid.

In the second tree, we apply Lemma~\ref{lem:zero} to two cycles.
The cycle $(1,4,2,5)$ with $w = 1$ gives $\zeta_1 = -1$ and $\zeta_2 = 0$, whereas the cycle $(2,4,3,5)$ with $w = 2$ gives $\zeta_2 = -1$ and $\zeta_3 = 0$.
So the equations contradict each other.
\end{example}

\subsection{Proof of Theorem~\ref{thm:count}}\label{app:proofcount}

\thmcount*

\begin{proof}
$\rk(\hat K) \geq |K| - 1$ holds by~\eqref{eq:codim}.
By Theorem~\ref{thm:reduction}(c), for generic $\theta$, the values of $\lambda'_v$ in the solutions of~\eqref{eq:residuals} are the primary value $1$ and the values $1 + 1/\zeta_v$, where $\zeta$ runs over the real solutions of~\eqref{eq:linear} in which all values are nonzero.
By Lemma~\ref{lem:rescale}, $\IDSCORE{\lambda_v}$ is the number of these values.

(a) Let $\rk(\hat K) = |K| - 1$.
By Lemma~\ref{lem:solvable}, \eqref{eq:linear} has a solution $\zeta^*$ over $\F$.
By Lemma~\ref{lem:rank}, the homogeneous equations $A\eta = 0$ have a nonzero solution $\eta$ over $\F$, and $\eta_v \neq 0$ for all $v \in K$.
For generic $\theta$, all $\zeta^*_v$ and $\eta_v$ are defined at $\theta$, and $\eta_v(\theta) \neq 0$ for all $v \in K$.
Then $\zeta^*(\theta) + t\, \eta(\theta)$ is a real solution of~\eqref{eq:linear} for every $t \in \R$.
For every $v \in K$, there is exactly one $t$ with $\zeta^*_v(\theta) + t\, \eta_v(\theta) = 0$.
So for all but at most $|K|$ values of $t$, all values of the solution are nonzero, and $\lambda'_v = 1 + 1/(\zeta^*_v(\theta) + t\, \eta_v(\theta))$ is a value of $\lambda'_v$ in a solution of~\eqref{eq:residuals}.
Different values of $t$ give different values of $\lambda'_v$.
So $\IDSCORE{\lambda_v} = \infty$ for all $v \in K$.

(b) Let $\rk(\hat K) = |K|$.
If $K$ is bipartite and one of its sides does not switch, then for generic $\theta$, \eqref{eq:linear} has no real solution in which all values are nonzero (Lemma~\ref{lem:side}).
So $\lambda'_v = 1$ is the only value, and $\IDSCORE{\lambda_v} = 1$ for all $v \in K$.

Otherwise, $K$ is not bipartite, or both sides of $K$ switch.
By Lemma~\ref{lem:solvable}, \eqref{eq:linear} has a solution $\zeta^*$ over $\F$, and by Lemma~\ref{lem:rank}, $\rank A = |K|$.
So by Lemma~\ref{lem:specialize}(i), $\zeta^*(\theta)$ is the only real solution of~\eqref{eq:linear} for generic $\theta$.
By Lemma~\ref{lem:consequences}(i), $\zeta^*_v \not\equiv 0$ for all $v \in K$, so $\zeta^*_v(\theta) \neq 0$ for generic $\theta$.
Hence $\lambda'_v$ has exactly the two different values $1$ and $1 + 1/\zeta^*_v(\theta)$, and $\IDSCORE{\lambda_v} = 2$ for all $v \in K$.

(c) Let $\rk(\hat K) > |K|$.
If $K$ is bipartite and one of its sides does not switch, then for generic $\theta$, \eqref{eq:linear} has no real solution in which all values are nonzero (Lemma~\ref{lem:side}).
Otherwise, \eqref{eq:linear} has no solution over $\F$, because by Lemma~\ref{lem:consequences}(ii), a solution would imply $\rk(\hat K) = |K|$.
So for generic $\theta$, it has no real solution at all (Lemma~\ref{lem:specialize}(ii)).
In both cases, $\lambda'_v = 1$ is the only value, and $\IDSCORE{\lambda_v} = 1$ for all $v \in K$.
\end{proof}

\section{Proof of Theorem~\ref{thm:algorithm} (The Algorithm)}\label{app:algorithm}

\thmalgorithm*

\begin{proof}
\emph{Correctness.}
We first show for $i, j \geq 1$ that the algorithm sets $\view_i(j)$ to the closest proper ancestor of $j$ that is not a missing partner of $i$, or to $\bot$ if there is no such node.
This follows by induction along the tree.
The closest proper ancestor of $j$ is $p(j)$.
If $p(j) = i$ or $p(j) \bidirected i \in B$, then $p(j)$ is not a missing partner of $i$, and the algorithm sets $\view_i(j) = p(j)$.
Otherwise, $p(j)$ is a missing partner of $i$.
If $p(j) = 0$, then $j$ has no other proper ancestor, and the algorithm sets $\view_i(j) = \view_i(0) = \bot$.
If $p(j) \neq 0$, then the other proper ancestors of $j$ are the proper ancestors of $p(j)$, so the node that we look for is the same for $j$ and for $p(j)$, and $\view_i(p(j))$ is correct by the induction hypothesis.

A node is not a missing partner of $i$ if and only if it equals $i$ or is joined to $i$ by a bidirected edge.
So by Lemma~\ref{lem:azero}, $\view_i(j) \neq \bot$ if and only if $a_{ij} \not\equiv 0$.
Hence the edges selected for $\cH$ are exactly the missing pairs of rank two (Definition~\ref{def:H}).
If $i$ is not instrumented, then $\view_i(j)$ is the view of $i$ on $j$ (Definition~\ref{def:view}).

Let $K$ be a connected component of $\cH$.
If $K$ contains an instrumented node, the answer $1$ is correct by Theorem~\ref{thm:reduction}(a).
Otherwise, if $|K| = 1$, the answer $\infty$ is correct by Theorem~\ref{thm:reduction}(b).
Otherwise, the algorithm constructs the view graph $\hat K$ (Definition~\ref{def:viewgraph}), and the answers for $\rk(\hat K) = |K| - 1$ and for $\rk(\hat K) > |K|$ are correct by Theorem~\ref{thm:count}(a) and~(c).
The only remaining case is $\rk(\hat K) = |K|$, because $\rk(\hat K) \geq |K| - 1$.
If $K$ is not bipartite, the answer $2$ is correct by Theorem~\ref{thm:count}(b).
If $K$ is bipartite with the sides $X$ and $Y$, the algorithm constructs $\hat K^X$ and $\hat K^Y$.
Splitting the nodes of $Y$ as well does not decrease the count (Lemma~\ref{lem:orthogonal}), so $\rk(\hat K^X) \leq \rk(\hat K) = |K|$.
So $X$ switches if and only if $\rk(\hat K^X) = |K|$, and the same holds for $Y$.
Hence the answers $2$ and $1$ are correct by Theorem~\ref{thm:count}(b).
The algorithm only follows the tree, counts nodes and connected components of graphs, and tests which of these components are bipartite; it evaluates no polynomial and uses no randomness.

\emph{Running time.}
We store the bidirected edges in an $(n+1) \times (n+1)$ Boolean matrix, so that $p(j) \bidirected i \in B$ is tested in constant time.
An order of the nodes in which every parent comes before its children is found by a traversal of the tree in time $O(n)$.
Each of the $n^2$ steps of the first two loops takes constant time, and so does the test whether a pair $\{i,j\}$ is an edge of $\cH$.
So $\cH$ is computed in time $O(n^2)$, and its connected components are found by breadth-first search in time $O(n^2)$, because $\cH$ has $n$ nodes and at most $n^2$ edges.

Let $K$ be a component with $k$ nodes and $m$ edges.
To construct $\hat K$, we number the nodes $(v,w)$ as follows.
We use an array with one entry for every node $w$ of the model, which is created only once for all components, and whose entries are all empty at the beginning.
For every node $v$ of $K$, we go through the neighbors $u$ of $v$ and look at the entry of the view $w = \view_v(u)$.
If this entry is empty, we enter the next unused number.
The entry is then the number of the node $(v,w)$, which is an endpoint of the edge $\{u,v\}$ in $\hat K$.
Afterwards, we go through the neighbors of $v$ once more and empty the entries that we used.
This takes time $O(k + m)$ in total.

The graph $\hat K$ has $m$ edges and at most $2m$ nodes, because every node $(v,w)$ lies on an edge.
A breadth-first search finds its connected components and tests for each of them whether it is bipartite (Lemma~\ref{lem:bipartite}: color the nodes along the search tree, and check for all other edges whether their endpoints have different colors).
So $\rk(\hat K)$ is computed in time $O(k + m)$.
In the same way, we test whether $K$ is bipartite and find its two sides.
The graphs $\hat K^X$ and $\hat K^Y$ are constructed like $\hat K$, except that every node that is not split only gets one number, and their counts are computed in time $O(k + m)$ as well.
Since the components have at most $n$ nodes and at most $n^2$ edges in total, all components together take time $O(n^2)$.
\end{proof}

\paragraph{Using a cycle instead of two more graphs.}
An implementation can avoid the construction of $\hat K^X$ and $\hat K^Y$.
If $K$ is bipartite and $\rk(\hat K) = |K|$, it is also enough to look at a single cycle: $K$ has a cycle on which at least one node sees its two neighbors differently, and for every such cycle, a side of $K$ switches if and only if at least one of its nodes on this cycle sees its two neighbors differently.
To find such a cycle, choose a spanning tree of $K$, mark its edges in $\hat K$, and search for an edge of $\hat K$ whose endpoints are not connected by marked edges.
The corresponding edge of $K$ and the path in the spanning tree between its endpoints form the cycle.
This also takes time $O(k + m)$, so it can only improve the constant factor.
We do not prove this variant here, because Algorithm~\ref{alg:graphid} does not use it.

\section{Proofs for Section~\ref{sec:singlecycle} (A Single Missing Cycle)}\label{app:singlecycle}

We say that the directed edges into two different non-root nodes $u$ and $u'$ \emph{share an endpoint} if $p(u) = p(u')$, $p(u) = u'$, or $p(u') = u$.
These are all possibilities, because the edge into $u$ has the endpoints $p(u)$ and $u$, the edge into $u'$ has the endpoints $p(u')$ and $u'$, and $u \neq u'$.

\corsinglecycle*

\begin{proof}
All root edges are present, so no node is instrumented, and by Lemma~\ref{lem:azero}, every missing pair has rank two.
So $\cH$ consists of the cycle $C$ and of isolated nodes, and $K = C$ is the component that contains the nodes of $C$.
It has $k$ nodes, and $C$ is its only cycle.
If we remove one edge from $C$, the rest is a path, which is a spanning tree of $K$.
So by Lemma~\ref{lem:onecycle}, $\rk(\hat K) = k - 1 = |K| - 1$ if $k$ is even and every node of $C$ sees its two neighbors alike, and $\rk(\hat K) = k = |K|$ otherwise.

If $k$ is odd, then $K$ is not bipartite and $\rk(\hat K) = |K|$, so $\IDSCORE{\lambda_v} = 2$ for $v \in C$ by Theorem~\ref{thm:count}(b).

If $k$ is even, then $K$ is bipartite with the sides $X$ and $Y$, which have $k/2 \geq 2$ nodes each.
By Lemma~\ref{lem:switch}, a side switches if and only if at least one of its nodes sees its two neighbors differently.
Let $v$ be a node of $C$, and let $u$ and $u'$ be its two neighbors on $C$, which are its only missing partners.
We show that $v$ sees $u$ and $u'$ alike if and only if the directed edges into $u$ and $u'$ share an endpoint:
\begin{compactitem}
\item If $p(u) = p(u')$, then $\view_v(u) = \view_v(u')$, because $u$ and $u'$ have the same proper ancestors.
\item If $p(u) = u'$, then we skip $u'$ when we go up the tree to find $\view_v(u)$, because it is a missing partner of $v$, and continue with the proper ancestors of $u'$.
So $\view_v(u) = \view_v(u')$.
The case $p(u') = u$ is analogous.
\item In all other cases, $p(u)$ is neither $u$ nor $u'$, so it is not a missing partner of $v$, and $\view_v(u) = p(u)$.
In the same way, $\view_v(u') = p(u') \neq p(u)$.
\end{compactitem}

Every node of $X$ lies on $C$ between two nodes of $Y$.
So $X$ does not switch if and only if, for any two nodes of $Y$ that follow each other on $C$, the directed edges into them share an endpoint.
If $Y$ is a star, this is clearly the case.

Conversely, suppose that the directed edges into any two such nodes share an endpoint.
We walk once around $C$, and at every node of $X$, we write down the common endpoint of the directed edges into its two neighbors.
(There is only one, because the two edges are different.)
We show that we always write down the same node.
Suppose that we write down different nodes $c$ and $c'$ before and after some node $u \in Y$.
Both of them are endpoints of the directed edge into $u$, so this edge joins $c$ and $c'$.
If we remove it from the tree, the tree falls into two parts, one with $c$ and one with $c'$.
But we can also walk around $C$ the other way, from $c'$ back to $c$, and then we only pass nodes of $Y$ other than $u$.
The nodes that we write down before and after each of them are equal or joined by the directed edge into it.
We have not removed this edge, so they lie in the same part.
Hence $c$ and $c'$ lie in the same part, a contradiction.
So we always write down the same node, and since it is an endpoint of the directed edges into all nodes of $Y$, $Y$ is a star.

Hence $X$ does not switch if and only if $Y$ is a star, and in the same way, $Y$ does not switch if and only if $X$ is a star.

If both sides are stars, then neither side switches, i.e., all nodes see their two neighbors alike, so $\rk(\hat K) = |K| - 1$ and $\IDSCORE{\lambda_v} = \infty$ by Theorem~\ref{thm:count}(a).
Otherwise, some node sees its two neighbors differently, and $\rk(\hat K) = |K|$.
By Theorem~\ref{thm:count}(b), $\IDSCORE{\lambda_v} = 2$ if both sides switch, i.e., if neither side is a star, and $\IDSCORE{\lambda_v} = 1$ if exactly one side is a star.
\end{proof}

\corpath*

\begin{proof}
In the path, $p(u) = u - 1$.
So a set $U$ of at least two non-root nodes is a star if and only if there is a node $w$ such that every $u \in U$ satisfies $u = w$ or $u - 1 = w$, i.e., if and only if $U = \{w, w+1\}$ for some $w$.
If $k$ is odd, $\IDSCORE{\lambda_v} = 2$ by Corollary~\ref{cor:singlecycle}.
If $k \geq 6$ is even, both sides of $C$ have $k/2 \geq 3$ nodes, so neither is a star, and $\IDSCORE{\lambda_v} = 2$.
If $k = 4$, both sides have two nodes, and Corollary~\ref{cor:singlecycle} gives the stated values.
\end{proof}

\section{Proofs for Section~\ref{sec:compute} (Computing the Effects)}\label{app:compute}

In Section~\ref{sec:compute}, the primary effects are arbitrary.
Let $\F_\theta$ be the field of rational functions in all parameters $\theta = (\lambda, \Omega)$ (Appendix~\ref{app:generic}).
The effects $\lambda_v$ and, by the trek rule~\eqref{eq:trek}, the covariances $\sigma_{xy}$ are elements of $\F_\theta$, and so are the entries of all matrices in Section~\ref{sec:compute}.
An equality of two rational functions holds at every parameter point at which both sides are defined, i.e., at generic points.
Conversely, if two rational functions have the same value at generic points, then they are equal, because their difference is zero on a nonempty open set (Lemma~\ref{lem:zeroset}).
In particular, a rational function that is not zero is nonzero at generic points.
This is the meaning of the word ``generically'' in Section~\ref{sec:compute}.

Throughout this appendix, except for one case in the proof of Corollary~\ref{cor:rational}, $K$ is a component of $\cH$ with at least two nodes, $T$ is a spanning tree of $K$, $r \in K$ is the base, and $G_{ij}$, $G_v$, $F_e$, and $q_e$ are as in Section~\ref{sec:compute}.

\subsection{M\"obius Transformations and the Change of Unknowns}\label{app:walk}

The rules for the transformations $G \cdot x$ in Section~\ref{sec:compute} also hold for the value $\infty$, and over the field $\F_\theta$ as well as over $\R$.
To see this, we describe the values by vectors: a vector $h = (s, t)^T \neq 0$ represents the value $s/t$ if $t \neq 0$, and the value $\infty$ if $t = 0$.
Two such vectors represent the same value if and only if one of them is a multiple of the other.
If $G$ is a $2 \times 2$ matrix with $\det G \neq 0$ and $h$ represents $x$, then $G h \neq 0$ represents $G \cdot x$.
So $G \cdot (G' \cdot x) = (G G') \cdot x$ holds for all values $x$, and the matrix $G^{-1}$ undoes the transformation of $G$.

In Section~\ref{sec:compute}, we have divided by expressions that can be zero.
This does not cause errors, because for all matrices $G = \left(\begin{smallmatrix} a & b \\ c & d \end{smallmatrix}\right)$ with $\det G \neq 0$ and all values $x, y \neq \infty$,
\begin{equation}\label{eq:clear}
  y = G \cdot x \quad \text{if and only if} \quad y\, (cx + d) = ax + b .
\end{equation}
This is clear if $cx + d \neq 0$.
If $cx + d = 0$, then neither of the two equations holds: $G \cdot x = \infty \neq y$, and $ax + b \neq 0$, because otherwise $G$ would map the nonzero vector $(x, 1)^T$ to zero.

The change of unknowns in Section~\ref{sec:linear} is a M\"obius transformation as well.
There, all primary effects are $1$, and we write the secondary values as $\lambda'_i = 1 + 1/\zeta_i$.
For arbitrary primary effects, we write them as $\lambda'_i = \lambda_i + 1/\xi_i$, i.e.,
\[
  \lambda'_i = S_i \cdot \xi_i \qquad \text{with} \qquad S_i = \begin{pmatrix} \lambda_i & 1 \\ 1 & 0 \end{pmatrix} .
\]
If we want to walk across an edge $\{i,j\}$ with the new unknowns, we first change from $\xi_i$ to $\lambda'_i$ with $S_i$, then apply $G_{ij}$ to get $\lambda'_j$, and finally change from $\lambda'_j$ to $\xi_j$ with $S_j^{-1}$.
For any matrix $G = \left(\begin{smallmatrix} a & b \\ c & d \end{smallmatrix}\right)$, the product of three such matrices is
\begin{equation}\label{eq:newunknowns}
  S_j^{-1}\, G\, S_i = \begin{pmatrix} 0 & 1 \\ 1 & -\lambda_j \end{pmatrix} \begin{pmatrix} a & b \\ c & d \end{pmatrix} \begin{pmatrix} \lambda_i & 1 \\ 1 & 0 \end{pmatrix}
  = \begin{pmatrix} c \lambda_i + d & c \\ a \lambda_i + b - \lambda_j (c \lambda_i + d) & a - \lambda_j c \end{pmatrix} .
\end{equation}
The lower left entry is zero if and only if $\lambda_j (c \lambda_i + d) = a \lambda_i + b$.
If $\det G \neq 0$, this says that $G$ maps $\lambda_i$ to $\lambda_j$, see~\eqref{eq:clear}.
For $G = G_{ij}$, the entry is always zero, and up to a sign, the other entries are the coefficients and the right-hand side of the linear equation of $\{i,j\}$ for arbitrary primary effects, see~\eqref{eq:lineararbitrary} below:

\begin{lemma}\label{lem:det}
Let $\{i,j\}$ be an edge of $\cH$, and for arbitrary primary effects, let $a_{ij} = \Cov(\varepsilon_i, V_{p(j)})$, as in~\eqref{eq:a}.
Then
\[
  S_j^{-1}\, G_{ij}\, S_i = \begin{pmatrix} -a_{ij} & \sigma_{p(i)p(j)} \\ 0 & a_{ji} \end{pmatrix} ,
\]
and $a_{ij}$, $a_{ji}$, and $\det G_{ij} = -a_{ij}\, a_{ji}$ are not zero in $\F_\theta$.
\end{lemma}

\begin{proof}
We insert the entries of $G_{ij}$ into~\eqref{eq:newunknowns}.
Up to the sign, the lower left entry is the left-hand side of~\eqref{eq:pairij} for $\lambda' = \lambda$, so it is zero by Lemma~\ref{lem:equations}.
The upper right entry is $c = \sigma_{p(i)p(j)}$.
Since $\varepsilon_i = V_i - \lambda_i V_{p(i)}$ and $\varepsilon_j = V_j - \lambda_j V_{p(j)}$, the entries on the diagonal are
\begin{align*}
  c \lambda_i + d & = \lambda_i\, \sigma_{p(i)p(j)} - \sigma_{i\,p(j)} = -\Cov(\varepsilon_i, V_{p(j)}) = -a_{ij} \qquad \text{and} \\
  a - \lambda_j c & = \sigma_{p(i)j} - \lambda_j\, \sigma_{p(i)p(j)} = \Cov(V_{p(i)}, \varepsilon_j) = a_{ji} .
\end{align*}
Since $\det S_i = \det S_j^{-1} = -1$, the determinant of the product is $\det G_{ij}$.

By Lemma~\ref{lem:unroll}, $a_{ij}$ is a polynomial in $\theta$.
If we set all primary effects to $1$, it becomes the polynomial $a_{ij}$ of Section~\ref{sec:linear}, which is not zero, because $\{i,j\}$ has rank two (Definition~\ref{def:H}).
So $a_{ij}$ is not zero in $\F_\theta$ either, and the same holds for $a_{ji}$.
\end{proof}

\subsection{Proof of Proposition~\ref{prop:roots}}

\proproots*

\begin{proof}
Let $\theta$ be a parameter point at which $\det G_{ij} \neq 0$ for all edges $\{i,j\}$ of $K$; this is generic by Lemma~\ref{lem:det}.
Then all matrices $G_v$ and $F_e$ are invertible as well.
Let $\lambda'_v$ be real numbers, one for every $v \in K$, and let $x = \lambda'_r$.
The equation~\eqref{eq:pairij} of an edge $\{i,j\}$ of $K$ says
\[
  \lambda'_j\, \big( \sigma_{p(i)p(j)}\, \lambda'_i - \sigma_{i\,p(j)} \big) = \sigma_{p(i)j}\, \lambda'_i - \sigma_{ij} .
\]
So by~\eqref{eq:clear}, it holds if and only if $\lambda'_j = G_{ij} \cdot \lambda'_i$.

\emph{The edges in $T$.}
We show that the equations of all edges of $T$ hold if and only if $\lambda'_v = G_v \cdot x$ for all $v \in K$, which is condition (ii).
If the equations hold, we apply $\lambda'_j = G_{ij} \cdot \lambda'_i$ to the edges on the path in $T$ from $r$ to $v$, and get $\lambda'_v = G_v \cdot x$.
Conversely, let $\lambda'_v = G_v \cdot x$ for all $v \in K$, and let $\{u,v\}$ be an edge of $T$, where $u$ is the node before $v$ on the path in $T$ from $r$ to $v$.
Then $G_v = G_{uv}\, G_u$, so $\lambda'_v = G_{uv} \cdot (G_u \cdot x) = G_{uv} \cdot \lambda'_u$, and the equation of $\{u,v\}$ holds.

\emph{The other edges.}
Let $\lambda'_v = G_v \cdot x$ for all $v \in K$, and let $e = \{i,j\}$ be an edge of $K$ that is not in $T$.
Its equation holds if and only if $G_j \cdot x = G_{ij}\, G_i \cdot x$.
The matrix $\operatorname{adj}(G_j) = \det(G_j)\, G_j^{-1}$ undoes the transformation on the left-hand side, so this is equivalent to $x = F_e \cdot x$.
By~\eqref{eq:clear}, this means $x\, (\gamma_e x + \delta_e) = \alpha_e x + \beta_e$, i.e., $q_e(x) = 0$, which is condition (i).

Altogether, the equations of all edges of $K$ hold if and only if (i) and (ii) hold for $x = \lambda'_r$.
If (i) and (ii) hold for some real number $x$, then this number is $\lambda'_r$, because (ii) for $v = r$ says $\lambda'_r = G_r \cdot x = x$.
\end{proof}

The primary effects satisfy all equations of the model (Lemma~\ref{lem:equations} with $\lambda' = \lambda$).
So by Proposition~\ref{prop:roots}, for generic $\theta$,
\begin{equation}\label{eq:primaryroot}
  q_e(\lambda_r) = 0 \text{ for all edges } e \text{ of } K \text{ not in } T, \qquad \text{and} \qquad
  \lambda_v = G_v \cdot \lambda_r \neq \infty \text{ for all } v \in K .
\end{equation}

\subsection{Proof of Theorem~\ref{thm:compute}}

\thmcompute*

\begin{proof}
Let $\theta$ be generic.
By Lemma~\ref{lem:componentequations}, the values of the effects on the nodes of $K$ in the solutions of the system~\eqref{eq:residuals} are exactly the solutions of the equations of the edges of $K$.
We call a real number $x$ \emph{admissible} if it satisfies the conditions of Proposition~\ref{prop:roots}, i.e., if $q_e(x) = 0$ for every edge $e$ of $K$ not in $T$ and $G_v \cdot x \neq \infty$ for every $v \in K$.
So the admissible numbers are exactly the values of $\lambda'_r$ in the solutions of~\eqref{eq:residuals}, and by Lemma~\ref{lem:equations}, $\IDSCORE{\lambda_r}$ is the number of admissible numbers for generic $\theta$.
If $x$ is admissible and $\lambda'_r = x$, then $\lambda'_v = G_v \cdot x$ for all $v \in K$.

(a) If $\IDSCORE{\lambda_r} = \infty$, then for generic $\theta$, the polynomial $q_e$, evaluated at $\theta$, has infinitely many roots.
Its degree is at most two, so all its coefficients are zero at $\theta$.
Since this holds for generic $\theta$, the coefficients of $q_e$ are zero in $\F_\theta$.

Conversely, let all $q_e$ be zero.
Then every real number $x$ with $G_v \cdot x \neq \infty$ for all $v \in K$ is admissible.
For every $v \in K$, there is at most one real number $x$ with $G_v \cdot x = \infty$, namely the solution of $c_v x + d_v = 0$, where $c_v$ and $d_v$ are the entries of the second row of $G_v$.
(They are not both zero, because $\det G_v \neq 0$.)
So all but at most $|K|$ real numbers are admissible, and $\IDSCORE{\lambda_r} = \infty$.

From now on, $\IDSCORE{\lambda_r} \neq \infty$, and $q$ is not zero.
So for generic $\theta$, not all coefficients of $q$ are zero at $\theta$.

(b) For generic $\theta$, the admissible numbers are the two different values $\lambda_r$ and $\lambda'_r$, and both are roots of $q$.
A nonzero polynomial of degree at most one has at most one root, so the degree of $q$ is two, i.e., $\gamma \neq 0$, and $\lambda_r$ and $\lambda'_r$ are the two roots of $q(x) = \gamma x^2 + (\delta - \alpha)\, x - \beta$, which are given by the quadratic formula.
As explained above, the secondary value of $\lambda_v$ is $G_v \cdot \lambda'_r$.

(c) \emph{Each condition implies its formula.}
We use $q(\lambda_r) = 0$, which is part of~\eqref{eq:primaryroot}.
\begin{compactenum}[(i)]
\item If $\gamma = 0$, then $q(x) = (\delta - \alpha)\, x - \beta$.
If $\delta$ were equal to $\alpha$, then $q(\lambda_r) = 0$ would give $\beta = 0$, and $q$ would be zero.
So $\delta \neq \alpha$, and $q(\lambda_r) = 0$ gives $\lambda_r = \beta/(\delta - \alpha)$.
\item For all $x$, $4\gamma\, q(x) = (2\gamma x + \delta - \alpha)^2 - \Delta$.
If $\Delta = 0$, then $q(\lambda_r) = 0$ gives $2\gamma \lambda_r + \delta - \alpha = 0$, and for $\gamma \neq 0$, we get $\lambda_r = (\alpha - \delta)/(2\gamma)$.
\item For every edge $e \neq e_0$ of $K$ not in $T$,
\begin{equation}\label{eq:eliminate}
  \gamma_e\, q(x) - \gamma\, q_e(x) = \big(\gamma_e(\delta - \alpha) - \gamma(\delta_e - \alpha_e)\big)\, x - \big(\gamma_e \beta - \gamma \beta_e\big) = L_e x - N_e ,
\end{equation}
because the terms with $x^2$ cancel.
By~\eqref{eq:primaryroot}, $\lambda_r$ is a root of both $q$ and $q_e$, so $L_e \lambda_r = N_e$.
If $L_e \neq 0$, then $\lambda_r = N_e/L_e$.
\item Let $\gamma \neq 0$, $c_u \neq 0$, and $q(-d_u/c_u) = 0$.
By~\eqref{eq:primaryroot}, $G_u \cdot \lambda_r \neq \infty$, so $c_u \lambda_r + d_u \neq 0$, and $\lambda_r \neq -d_u/c_u$.
So $\lambda_r$ and $-d_u/c_u$ are the two roots of $q$, and $q(x) = \gamma\, (x - \lambda_r)(x + d_u/c_u)$.
Comparing the coefficients of $x$ gives $\delta - \alpha = \gamma\, (d_u/c_u - \lambda_r)$, i.e., $\lambda_r = (\alpha - \delta)/\gamma + d_u/c_u$.
\end{compactenum}

\emph{At least one condition holds.}
Suppose that none of the conditions (i), (ii), and (iii) holds, i.e., $\gamma \neq 0$, $\Delta \neq 0$, and $L_e = 0$ for all $e$.
We show that condition (iv) holds.
Let $x^* = (\alpha - \delta)/\gamma - \lambda_r \in \F_\theta$.
Since the sum of the two roots of $q$ is $(\alpha - \delta)/\gamma$, $x^*$ is the second root of $q$, and $x^* \neq \lambda_r$, because $\Delta = \gamma^2 (\lambda_r - x^*)^2$.
By part (iii) above, $N_e = L_e \lambda_r = 0$ for all $e$, so by~\eqref{eq:eliminate}, $\gamma\, q_e = \gamma_e\, q$, and $x^*$ is a root of all cycle polynomials.
If $c_v x^* + d_v \neq 0$ held in $\F_\theta$ for all $v \in K$, then for generic $\theta$, $G_v \cdot x^* \neq \infty$ for all $v \in K$, and $x^*$ would be an admissible number different from $\lambda_r$, which contradicts $\IDSCORE{\lambda_r} = 1$.
So $c_u x^* + d_u = 0$ for some $u \in K$.
Here, $c_u \neq 0$, because otherwise $d_u = 0$ and $\det G_u = 0$.
Hence $-d_u/c_u = x^*$ is a root of $q$, which is condition (iv).
\end{proof}

\subsection{The Linear System and the Cycle Polynomials}\label{app:arbitrary}

In this subsection, $K$ contains no instrumented node.
We connect the cycle polynomials with the linear system~\eqref{eq:linear}, for which we have counted the solutions in Appendix~\ref{app:count}.
There, all primary effects are $1$, so we first state the linear system for arbitrary primary effects:
\begin{equation}\label{eq:lineararbitrary}
  a_{ij}\, \xi_i + a_{ji}\, \xi_j = \sigma_{p(i)p(j)} \qquad \text{for all edges } \{i,j\} \text{ of } K ,
\end{equation}
with the unknowns $\xi_v$ for $v \in K$, and with $a_{ij} = \Cov(\varepsilon_i, V_{p(j)})$ as in Lemma~\ref{lem:det}.
This is the linear system~\eqref{eq:linear} of the rescaled model of Lemma~\ref{lem:rescale}, except for some factors.
In the rescaled model, the error terms are $\varepsilon_x/\ell_x$ and the variables are $V_x/\ell_x$, so its linear system is
\[
  \frac{a_{ij}}{\ell_i\, \ell_{p(j)}}\, \zeta_i + \frac{a_{ji}}{\ell_j\, \ell_{p(i)}}\, \zeta_j = \frac{\sigma_{p(i)p(j)}}{\ell_{p(i)}\, \ell_{p(j)}} \qquad \text{for all edges } \{i,j\} \text{ of } K .
\]
If we multiply this equation by $\ell_{p(i)}\, \ell_{p(j)}$ and use $\ell_i = \lambda_i\, \ell_{p(i)}$ and $\ell_j = \lambda_j\, \ell_{p(j)}$, we get~\eqref{eq:lineararbitrary} with $\xi_v = \zeta_v/\lambda_v$.
(So for $\zeta_v \neq 0$, the value $1 + 1/\zeta_v$ of the rescaled model corresponds to $\lambda_v\, (1 + 1/\zeta_v) = \lambda_v + 1/\xi_v$.)
By Lemma~\ref{lem:rescale}(iii), replacing $\omega_{xy}$ by $\omega_{xy}/(\ell_x \ell_y)$ turns nonzero elements of $\F$ into nonzero elements of $\F_\theta$, so it does not change the rank of a matrix.
Whether a linear system has a solution, and whether it has only one, depends only on ranks, and the only solution over $\F$ is turned into the only solution over $\F_\theta$.
Hence all statements of Appendix~\ref{app:count} about the rank of the linear system, the existence of a solution, and the unknowns that are zero in the only solution also hold for the system~\eqref{eq:lineararbitrary} over $\F_\theta$.

\begin{lemma}\label{lem:walk}
For every $\xi \in \F_\theta$, the equations~\eqref{eq:lineararbitrary} of the edges of $T$ have exactly one solution over $\F_\theta$ with $\xi_r = \xi$.
It satisfies the equation of an edge $e$ of $K$ that is not in $T$ if and only if
\[
  \gamma_e + q'_e(\lambda_r)\, \xi = 0 ,
\]
where $q'_e(\lambda_r) = 2 \gamma_e \lambda_r + \delta_e - \alpha_e$ is the derivative of the cycle polynomial $q_e$ at its root $\lambda_r$.
\end{lemma}

So every edge that is not in $T$ gives one linear equation for the single unknown $\xi_r$.
For $\xi_r \neq 0$, this equation says that $\lambda_r + 1/\xi_r$ is a root of $q_e$, because $q_e(\lambda_r) = 0$ implies $q_e(\lambda_r + \mu) = q'_e(\lambda_r)\, \mu + \gamma_e\, \mu^2$ for all $\mu$.
But the lemma also covers the case that $\xi_r$ or other unknowns are zero.

\begin{proof}
For every edge $\{i,j\}$ of $K$ and all $\xi_i \in \F_\theta$, Lemma~\ref{lem:det} gives
\[
  S_j^{-1}\, G_{ij}\, S_i \cdot \xi_i = \frac{\sigma_{p(i)p(j)} - a_{ij}\, \xi_i}{a_{ji}} .
\]
So the equation~\eqref{eq:lineararbitrary} of $\{i,j\}$ says $\xi_j = S_j^{-1}\, G_{ij}\, S_i \cdot \xi_i$.
If we know $\xi_i$, it determines $\xi_j$, and this value is never $\infty$, because $a_{ji} \neq 0$.
Hence, starting with $\xi_r = \xi$, we get exactly one solution of the equations of the edges of $T$ by walking along $T$.
It is $\xi_v = S_v^{-1}\, G_v\, S_r \cdot \xi$ for all $v \in K$, because the matrices $S_u$ and $S_u^{-1}$ cancel at every node $u$ between $r$ and $v$.

This solution satisfies the equation of $e = \{i,j\}$ if and only if
\[
  S_j^{-1}\, G_j\, S_r \cdot \xi = S_j^{-1}\, G_{ij}\, G_i\, S_r \cdot \xi .
\]
The matrix $S_r^{-1} \operatorname{adj}(G_j)\, S_j$ undoes the transformation on the left-hand side, so this is equivalent to ${\xi = S_r^{-1}\, F_e\, S_r \cdot \xi}$.
(Thus we walk along the same cycle as in Section~\ref{sec:compute}, but with the new unknowns.)
By~\eqref{eq:newunknowns} for $G = F_e$ and $i = j = r$,
\[
  S_r^{-1}\, F_e\, S_r = \begin{pmatrix} \gamma_e \lambda_r + \delta_e & \gamma_e \\ -q_e(\lambda_r) & \alpha_e - \gamma_e \lambda_r \end{pmatrix} ,
\]
and the lower left entry is zero by~\eqref{eq:primaryroot}.
So by~\eqref{eq:clear}, the equation says $\xi\, (\alpha_e - \gamma_e \lambda_r) = (\gamma_e \lambda_r + \delta_e)\, \xi + \gamma_e$, i.e., $\gamma_e + q'_e(\lambda_r)\, \xi = 0$.
\end{proof}

Let $e_0$ be an edge of $K$ that is not in $T$, and let $K_0$ be the graph with the nodes of $K$ and the edges of $T$ and $e_0$.
For every other edge $e$ of $K$ that is not in $T$, let $K_e$ be the graph with the nodes of $K$ and the edges of $T$, $e_0$, and $e$, as in Proposition~\ref{prop:which}.
(There may be no such edge $e$, for example, if $K$ is a cycle.)
These graphs are connected, and their edges are missing pairs of rank two, so we can apply Appendices~\ref{app:columns} and~\ref{app:rank} to them.
As in Theorem~\ref{thm:compute}, let $q = q_{e_0}$, and let $\alpha, \beta, \gamma, \delta$ be the entries of $F_{e_0}$.

\begin{lemma}\label{lem:second}
Let $\rk(\hat K_0) = |K|$.
Then $q'(\lambda_r) \neq 0$, so $q$ is not zero.
The equations~\eqref{eq:lineararbitrary} of the edges of $T$ and of $e_0$ have exactly one solution over $\F_\theta$, and it satisfies $\xi_r = -\gamma / q'(\lambda_r)$.
For every other edge $e$ of $K$ that is not in $T$, this solution also satisfies the equation of $e$ if and only if $L_e = 0$.
\end{lemma}

\begin{proof}
The matrix of the equations of $T$ and $e_0$ has $|K|$ rows and $|K|$ columns, and its rank is $|K|$ by Lemma~\ref{lem:rank} for $K_0$.
So these equations have exactly one solution.
On the other hand, by Lemma~\ref{lem:walk}, the equations of $T$ have exactly one solution for every choice of $\xi_r$, and this solution satisfies the equation of $e_0$ if and only if $\gamma + q'(\lambda_r)\, \xi_r = 0$.
Since this holds for exactly one choice of $\xi_r$, $q'(\lambda_r) \neq 0$ and $\xi_r = -\gamma/q'(\lambda_r)$.

Now let $e$ be another edge of $K$ that is not in $T$.
By Lemma~\ref{lem:walk} for $e$, the solution satisfies the equation of $e$ if and only if $\gamma_e - q'_e(\lambda_r)\, \gamma/q'(\lambda_r) = 0$, i.e., if and only if $\gamma_e\, q'(\lambda_r) - \gamma\, q'_e(\lambda_r) = 0$.
The left-hand side is
\[
  \gamma_e\, (2\gamma \lambda_r + \delta - \alpha) - \gamma\, (2\gamma_e \lambda_r + \delta_e - \alpha_e) = \gamma_e (\delta - \alpha) - \gamma (\delta_e - \alpha_e) = L_e . \qedhere
\]
\end{proof}

\subsection{Finding the Edges and the Cycle}\label{app:find}

In this subsection, $K$ contains no instrumented node either.
We show that the edges $e_0$ and $e$ in Proposition~\ref{prop:which}(a) and the node $w$ and the cycle $C$ in Proposition~\ref{prop:which}(b) exist, and how to find them.
The arguments are purely graphical.
We use the notation $\hat G$ and $\hat G^Z$ for graphs $G$ with all nodes and some of the edges of $K$ from Appendix~\ref{app:columns}, and we add edges that raise the rank (Lemma~\ref{lem:raise}).

\begin{lemma}\label{lem:find}
\begin{compactenum}[(i)]
\item Let $\rk(\hat K) > |K|$, and suppose that $K$ is not bipartite or that both sides of $K$ switch.
Then for every spanning tree $T$ of $K$, there is an edge $e_0$ of $K$ not in $T$ with $\rk(\hat K_0) = |K|$.
For every such edge $e_0$, there is an edge $e \neq e_0$ of $K$ not in $T$ such that $\rk(\hat K_e) > |K|$, and $K_e$ is not bipartite or both of its sides switch.
\item Let $\rk(\hat K) \geq |K|$, let $K$ be bipartite with the sides $X$ and $Y$, and suppose that $X$ does not switch.
Then there are a node $w$ and a cycle $C$ of $K$ such that every node $u \in Y$ on $C$ satisfies $u = w$ or $\pi(u) = w$, and some node on $C$ sees its two neighbors on $C$ differently.
\end{compactenum}
If the views and the nodes $\pi(u)$ are known, then the edges in (i) and the node and the cycle in (ii) can be found in time $O(|E(K)|)$.
\end{lemma}

\begin{proof}
(i) By Lemma~\ref{lem:onecycle}, $\rk(\hat T) = |K| - 1 < \rk(\hat K)$, so some edge $e_0$ raises the rank of $\hat T$ (Lemma~\ref{lem:raise}(i)), i.e., $\rk(\hat K_0) = |K|$.
Now let $e_0$ be any edge of $K$ not in $T$ with $\rk(\hat K_0) = |K|$.

The graph $K_0$ is connected and contains all nodes of $K$.
So if $K_0$ is bipartite with the sides $X$ and $Y$, and a graph $K_e$ is bipartite as well, then it has the same sides (Lemma~\ref{lem:bipartite}).
Moreover, a side that switches in $K_0$ also switches in $K_e$, because every cycle of $K_0$ is a cycle of $K_e$ (Lemma~\ref{lem:switch}).

\emph{Case 1: $K_0$ is not bipartite, or both sides of $K_0$ switch in $K_0$.}
Then every graph $K_e$ is not bipartite, or both of its sides switch.
Since $\rk(\hat K_0) < \rk(\hat K)$, some edge $e$ raises the rank of $\hat K_0$, i.e., $\rk(\hat K_e) = |K| + 1$.

\emph{Case 2: $K_0$ is bipartite, and one of its sides does not switch in $K_0$.}
Let $Y$ be this side, and let $X$ be the other one.
We look for an edge that makes $Y$ switch, so we split only the nodes of $Y$.
Then $\rk(\hat K_0^Y) = |K| - 1$, because $Y$ does not switch in $K_0$.
On the other hand, $\rk(\hat K^Y) \geq |K|$: if $K$ is bipartite, then $Y$ is one of its sides and switches in $K$ by assumption, and if $K$ is not bipartite, then $\rk(\hat K^Y) \geq \rk(K) = |K|$ by Lemma~\ref{lem:orthogonal}.
So some edge $e$ of $K$ raises the rank of $\hat K_0^Y$ (Lemma~\ref{lem:raise}(i)).
Let $e$ be any such edge.
Then $e$ is neither $e_0$ nor an edge of $T$, and $\rk(\hat K_e^Y) = |K|$.

We first show that $K_e$ is not bipartite or both of its sides switch.
So let $K_e$ be bipartite.
Its sides are $X$ and $Y$, and $Y$ switches in $K_e$, because $\rk(\hat K_e^Y) = |K|$.
Since $\rk(\hat K_0) = |K|$, some node switches in $K_0$ (Lemma~\ref{lem:switching}), and since $Y$ does not switch in $K_0$, this node belongs to $X$.
So $X$ switches in $K_0$, and therefore also in $K_e$.

It remains to show that $e$ also raises the rank of $\hat K_0$, i.e., $\rk(\hat K_e) = |K| + 1$.
Suppose that it does not.
Then the row of $e$ in the incidence matrix of $\hat K$ is a linear combination of the rows of the edges of $K_0$.
If we merge all copies of every node of $X$ again, $\hat K$ becomes $\hat K^Y$, and in the incidence matrix, the columns of these copies are added up.
The linear combination remains valid if we add up columns.
So $e$ does not raise the rank of $\hat K_0^Y$ either, a contradiction.

(ii) As in (i), some edge $e$ raises the rank of $\hat T$ for an arbitrary spanning tree $T$ of $K$.
Since $K$ is bipartite, $C_e$ is even, so by Lemma~\ref{lem:onecycle}, some node $u_*$ on $C_e$ sees its two neighbors on $C_e$ differently.
So $u_*$ switches, and since $X$ does not switch, $u_* \in Y$.
Lemma~\ref{lem:starcycle} gives a node $w$ and a cycle $C$ with the desired properties such that $u_*$ lies on $C$ and sees its two neighbors on $C$ differently.

\emph{Running time.}
All graphs in this proof have at most $2\,|E(K)|$ nodes and at most $|E(K)|$ edges.
To find an edge that raises the rank of such a graph, we compute the connected components of the graph and color the nodes of the bipartite ones with two colors, such that neighbors have different colors.
Then we test the condition of Lemma~\ref{lem:raise}(ii) for one edge after the other.
This takes time $O(|E(K)|)$.

In (i), we first find $e_0$ in this way.
Then we test whether $K_0$ is bipartite, and if so, we compute $\rk(\hat K_0^X)$ and $\rk(\hat K_0^Y)$ for its two sides.
This tells us whether we have to look for an edge $e$ that raises the rank of $\hat K_0$ (Case 1) or of $\hat K_0^Y$ (Case 2).

In (ii), we find $u_*$ on the cycle $C_e$ of an edge $e$ that raises the rank of $\hat T$, and it remains to find $w$ and $C$.
Since $u_*$ lies on $C$, $w = u_*$ or $w = \pi(u_*)$, and we try both nodes.
Let $Y_w$ be the set of all nodes $u \in Y$ with $u = w$ or $\pi(u) = w$, and let $K^{(w)}$ be the graph that consists of the nodes in $X$, the nodes in $Y_w$ except $u_*$, and all edges of $K$ between these nodes.
We search for two neighbors $x$ and $x'$ of $u_*$ that $u_*$ sees differently and that lie in the same connected component of $K^{(w)}$.
Then a path from $x$ to $x'$ in $K^{(w)}$ and the node $u_*$ form a cycle with the desired properties.
For at least one of the two nodes $w$, the search is successful, because the two neighbors of $u_*$ on the cycle from Lemma~\ref{lem:starcycle} are connected in $K^{(w)}$ by the rest of this cycle.
It takes time $O(|E(K)|)$: we compute the connected components of $K^{(w)}$, and in each of them, we compare the view of $u_*$ on one of its neighbors with its views on its other neighbors.
\end{proof}

\subsection{Proof of Proposition~\ref{prop:which}}

\propwhich*

\begin{proof}
Since $\IDSCORE{\lambda_r} = 1$, Theorem~\ref{thm:count} shows $\rk(\hat K) \geq |K|$ and, if $K$ is not bipartite or both sides of $K$ switch, $\rk(\hat K) > |K|$.
So the edges in (a) and the node and the cycle in (b) exist by Lemma~\ref{lem:find}.
It remains to show that $q$ and $L_e$ are not zero in (a), and that $q$ is not zero and $\gamma = 0$ in (b); then Theorem~\ref{thm:compute}(c) gives the formulas for $\lambda_r$.

(a) Let $e_0$ and $e$ be two edges that satisfy the condition.
Since one edge raises the rank by at most one, $\rk(\hat K_e) > |K|$ and $\rk(\hat T) = |K| - 1$ (Lemma~\ref{lem:onecycle}) imply $\rk(\hat K_0) = |K|$.
So by Lemma~\ref{lem:second}, $q$ is not zero.
If $L_e$ were zero, then by the same lemma, the linear equations~\eqref{eq:lineararbitrary} of $T$, $e_0$, and $e$ would have a solution over $\F_\theta$.
But by Lemma~\ref{lem:consequences}(ii) for the graph $K_e$, this would imply $\rk(\hat K_e) = |K|$, a contradiction.

(b) Let $w$ and $C$ be a node and a cycle with the stated properties, and let $T$, $e_0$, and $r$ be chosen as described.
(The base $r$ exists, because $C$ contains at least two nodes of $Y$, and at most one of them is $w$.)
Then $C$ is the fundamental cycle of $e_0$, and since some node on $C$ sees its two neighbors differently, $\rk(\hat K_0) = |K|$ by Lemma~\ref{lem:onecycle}.
So by Lemma~\ref{lem:second}, $q$ is not zero, and the linear equations~\eqref{eq:lineararbitrary} of $T$ and $e_0$ have exactly one solution, for which $\xi_r = -\gamma/q'(\lambda_r)$.
This solution also satisfies the equations of the edges of $C$, so $\xi_r = 0$ by Lemma~\ref{lem:zero}, because $\pi(r) = w$.
Hence $\gamma = 0$.
\end{proof}

\subsection{Proof of Corollary~\ref{cor:rational}}

For polynomials $P$ and $Q$ with real coefficients in variables $s_{xy}$ ($0 \leq x \leq y \leq n$), let $P(\Sigma)$ and $Q(\Sigma)$ be the elements of $\F_\theta$ that we get by substituting $\sigma_{xy} \in \F_\theta$ for $s_{xy}$.
Let $\F_\Sigma$ be the set of all fractions $P(\Sigma)/Q(\Sigma)$ of this kind with $Q(\Sigma) \neq 0$.
Sums, differences, products, and quotients (by nonzero elements) of such fractions are again such fractions, so $\F_\Sigma$ is a subfield of $\F_\theta$.
An effect $\lambda_v$ is a rational function of the entries of $\Sigma$ in the sense of Section~\ref{sec:compute} if and only if $\lambda_v \in \F_\Sigma$: the identity $\lambda_v = P(\Sigma)/Q(\Sigma)$ holds for generic parameters if and only if it holds in $\F_\theta$.

\corrational*

\begin{proof}
We begin with the discriminants of quadratic equations for $\lambda_v$.
Let $f(x) = ax^2 + bx + c$ with $a, b, c \in \F_\Sigma$ and $a \neq 0$, and let $f(\lambda_v) = 0$.
Since $4a\, f(x) = (2ax + b)^2 - (b^2 - 4ac)$ for all $x$,
\[
  b^2 - 4ac = (2a\lambda_v + b)^2 .
\]
So the discriminant is the square of an element of $\F_\Sigma$ if and only if $\lambda_v \in \F_\Sigma$.
Indeed, if $\lambda_v \in \F_\Sigma$, then $2a\lambda_v + b \in \F_\Sigma$.
Conversely, if $b^2 - 4ac = R^2$ for some $R \in \F_\Sigma$, then $(2a\lambda_v + b - R)(2a\lambda_v + b + R) = 0$ in the field $\F_\theta$, so $2a\lambda_v + b$ equals $R$ or $-R$, and $\lambda_v = (\pm R - b)/(2a) \in \F_\Sigma$.

(a) Let $\IDSCORE{\lambda_v} = 1$, and let $K$ be the component of $\cH$ that contains $v$.
We choose a base $r \in K$ and show $\lambda_r \in \F_\Sigma$:
\begin{compactitem}
\item If $K$ contains an instrumented node, we choose it as $r$, and $\lambda_r = \sigma_{0r}/\sigma_{0\,p(r)} \in \F_\Sigma$ by Lemma~\ref{lem:instrumented}.
This includes the case $K = \{v\}$, because $v$ is instrumented then (Theorem~\ref{thm:reduction}(b)).
\item Otherwise, let $r = v$, and let $T$ be any spanning tree of $K$.
Since $\IDSCORE{\lambda_r} \neq \infty$, some cycle polynomial is not zero (Theorem~\ref{thm:compute}(a)), and the condition of at least one of the four statements in Theorem~\ref{thm:compute}(c) is satisfied.
The formula in this statement is formed from polynomials in the $\sigma_{xy}$, and its denominators are not zero.
(In the other formulas, they can be zero.)
So $\lambda_r \in \F_\Sigma$.
\end{compactitem}
If $v = r$, we already have $\lambda_v \in \F_\Sigma$.
Otherwise, $K$ has at least two nodes, and we consider the entries $a, b, c, d$ of $G_v$ for a spanning tree of $K$; they lie in $\F_\Sigma$.
By~\eqref{eq:primaryroot}, $c \lambda_r + d \neq 0$ and $\lambda_v = G_v \cdot \lambda_r = (a \lambda_r + b)/(c \lambda_r + d) \in \F_\Sigma$.
As we have seen above, $\lambda_v \in \F_\Sigma$ also implies the statement about the discriminants.

(b) Let $\IDSCORE{\lambda_v} = 2$, and let $f$ be a polynomial with coefficients in $\F_\Sigma$ and with $f(\lambda_v) = 0$.
We can multiply $f$ by a common denominator of its coefficients.
It is generically not zero, so this does not change the roots of $f$ at generic points.
So let $f(x) = \sum_k P_k(\Sigma)\, x^k$ with polynomials $P_k$.
Every entry of $\Sigma$ is a polynomial in the parameters $\theta$ by the trek rule~\eqref{eq:trek}, so $f(\lambda_v) = \sum_k P_k(\Sigma)\, \lambda_v^k$ is a polynomial in $\theta$ as well.
Since it is zero in $\F_\theta$, it is the zero polynomial.
So it is zero at \emph{every} point of $\Theta$, and not only at generic points.

Now let $\theta \in \Theta$ be generic, and let $\theta' \in \mathcal{F}(\theta)$ be a point at which the effect has its secondary value $\lambda'_v$.
(The point $\theta'$ need not be generic.)
Since $\Sigma(\theta') = \Sigma(\theta)$, the coefficients $P_k(\Sigma)$ of $f$ have the same values at $\theta'$ as at $\theta$.
So $f$, with its coefficients evaluated at $\theta$, has the root $\lambda'_v$, too.

If $\lambda_v$ were an element $c$ of $\F_\Sigma$, we could choose $f(x) = x - c$.
But this polynomial has only one root, whereas $\lambda_v$ and $\lambda'_v$ are different, a contradiction.
So $\lambda_v \notin \F_\Sigma$.

Finally, let $f(x) = ax^2 + bx + c$ with $a, b, c \in \F_\Sigma$, $a \neq 0$, and $f(\lambda_v) = 0$.
For generic $\theta$, $a$ is not zero at $\theta$, and $f$ has the two different real roots $\lambda_v$ and $\lambda'_v$, so its discriminant is positive.
As we have seen above, it is not the square of an element of $\F_\Sigma$, because $\lambda_v \notin \F_\Sigma$.
\end{proof}

In the language of field theory, Corollary~\ref{cor:rational}(b) says that $\lambda_v$ has degree two over the field $\F_\Sigma$ generated by the entries of $\Sigma$, and that the secondary value $\lambda'_v$ is its conjugate.

\subsection{The Discriminant in Example~\ref{ex:formulas}(b)}\label{app:irreducible}

In Example~\ref{ex:formulas}(b), we have the path $0 \to 1 \to 2 \to 3 \to 4$, the missing triangle $2 \bidirected 3 \bidirected 4 \bidirected 2$, and the base $r = 4$.
We show that the discriminant $\Delta$ is irreducible, i.e., not a product of two nonconstant polynomials, if we regard the $\sigma_{ij}$ as independent variables.
The idea is to replace the $\sigma_{ij}$ by polynomials in only two variables, such that the degree of $\Delta$ does not change.

Let $T$ consist of the edges $\{4,2\}$ and $\{2,3\}$, and let $e_0 = \{3,4\}$.
Then $F_{e_0} = G_{34}\, G_{23}\, G_{42}$ with
\[
  G_{34} = \begin{pmatrix} \sigma_{24} & -\sigma_{34} \\ \sigma_{23} & -\sigma_{33} \end{pmatrix}, \qquad
  G_{23} = \begin{pmatrix} \sigma_{13} & -\sigma_{23} \\ \sigma_{12} & -\sigma_{22} \end{pmatrix}, \qquad \text{and} \qquad
  G_{42} = \begin{pmatrix} \sigma_{23} & -\sigma_{24} \\ \sigma_{13} & -\sigma_{14} \end{pmatrix} .
\]
(Other choices of $T$ only change the sign of $F_{e_0}$ or replace it by $\pm\operatorname{adj}(F_{e_0})$, because $G_{ji} = -\operatorname{adj}(G_{ij})$, and this does not change $\Delta$.)
Every entry of $F_{e_0}$ is a sum of products of three variables, so
\[
  \Delta = (\alpha - \delta)^2 + 4\beta\gamma = (\alpha + \delta)^2 - 4\,(\alpha\delta - \beta\gamma) = (\alpha + \delta)^2 - 4 \det F_{e_0}
\]
has degree at most $6$.
(Multiplying out gives $22$ terms, but we do not need them.)

Now we replace the variables by polynomials in $x$ and $y$:
\[
  \sigma_{12} = \sigma_{23} = \sigma_{34} = x, \qquad
  \sigma_{13} = \sigma_{24} = 0, \qquad
  \sigma_{14} = \sigma_{33} = 1, \qquad \text{and} \qquad
  \sigma_{22} = y .
\]
(Since we regard the $\sigma_{ij}$ as independent variables, these values need not belong to a covariance matrix.)
Then
\[
  F_{e_0} = \begin{pmatrix} 0 & -x \\ x & -1 \end{pmatrix} \begin{pmatrix} 0 & -x \\ x & -y \end{pmatrix} \begin{pmatrix} x & 0 \\ 0 & -1 \end{pmatrix}
  = \begin{pmatrix} -x^3 & -xy \\ -x^2 & x^2 - y \end{pmatrix} ,
\]
so $\alpha + \delta = -(y + x^3 - x^2)$ and $\det F_{e_0} = -x^5$, and $\Delta$ becomes the polynomial
\[
  \Delta' = (y + x^3 - x^2)^2 + 4 x^5 .
\]

Suppose $\Delta = f g$ with two nonconstant polynomials $f$ and $g$ in the $\sigma_{ij}$, and let $f'$ and $g'$ be the polynomials in $x$ and $y$ that we get from $f$ and $g$.
Then $\Delta' = f' g'$.
Replacing variables by $x$, $y$, $0$, or $1$ cannot increase the degree of a polynomial.
But $\Delta'$ still has degree $6$, because it contains the term $x^6$.
So neither $f'$ nor $g'$ can have a smaller degree than $f$ or $g$, respectively, and in particular, $f'$ and $g'$ are not constant.

We regard $\Delta'$, $f'$, and $g'$ as polynomials in $y$ whose coefficients are polynomials in $x$.
Then $\Delta'$ has degree two, and $y^2$ has the coefficient $1$.
So the leading coefficients of $f'$ and $g'$ are constants, because their product is $1$.
Hence neither $f'$ nor $g'$ has degree zero in $y$, because it would then be equal to its leading coefficient, i.e., constant.
So both have degree one in $y$, and $f'$ becomes zero if we replace $y$ by a certain polynomial $h$ in $x$.
Then $\Delta'$ becomes zero as well, i.e., $(h + x^3 - x^2)^2 = -4x^5$.
But the square of a polynomial has an even degree, a contradiction.

\subsection{The Discriminants of Short Cycles}\label{app:shortcycles}

We also factored the discriminants of all cycles $C$ of missing edges that have length three or four, again as polynomials in independent variables $\sigma_{ij}$.
Here, $T$ contains all edges of $C$ except $e_0$, and the base $r$ lies on $C$.
(If $r$ does not lie on $C$, then $\Delta$ has an additional square factor.)
Up to the names of the variables, $\Delta$ only depends on which of the nodes of $C$ and their parents are equal.
So for each length, there are only finitely many cases, and they cover trees of any size.
Moreover, $\Delta$ does not change if we choose another base on $C$ or walk around $C$ in the other direction.
(Up to the sign, $F_{e_0}$ is then replaced by $M F_{e_0} M^{-1}$ for an invertible matrix $M$ or by $\operatorname{adj}(F_{e_0})$, and these matrices lead to the same discriminant.)
If we do not distinguish such cases, there are $7$ cases for length three and $41$ cases for length four.
We factored $\Delta$ in each of them with a computer algebra system, and Table~\ref{tab:discriminants} shows the results.

\begin{table}[ht]
\centering
\caption{The discriminants of all cycles $C$ of length three and four. The terms ``side'' and ``star'' are defined in Section~\ref{sec:singlecycle}.}\label{tab:discriminants}
\begin{tabular}{@{}llr@{}}
\toprule
Cycle $C$ & Discriminant $\Delta$ & Cases \\
\midrule
Length 3, the nodes do not form a star & irreducible & 5 \\
Length 3, the nodes form a star & reducible, but not a square & 2 \\
Length 4, neither side is a star & irreducible & 12 \\
Length 4, at least one side is a star & square of a polynomial & 29 \\
\bottomrule
\end{tabular}
\end{table}

So $\Delta$ is irreducible unless the nodes of $C$ (for length three) or the nodes of one side (for length four) form a star.
In both cases of the second row, the cycle $1 \bidirected 2 \bidirected 3 \bidirected 1$ has the discriminant $\Delta = -4\, D_{12} D_{13} D_{23}$ with $D_{ij} = \det G_{ij}$.
For example, if the nodes $1$, $2$, and $3$ are children of the root, then $D_{ij} = \sigma_{00}\sigma_{ij} - \sigma_{0i}\sigma_{0j}$.

\end{document}